\documentclass[10pt,twocolumn,letterpaper]{article}

\usepackage[pagenumbers]{cvpr} %

\usepackage{currfile} %

\usepackage{caption} %

\usepackage{bibunits} 
\usepackage{balance} 

\usepackage{booktabs}
\usepackage{colortbl}
\usepackage{multirow}
\usepackage{xspace}
\usepackage{amsmath,amssymb}
\usepackage{pifont} %
\usepackage{tikz}
\usetikzlibrary{arrows.meta,positioning,fit,calc}
\usepackage{microtype}

\newcommand{\study}{\textsc{Yggdrasil}\xspace}

\newcommand{\nnint}{nnInteractive\xspace}
\newcommand{\tf}{ToothFairy3\xspace}

\newcommand{\dsDental}{\textsc{Dental}\xspace}   %
\newcommand{\dsLiver}{\textsc{Liver}\xspace}     %
\newcommand{\dsBladder}{\textsc{Bladder}\xspace} %
\newcommand{\dsVideo}{\textsc{Video}\xspace}   %

\newcommand{\resgrey}{\textcolor{gray}{$\circ$}}

\makeatletter
\newcommand{\setres}[2]{\expandafter\gdef\csname res@#1\endcsname{#2}}
\newcommand{\res}[1]{\ifcsname res@#1\endcsname\csname res@#1\endcsname\else\textcolor{gray}{--}\fi}
\makeatother

\definecolor{nearshade}{rgb}{0.84,0.92,0.84}
\newcommand{\sethl}[2]{\expandafter\gdef\csname hl@#1\endcsname{#2}}
\newcommand{\setsh}[1]{\expandafter\gdef\csname sh@#1\endcsname{1}}
\newcommand{\rhplain}[1]{\ifcsname hl@#1\endcsname\csname hl@#1\endcsname{\res{#1}}\else\res{#1}\fi}
\newcommand{\rh}[1]{\ifcsname sh@#1\endcsname\cellcolor{nearshade}\fi\rhplain{#1}}
\newcommand{\heat}[2][45]{\pgfmathtruncatemacro{\tint}{#1*\csname res@#2\endcsname}\edef\heatcell{\noexpand\cellcolor{cvprblue!\tint}}\heatcell\rhplain{#2}}

\definecolor{famO}{HTML}{2A78D6} %
\definecolor{famC}{HTML}{EB6834} %
\definecolor{famW}{HTML}{1BAF7A} %
\DeclareRobustCommand{\mkO}{\tikz[baseline=-0.6ex]\fill[famO] (0,0) circle (2.3pt);}
\DeclareRobustCommand{\mkC}{\tikz[baseline=-0.6ex]\fill[famC] (90:2.9pt) -- (210:2.9pt) -- (330:2.9pt) -- cycle;}
\DeclareRobustCommand{\mkW}{\tikz[baseline=-0.6ex]\fill[famW] (-2.1pt,-2.1pt) rectangle (2.1pt,2.1pt);}
\definecolor{famQ}{HTML}{B04AA0} %
\DeclareRobustCommand{\mkQ}{\tikz[baseline=-0.6ex]\fill[famQ] (0,2.6pt) -- (2.6pt,0) -- (0,-2.6pt) -- (-2.6pt,0) -- cycle;}

\newcommand{\yes}{\textcolor{green!55!black}{\ding{51}}}
\newcommand{\no}{\textcolor{red!75!black}{\ding{55}}}

\newcommand{\myparagraph}[1]{\vspace{.2em}\noindent\textbf{#1}\hspace{.5em}}

\setres{ab.guided.d}{0.087}
\setres{ab.guided.delta}{+0.087 [$-$0.005, +0.210]}
\setres{ab.guided.dice}{0.675}
\setres{ab.guided.min}{2.4}
\setres{ab.guided.usd}{0.76}
\setres{ab.n}{18}
\setres{ab.no3d.delta}{$-$0.024 [$-$0.063, +0.012]}
\setres{ab.no3d.dice}{0.564}
\setres{ab.no3d.min}{2.8}
\setres{ab.no3d.usd}{0.77}
\setres{ab.noguide.delta}{$-$0.018 [$-$0.047, +0.011]}
\setres{ab.noguide.dice}{0.570}
\setres{ab.noguide.min}{2.6}
\setres{ab.noguide.usd}{0.75}
\setres{ab.parity.delta}{--}
\setres{ab.parity.dice}{0.587}
\setres{ab.parity.min}{2.7}
\setres{ab.parity.usd}{0.84}
\setres{ab.python.delta}{$-$0.002 [$-$0.030, +0.023]}
\setres{ab.python.dice}{0.586}
\setres{ab.python.min}{2.6}
\setres{ab.python.usd}{0.75}
\setres{e1.deepseek.all.ci}{[0.381, 0.424]}
\setres{e1.deepseek.all.dice}{0.402}
\setres{e1.deepseek.all.nsd}{0.398}
\setres{e1.deepseek.all.pm}{0.022}
\setres{e1.deepseek.bladder.ci}{[0.401, 0.490]}
\setres{e1.deepseek.bladder.dice}{0.446}
\setres{e1.deepseek.bladder.nsd}{0.495}
\setres{e1.deepseek.dental.ci}{[0.277, 0.345]}
\setres{e1.deepseek.dental.dice}{0.311}
\setres{e1.deepseek.dental.nsd}{0.301}
\setres{e1.deepseek.liver.ci}{[0.419, 0.483]}
\setres{e1.deepseek.liver.dice}{0.451}
\setres{e1.deepseek.liver.nsd}{0.398}
\setres{e1.deepseek.n}{359}
\setres{e1.deepseek.n.bladder}{218}
\setres{e1.deepseek.n.dental}{52}
\setres{e1.deepseek.n.liver}{89}
\setres{e1.deepseek.tier.E}{0.763}
\setres{e1.deepseek.tier.H}{0.108}
\setres{e1.deepseek.tier.M}{0.300}
\setres{e1.fable.all.ci}{[0.625, 0.663]}
\setres{e1.fable.all.dice}{0.644}
\setres{e1.fable.all.nsd}{0.664}
\setres{e1.fable.all.pm}{0.019}
\setres{e1.fable.bladder.ci}{[0.563, 0.642]}
\setres{e1.fable.bladder.dice}{0.603}
\setres{e1.fable.bladder.nsd}{0.680}
\setres{e1.fable.dental.ci}{[0.680, 0.746]}
\setres{e1.fable.dental.dice}{0.713}
\setres{e1.fable.dental.nsd}{0.727}
\setres{e1.fable.liver.ci}{[0.593, 0.638]}
\setres{e1.fable.liver.dice}{0.616}
\setres{e1.fable.liver.nsd}{0.583}
\setres{e1.fable.n}{334}
\setres{e1.fable.n.bladder}{219}
\setres{e1.fable.n.dental}{26}
\setres{e1.fable.n.liver}{89}
\setres{e1.fable.tier.E}{0.871}
\setres{e1.fable.tier.H}{0.398}
\setres{e1.fable.tier.M}{0.705}
\setres{e1.gap.easy}{0.07}
\setres{e1.glm.all.ci}{[0.349, 0.399]}
\setres{e1.glm.all.dice}{0.374}
\setres{e1.glm.all.nsd}{0.374}
\setres{e1.glm.all.pm}{0.025}
\setres{e1.glm.bladder.ci}{[0.380, 0.471]}
\setres{e1.glm.bladder.dice}{0.425}
\setres{e1.glm.bladder.nsd}{0.484}
\setres{e1.glm.dental.ci}{[0.178, 0.272]}
\setres{e1.glm.dental.dice}{0.225}
\setres{e1.glm.dental.nsd}{0.217}
\setres{e1.glm.liver.ci}{[0.435, 0.508]}
\setres{e1.glm.liver.dice}{0.472}
\setres{e1.glm.liver.nsd}{0.420}
\setres{e1.glm.n}{359}
\setres{e1.glm.n.bladder}{219}
\setres{e1.glm.n.dental}{51}
\setres{e1.glm.n.liver}{89}
\setres{e1.glm.tier.E}{0.683}
\setres{e1.glm.tier.H}{0.085}
\setres{e1.glm.tier.M}{0.289}
\setres{e1.haiku.all.ci}{[0.404, 0.445]}
\setres{e1.haiku.all.dice}{0.425}
\setres{e1.haiku.all.nsd}{0.424}
\setres{e1.haiku.all.pm}{0.021}
\setres{e1.haiku.bladder.ci}{[0.410, 0.504]}
\setres{e1.haiku.bladder.dice}{0.457}
\setres{e1.haiku.bladder.nsd}{0.502}
\setres{e1.haiku.dental.ci}{[0.309, 0.363]}
\setres{e1.haiku.dental.dice}{0.336}
\setres{e1.haiku.dental.nsd}{0.317}
\setres{e1.haiku.liver.ci}{[0.452, 0.512]}
\setres{e1.haiku.liver.dice}{0.482}
\setres{e1.haiku.liver.nsd}{0.452}
\setres{e1.haiku.n}{360}
\setres{e1.haiku.n.bladder}{219}
\setres{e1.haiku.n.dental}{52}
\setres{e1.haiku.n.liver}{89}
\setres{e1.haiku.tier.E}{0.809}
\setres{e1.haiku.tier.H}{0.094}
\setres{e1.haiku.tier.M}{0.364}
\setres{e1.luna.all.ci}{[0.420, 0.460]}
\setres{e1.luna.all.dice}{0.439}
\setres{e1.luna.all.nsd}{0.448}
\setres{e1.luna.all.pm}{0.020}
\setres{e1.luna.bladder.ci}{[0.375, 0.467]}
\setres{e1.luna.bladder.dice}{0.420}
\setres{e1.luna.bladder.nsd}{0.481}
\setres{e1.luna.dental.ci}{[0.423, 0.478]}
\setres{e1.luna.dental.dice}{0.451}
\setres{e1.luna.dental.nsd}{0.448}
\setres{e1.luna.liver.ci}{[0.420, 0.475]}
\setres{e1.luna.liver.dice}{0.447}
\setres{e1.luna.liver.nsd}{0.416}
\setres{e1.luna.n}{360}
\setres{e1.luna.n.bladder}{219}
\setres{e1.luna.n.dental}{52}
\setres{e1.luna.n.liver}{89}
\setres{e1.luna.tier.E}{0.797}
\setres{e1.luna.tier.H}{0.213}
\setres{e1.luna.tier.M}{0.356}
\setres{e1.opoints.all.ci}{[0.741, 0.760]}
\setres{e1.opoints.all.dice}{0.751}
\setres{e1.opoints.all.nsd}{0.777}
\setres{e1.opoints.all.pm}{0.009}
\setres{e1.opoints.bladder.ci}{[0.769, 0.803]}
\setres{e1.opoints.bladder.dice}{0.787}
\setres{e1.opoints.bladder.nsd}{0.908}
\setres{e1.opoints.dental.ci}{[0.716, 0.748]}
\setres{e1.opoints.dental.dice}{0.731}
\setres{e1.opoints.dental.nsd}{0.726}
\setres{e1.opoints.liver.ci}{[0.718, 0.748]}
\setres{e1.opoints.liver.dice}{0.734}
\setres{e1.opoints.liver.nsd}{0.696}
\setres{e1.opoints.tier.E}{0.838}
\setres{e1.opoints.tier.H}{0.519}
\setres{e1.opoints.tier.M}{0.861}
\setres{e1.opus.all.ci}{[0.594, 0.630]}
\setres{e1.opus.all.dice}{0.612}
\setres{e1.opus.all.nsd}{0.626}
\setres{e1.opus.all.pm}{0.018}
\setres{e1.opus.bladder.ci}{[0.549, 0.631]}
\setres{e1.opus.bladder.dice}{0.591}
\setres{e1.opus.bladder.nsd}{0.668}
\setres{e1.opus.dental.ci}{[0.624, 0.674]}
\setres{e1.opus.dental.dice}{0.649}
\setres{e1.opus.dental.nsd}{0.653}
\setres{e1.opus.liver.ci}{[0.572, 0.620]}
\setres{e1.opus.liver.dice}{0.596}
\setres{e1.opus.liver.nsd}{0.555}
\setres{e1.opus.n}{360}
\setres{e1.opus.n.bladder}{219}
\setres{e1.opus.n.dental}{52}
\setres{e1.opus.n.liver}{89}
\setres{e1.opus.tier.E}{0.862}
\setres{e1.opus.tier.H}{0.321}
\setres{e1.opus.tier.M}{0.694}
\setres{e1.oracle.all.ci}{[0.787, 0.800]}
\setres{e1.oracle.all.dice}{0.793}
\setres{e1.oracle.all.nsd}{0.827}
\setres{e1.oracle.all.pm}{0.007}
\setres{e1.oracle.bladder.ci}{[0.817, 0.840]}
\setres{e1.oracle.bladder.dice}{0.829}
\setres{e1.oracle.bladder.nsd}{0.939}
\setres{e1.oracle.dental.ci}{[0.792, 0.814]}
\setres{e1.oracle.dental.dice}{0.803}
\setres{e1.oracle.dental.nsd}{0.826}
\setres{e1.oracle.liver.ci}{[0.736, 0.760]}
\setres{e1.oracle.liver.dice}{0.749}
\setres{e1.oracle.liver.nsd}{0.716}
\setres{e1.oracle.tier.E}{0.923}
\setres{e1.oracle.tier.H}{0.537}
\setres{e1.oracle.tier.M}{0.885}
\setres{e1.point.all.ci}{[0.532, 0.565]}
\setres{e1.point.all.dice}{0.549}
\setres{e1.point.all.nsd}{0.545}
\setres{e1.point.all.pm}{0.016}
\setres{e1.point.bladder.ci}{[0.507, 0.580]}
\setres{e1.point.bladder.dice}{0.545}
\setres{e1.point.bladder.nsd}{0.609}
\setres{e1.point.dental.ci}{[0.493, 0.535]}
\setres{e1.point.dental.dice}{0.514}
\setres{e1.point.dental.nsd}{0.504}
\setres{e1.point.liver.ci}{[0.562, 0.612]}
\setres{e1.point.liver.dice}{0.588}
\setres{e1.point.liver.nsd}{0.521}
\setres{e1.point.tier.E}{0.635}
\setres{e1.point.tier.H}{0.345}
\setres{e1.point.tier.M}{0.692}
\setres{e1.qwen.all.ci}{[0.421, 0.465]}
\setres{e1.qwen.all.dice}{0.443}
\setres{e1.qwen.all.nsd}{0.439}
\setres{e1.qwen.all.pm}{0.022}
\setres{e1.qwen.bladder.ci}{[0.485, 0.574]}
\setres{e1.qwen.bladder.dice}{0.530}
\setres{e1.qwen.bladder.nsd}{0.591}
\setres{e1.qwen.dental.ci}{[0.221, 0.302]}
\setres{e1.qwen.dental.dice}{0.260}
\setres{e1.qwen.dental.nsd}{0.246}
\setres{e1.qwen.liver.ci}{[0.510, 0.566]}
\setres{e1.qwen.liver.dice}{0.538}
\setres{e1.qwen.liver.nsd}{0.479}
\setres{e1.qwen.n}{360}
\setres{e1.qwen.n.bladder}{219}
\setres{e1.qwen.n.dental}{52}
\setres{e1.qwen.n.liver}{89}
\setres{e1.qwen.tier.E}{0.755}
\setres{e1.qwen.tier.H}{0.085}
\setres{e1.qwen.tier.M}{0.368}
\setres{e1.sam3.all.ci}{[0.052, 0.072]}
\setres{e1.sam3.all.dice}{0.062}
\setres{e1.sam3.all.nsd}{0.056}
\setres{e1.sam3.all.pm}{0.010}
\setres{e1.sam3.bladder.ci}{[0.044, 0.086]}
\setres{e1.sam3.bladder.dice}{0.064}
\setres{e1.sam3.bladder.nsd}{0.074}
\setres{e1.sam3.dental.ci}{[0.001, 0.002]}
\setres{e1.sam3.dental.dice}{0.001}
\setres{e1.sam3.dental.nsd}{0.003}
\setres{e1.sam3.liver.ci}{[0.100, 0.143]}
\setres{e1.sam3.liver.dice}{0.120}
\setres{e1.sam3.liver.nsd}{0.090}
\setres{e1.sam3.tier.E}{0.166}
\setres{e1.sam3.tier.H}{0.000}
\setres{e1.sam3.tier.M}{0.032}
\setres{e1.sol.all.ci}{[0.635, 0.666]}
\setres{e1.sol.all.dice}{0.650}
\setres{e1.sol.all.nsd}{0.680}
\setres{e1.sol.all.pm}{0.015}
\setres{e1.sol.bladder.ci}{[0.648, 0.711]}
\setres{e1.sol.bladder.dice}{0.680}
\setres{e1.sol.bladder.nsd}{0.786}
\setres{e1.sol.dental.ci}{[0.637, 0.684]}
\setres{e1.sol.dental.dice}{0.661}
\setres{e1.sol.dental.nsd}{0.672}
\setres{e1.sol.liver.ci}{[0.586, 0.634]}
\setres{e1.sol.liver.dice}{0.610}
\setres{e1.sol.liver.nsd}{0.582}
\setres{e1.sol.n}{360}
\setres{e1.sol.n.bladder}{219}
\setres{e1.sol.n.dental}{52}
\setres{e1.sol.n.liver}{89}
\setres{e1.sol.tier.E}{0.857}
\setres{e1.sol.tier.H}{0.363}
\setres{e1.sol.tier.M}{0.728}
\setres{e1.voxtell.all.ci}{[0.664, 0.687]}
\setres{e1.voxtell.all.dice}{0.675}
\setres{e1.voxtell.all.nsd}{0.692}
\setres{e1.voxtell.all.pm}{0.011}
\setres{e1.voxtell.bladder.ci}{[0.801, 0.839]}
\setres{e1.voxtell.bladder.dice}{0.821}
\setres{e1.voxtell.bladder.nsd}{0.916}
\setres{e1.voxtell.dental.ci}{[0.528, 0.578]}
\setres{e1.voxtell.dental.dice}{0.553}
\setres{e1.voxtell.dental.nsd}{0.541}
\setres{e1.voxtell.liver.ci}{[0.639, 0.664]}
\setres{e1.voxtell.liver.dice}{0.652}
\setres{e1.voxtell.liver.nsd}{0.620}
\setres{e1.voxtell.tier.E}{0.793}
\setres{e1.voxtell.tier.H}{0.311}
\setres{e1.voxtell.tier.M}{0.760}
\setres{e1r.opus.range}{0.000--0.062}
\setres{e1r.opus.runs}{0.587 / 0.570 / 0.570}
\setres{e1r.opus.sd}{0.031}
\setres{e2.ah.all}{0.615}
\setres{e2.ah.bladder}{0.532}
\setres{e2.ah.dental}{0.637}
\setres{e2.ah.liver}{0.676}
\setres{e2.ah.video}{0.981}
\setres{e2.ar.all}{0.578}
\setres{e2.ar.bladder}{0.518}
\setres{e2.ar.dental}{0.603}
\setres{e2.ar.liver}{0.614}
\setres{e2.ar.video}{0.844}
\setres{e2.deepseek.ah.all}{\resgrey}
\setres{e2.deepseek.ah.bladder}{\resgrey}
\setres{e2.deepseek.ah.dental}{\resgrey}
\setres{e2.deepseek.ah.liver}{\resgrey}
\setres{e2.deepseek.ar.all}{0.341}
\setres{e2.deepseek.ar.bladder}{0.325}
\setres{e2.deepseek.ar.dental}{0.303}
\setres{e2.deepseek.ar.liver}{0.396}
\setres{e2.deepseek.d.all}{$-$0.375}
\setres{e2.deepseek.d.bladder}{$-$0.349}
\setres{e2.deepseek.d.dental}{$-$0.444}
\setres{e2.deepseek.d.liver}{$-$0.330}
\setres{e2.deepseek.delta.all}{$-$0.375 [$-$0.439, $-$0.307]}
\setres{e2.deepseek.wi.all}{\resgrey}
\setres{e2.deepseek.wi.bladder}{\resgrey}
\setres{e2.deepseek.wi.dental}{\resgrey}
\setres{e2.deepseek.wi.liver}{\resgrey}
\setres{e2.deepseek.wi.short}{\resgrey}
\setres{e2.deepseek.within}{1}
\setres{e2.delta.all}{$-$0.138 [$-$0.213, $-$0.068]}
\setres{e2.delta.bladder}{$-$0.156 [$-$0.340, +0.009]}
\setres{e2.delta.dental}{$-$0.144 [$-$0.189, $-$0.083]}
\setres{e2.delta.liver}{$-$0.113 [$-$0.233, +0.007]}
\setres{e2.delta.video}{$-$0.067 [$-$0.132, $-$0.013]}
\setres{e2.fable.ah.all}{0.657}
\setres{e2.fable.ah.bladder}{0.560}
\setres{e2.fable.ah.dental}{0.672}
\setres{e2.fable.ah.liver}{0.740}
\setres{e2.fable.ar.all}{0.599}
\setres{e2.fable.ar.bladder}{0.502}
\setres{e2.fable.ar.dental}{0.642}
\setres{e2.fable.ar.liver}{0.653}
\setres{e2.fable.d.all}{$-$0.117}
\setres{e2.fable.d.bladder}{$-$0.173}
\setres{e2.fable.d.bladder.ci}{$-$0.173 [$-$0.347, $-$0.015]}
\setres{e2.fable.d.dental}{$-$0.105}
\setres{e2.fable.d.dental.ci}{$-$0.105 [$-$0.160, $-$0.010]}
\setres{e2.fable.d.liver}{$-$0.074}
\setres{e2.fable.d.liver.ci}{$-$0.074 [$-$0.132, $-$0.016]}
\setres{e2.fable.decision}{not a reader}
\setres{e2.fable.decision.bladder}{inconclusive}
\setres{e2.fable.decision.dental}{not a reader}
\setres{e2.fable.decision.liver}{inconclusive}
\setres{e2.fable.delta.all}{$-$0.117 [$-$0.183, $-$0.055]}
\setres{e2.fable.joint}{4}
\setres{e2.fable.wi.all}{0.84 [0.73, 0.93]}
\setres{e2.fable.wi.bladder}{0.72}
\setres{e2.fable.wi.bladder.ci}{0.72 [0.43, 0.98]}
\setres{e2.fable.wi.dental}{0.83}
\setres{e2.fable.wi.dental.ci}{0.83 [0.76, 0.93]}
\setres{e2.fable.wi.liver}{0.97}
\setres{e2.fable.wi.liver.ci}{0.97 [0.87, 1.10]}
\setres{e2.fable.wi.short}{0.84}
\setres{e2.fable.within}{5}
\setres{e2.glm.ah.all}{\resgrey}
\setres{e2.glm.ah.bladder}{\resgrey}
\setres{e2.glm.ah.dental}{\resgrey}
\setres{e2.glm.ah.liver}{\resgrey}
\setres{e2.glm.ar.all}{0.253}
\setres{e2.glm.ar.bladder}{0.310}
\setres{e2.glm.ar.dental}{0.108}
\setres{e2.glm.ar.liver}{0.342}
\setres{e2.glm.d.all}{$-$0.463}
\setres{e2.glm.d.bladder}{$-$0.364}
\setres{e2.glm.d.dental}{$-$0.639}
\setres{e2.glm.d.liver}{$-$0.384}
\setres{e2.glm.delta.all}{$-$0.463 [$-$0.563, $-$0.359]}
\setres{e2.glm.wi.all}{\resgrey}
\setres{e2.glm.wi.bladder}{\resgrey}
\setres{e2.glm.wi.dental}{\resgrey}
\setres{e2.glm.wi.liver}{\resgrey}
\setres{e2.glm.wi.short}{\resgrey}
\setres{e2.glm.within}{0}
\setres{e2.haiku.ah.all}{\resgrey}
\setres{e2.haiku.ah.bladder}{\resgrey}
\setres{e2.haiku.ah.dental}{\resgrey}
\setres{e2.haiku.ah.liver}{\resgrey}
\setres{e2.haiku.ar.all}{0.408}
\setres{e2.haiku.ar.bladder}{0.416}
\setres{e2.haiku.ar.dental}{0.324}
\setres{e2.haiku.ar.liver}{0.483}
\setres{e2.haiku.d.all}{$-$0.308}
\setres{e2.haiku.d.bladder}{$-$0.258}
\setres{e2.haiku.d.dental}{$-$0.423}
\setres{e2.haiku.d.liver}{$-$0.244}
\setres{e2.haiku.delta.all}{$-$0.308 [$-$0.392, $-$0.228]}
\setres{e2.haiku.wi.all}{\resgrey}
\setres{e2.haiku.wi.bladder}{\resgrey}
\setres{e2.haiku.wi.dental}{\resgrey}
\setres{e2.haiku.wi.liver}{\resgrey}
\setres{e2.haiku.wi.short}{\resgrey}
\setres{e2.haiku.within}{3}
\setres{e2.hh.all}{0.783}
\setres{e2.hh.bladder}{0.781}
\setres{e2.hh.dental}{0.806}
\setres{e2.hh.liver}{0.762}
\setres{e2.hh.video}{0.978}
\setres{e2.hr.all}{0.716}
\setres{e2.hr.bladder}{0.674}
\setres{e2.hr.dental}{0.747}
\setres{e2.hr.liver}{0.727}
\setres{e2.hr.video}{0.911}
\setres{e2.luna.ah.all}{\resgrey}
\setres{e2.luna.ah.bladder}{\resgrey}
\setres{e2.luna.ah.dental}{\resgrey}
\setres{e2.luna.ah.liver}{\resgrey}
\setres{e2.luna.ar.all}{0.412}
\setres{e2.luna.ar.bladder}{0.304}
\setres{e2.luna.ar.dental}{0.478}
\setres{e2.luna.ar.liver}{0.454}
\setres{e2.luna.d.all}{$-$0.304}
\setres{e2.luna.d.bladder}{$-$0.370}
\setres{e2.luna.d.dental}{$-$0.269}
\setres{e2.luna.d.liver}{$-$0.273}
\setres{e2.luna.delta.all}{$-$0.304 [$-$0.384, $-$0.225]}
\setres{e2.luna.wi.all}{\resgrey}
\setres{e2.luna.wi.bladder}{\resgrey}
\setres{e2.luna.wi.dental}{\resgrey}
\setres{e2.luna.wi.liver}{\resgrey}
\setres{e2.luna.wi.short}{\resgrey}
\setres{e2.luna.within}{4}
\setres{e2.n.bladder}{20}
\setres{e2.n.dental}{6}
\setres{e2.n.liver}{15}
\setres{e2.n.video}{10}
\setres{e2.ntargets}{12}
\setres{e2.opus.ah.all}{0.615}
\setres{e2.opus.ah.bladder}{0.532}
\setres{e2.opus.ah.dental}{0.637}
\setres{e2.opus.ah.liver}{0.676}
\setres{e2.opus.ar.all}{0.578}
\setres{e2.opus.ar.bladder}{0.518}
\setres{e2.opus.ar.dental}{0.603}
\setres{e2.opus.ar.liver}{0.614}
\setres{e2.opus.d.all}{$-$0.138}
\setres{e2.opus.d.bladder}{$-$0.156}
\setres{e2.opus.d.bladder.ci}{$-$0.156 [$-$0.341, +0.008]}
\setres{e2.opus.d.dental}{$-$0.144}
\setres{e2.opus.d.dental.ci}{$-$0.144 [$-$0.189, $-$0.083]}
\setres{e2.opus.d.liver}{$-$0.113}
\setres{e2.opus.d.liver.ci}{$-$0.113 [$-$0.233, +0.007]}
\setres{e2.opus.decision}{not a reader}
\setres{e2.opus.decision.bladder}{not a reader}
\setres{e2.opus.decision.dental}{not a reader}
\setres{e2.opus.decision.liver}{inconclusive}
\setres{e2.opus.delta.all}{$-$0.138 [$-$0.213, $-$0.066]}
\setres{e2.opus.joint}{4}
\setres{e2.opus.wi.all}{0.79 [0.68, 0.89]}
\setres{e2.opus.wi.bladder}{0.68}
\setres{e2.opus.wi.bladder.ci}{0.68 [0.40, 0.90]}
\setres{e2.opus.wi.dental}{0.79}
\setres{e2.opus.wi.dental.ci}{0.79 [0.73, 0.89]}
\setres{e2.opus.wi.liver}{0.89}
\setres{e2.opus.wi.liver.ci}{0.89 [0.71, 1.09]}
\setres{e2.opus.wi.short}{0.79}
\setres{e2.opus.within}{5}
\setres{e2.qwen.ar.all}{0.437}
\setres{e2.qwen.ar.bladder}{0.549}
\setres{e2.qwen.ar.dental}{0.217}
\setres{e2.qwen.ar.liver}{0.544}
\setres{e2.qwen.d.all}{$-$0.279}
\setres{e2.qwen.d.bladder}{$-$0.125}
\setres{e2.qwen.d.dental}{$-$0.530}
\setres{e2.qwen.d.liver}{$-$0.183}
\setres{e2.qwen.delta.all}{$-$0.279 [$-$0.355, $-$0.198]}
\setres{e2.qwen.within}{1}
\setres{e2.sol.ah.all}{0.699}
\setres{e2.sol.ah.bladder}{0.672}
\setres{e2.sol.ah.dental}{0.692}
\setres{e2.sol.ah.liver}{0.732}
\setres{e2.sol.ar.all}{0.669}
\setres{e2.sol.ar.bladder}{0.674}
\setres{e2.sol.ar.dental}{0.681}
\setres{e2.sol.ar.liver}{0.652}
\setres{e2.sol.d.all}{$-$0.047}
\setres{e2.sol.d.bladder}{0.000}
\setres{e2.sol.d.bladder.ci}{$-$0.000 [$-$0.137, +0.083]}
\setres{e2.sol.d.dental}{$-$0.066}
\setres{e2.sol.d.dental.ci}{$-$0.066 [$-$0.156, $-$0.015]}
\setres{e2.sol.d.liver}{$-$0.074}
\setres{e2.sol.d.liver.ci}{$-$0.074 [$-$0.143, $-$0.005]}
\setres{e2.sol.decision}{inconclusive}
\setres{e2.sol.decision.bladder}{inconclusive}
\setres{e2.sol.decision.dental}{not a reader}
\setres{e2.sol.decision.liver}{inconclusive}
\setres{e2.sol.delta.all}{$-$0.047 [$-$0.106, 0.000]}
\setres{e2.sol.joint}{4}
\setres{e2.sol.wi.all}{0.89 [0.81, 0.96]}
\setres{e2.sol.wi.bladder}{0.86}
\setres{e2.sol.wi.bladder.ci}{0.86 [0.67, 1.01]}
\setres{e2.sol.wi.dental}{0.86}
\setres{e2.sol.wi.dental.ci}{0.86 [0.79, 0.91]}
\setres{e2.sol.wi.liver}{0.96}
\setres{e2.sol.wi.liver.ci}{0.96 [0.86, 1.09]}
\setres{e2.sol.wi.short}{0.89}
\setres{e2.sol.within}{7}
\setres{e2.verdict.all}{no}
\setres{e2.verdict.bladder}{no}
\setres{e2.verdict.dental}{no}
\setres{e2.verdict.liver}{no}
\setres{e2.verdict.video}{no}
\setres{e2.wi.all}{0.79 [0.68, 0.89]}
\setres{e2.wi.bladder}{0.68 [0.40, 0.91]}
\setres{e2.wi.dental}{0.79 [0.73, 0.89]}
\setres{e2.wi.liver}{0.89 [0.71, 1.09]}
\setres{e2.wi.video}{1.00 [1.00, 1.01]}
\setres{e3.assisted.min-scan}{2.0}
\setres{e3.assisted.min-target}{0.66}
\setres{e3.assisted.prompts}{8.6}
\setres{e3.best.min-target}{0.89}
\setres{e3.best.usd-target}{0.412}
\setres{e3.deepseek.min-scan}{15.4}
\setres{e3.deepseek.min-target}{4.31}
\setres{e3.deepseek.prompts}{2.3}
\setres{e3.deepseek.tokens}{1327}
\setres{e3.deepseek.tool-min}{0.24}
\setres{e3.deepseek.usd-scan}{0.07}
\setres{e3.deepseek.usd-target}{0.030}
\setres{e3.deepseek.usd-target.short}{0.03}
\setres{e3.deepseek.views}{9.6}
\setres{e3.fable.min-scan}{2.6}
\setres{e3.fable.min-target}{0.89}
\setres{e3.fable.prompts}{3.5}
\setres{e3.fable.tokens}{705}
\setres{e3.fable.tool-min}{0.22}
\setres{e3.fable.usd-scan}{1.46}
\setres{e3.fable.usd-target}{0.715}
\setres{e3.fable.usd-target.short}{0.72}
\setres{e3.fable.views}{4.4}
\setres{e3.glm.min-scan}{13.4}
\setres{e3.glm.min-target}{3.34}
\setres{e3.glm.prompts}{3.7}
\setres{e3.glm.tokens}{1495}
\setres{e3.glm.tool-min}{0.26}
\setres{e3.glm.usd-scan}{0.17}
\setres{e3.glm.usd-target}{0.060}
\setres{e3.glm.usd-target.short}{0.06}
\setres{e3.glm.views}{13.2}
\setres{e3.haiku.min-scan}{2.0}
\setres{e3.haiku.min-target}{0.46}
\setres{e3.haiku.prompts}{1.3}
\setres{e3.haiku.tokens}{437}
\setres{e3.haiku.tool-min}{0.19}
\setres{e3.haiku.usd-scan}{0.03}
\setres{e3.haiku.usd-target}{0.014}
\setres{e3.haiku.usd-target.short}{0.01}
\setres{e3.haiku.views}{2.4}
\setres{e3.human.min-scan}{3.0}
\setres{e3.human.min-target}{0.85}
\setres{e3.human.prompts}{13.1}
\setres{e3.luna.min-scan}{6.4}
\setres{e3.luna.min-target}{2.11}
\setres{e3.luna.prompts}{2.5}
\setres{e3.luna.tokens}{1604}
\setres{e3.luna.tool-min}{0.27}
\setres{e3.luna.usd-scan}{0.06}
\setres{e3.luna.usd-target}{0.024}
\setres{e3.luna.usd-target.short}{0.02}
\setres{e3.luna.views}{7.8}
\setres{e3.opus.min-scan}{3.2}
\setres{e3.opus.min-target}{0.89}
\setres{e3.opus.prompts}{2.7}
\setres{e3.opus.tokens}{821}
\setres{e3.opus.tool-min}{0.21}
\setres{e3.opus.usd-scan}{1.01}
\setres{e3.opus.usd-target}{0.412}
\setres{e3.opus.usd-target.short}{0.41}
\setres{e3.opus.views}{3.5}
\setres{e3.qwen.min-scan}{22.7}
\setres{e3.qwen.min-target}{6.75}
\setres{e3.qwen.prompts}{3.1}
\setres{e3.qwen.tokens}{1167}
\setres{e3.qwen.tool-min}{0.30}
\setres{e3.qwen.usd-scan}{0.47}
\setres{e3.qwen.usd-target}{0.193}
\setres{e3.qwen.usd-target.short}{0.19}
\setres{e3.qwen.views}{4.7}
\setres{e3.sol.min-scan}{4.6}
\setres{e3.sol.min-target}{1.63}
\setres{e3.sol.prompts}{6.3}
\setres{e3.sol.tokens}{926}
\setres{e3.sol.tool-min}{0.30}
\setres{e3.sol.usd-scan}{0.44}
\setres{e3.sol.usd-target}{0.185}
\setres{e3.sol.usd-target.short}{0.18}
\setres{e3.sol.views}{10.3}
\setres{e4.deepseek.c3.breakeven}{53}
\setres{e4.deepseek.c3.dd}{$-$0.175 [$-$0.241, $-$0.114]}
\setres{e4.deepseek.c3.handed}{38}
\setres{e4.deepseek.c3.saved}{58}
\setres{e4.deepseek.c3.saved.ci}{58 [51, 66]}
\setres{e4.deepseek.c3.scratch.breakeven}{59}
\setres{e4.deepseek.c3.scratch.dd}{$-$0.191 [$-$0.268, $-$0.117]}
\setres{e4.deepseek.c3.scratch.handed}{40}
\setres{e4.deepseek.c3.scratch.saved}{56}
\setres{e4.deepseek.c3.scratch.saved.ci}{56 [48, 64]}
\setres{e4.deepseek.c3.scratch.target.s}{63}
\setres{e4.deepseek.c3.scratch.worst}{19}
\setres{e4.deepseek.c3.target.s}{57}
\setres{e4.deepseek.c3.worst}{22}
\setres{e4.deepseek.c4.agent}{0.722}
\setres{e4.deepseek.c4.breakeven}{51}
\setres{e4.deepseek.c4.dd}{$-$0.042 [$-$0.078, $-$0.015]}
\setres{e4.deepseek.c4.dice}{0.713}
\setres{e4.deepseek.c4.handed}{69}
\setres{e4.deepseek.c4.human}{0.854}
\setres{e4.deepseek.c4.n}{16}
\setres{e4.deepseek.c4.saved}{28}
\setres{e4.deepseek.c4.saved.ci}{28 [21, 35]}
\setres{e4.deepseek.c4.scratch.breakeven}{57}
\setres{e4.deepseek.c4.scratch.dd}{$-$0.042 [$-$0.073, $-$0.013]}
\setres{e4.deepseek.c4.scratch.handed}{72}
\setres{e4.deepseek.c4.scratch.saved}{25}
\setres{e4.deepseek.c4.scratch.saved.ci}{25 [17, 34]}
\setres{e4.deepseek.c4.scratch.target.s}{63}
\setres{e4.deepseek.c4.scratch.worst}{3}
\setres{e4.deepseek.c4.share}{45}
\setres{e4.deepseek.c4.target.s}{57}
\setres{e4.deepseek.c4.worst}{6}
\setres{e4.deepseek.c5.breakeven}{0}
\setres{e4.deepseek.c5.dd}{+0.000 [+0.000, +0.000]}
\setres{e4.deepseek.c5.handed}{100}
\setres{e4.deepseek.c5.saved}{0}
\setres{e4.deepseek.c5.saved.ci}{0 [0, 0]}
\setres{e4.deepseek.c5.scratch.breakeven}{0}
\setres{e4.deepseek.c5.scratch.dd}{+0.000 [+0.000, +0.000]}
\setres{e4.deepseek.c5.scratch.handed}{100}
\setres{e4.deepseek.c5.scratch.saved}{0}
\setres{e4.deepseek.c5.scratch.saved.ci}{0 [0, 0]}
\setres{e4.deepseek.c5.scratch.target.s}{63}
\setres{e4.deepseek.c5.scratch.worst}{0}
\setres{e4.deepseek.c5.target.s}{57}
\setres{e4.deepseek.c5.worst}{0}
\setres{e4.deepseek.eaurc}{0.158}
\setres{e4.deepseek.handoff}{99}
\setres{e4.deepseek.keep}{99}
\setres{e4.deepseek.rho}{0.48}
\setres{e4.deepseek.rho.scan}{0.36}
\setres{e4.deepseek.rho.within}{0.29}
\setres{e4.deepseek.rsaved}{0}
\setres{e4.deepseek.saved}{1}
\setres{e4.deepseek.uncommitted}{30}
\setres{e4.deepseek.uncommitted.scratch}{19}
\setres{e4.fable.c3.breakeven}{56}
\setres{e4.fable.c3.dd}{$-$0.060 [$-$0.106, $-$0.020]}
\setres{e4.fable.c3.handed}{17}
\setres{e4.fable.c3.saved}{82}
\setres{e4.fable.c3.saved.ci}{82 [76, 87]}
\setres{e4.fable.c3.scratch.breakeven}{62}
\setres{e4.fable.c3.scratch.dd}{$-$0.071 [$-$0.154, +0.002]}
\setres{e4.fable.c3.scratch.handed}{21}
\setres{e4.fable.c3.scratch.saved}{77}
\setres{e4.fable.c3.scratch.saved.ci}{77 [71, 83]}
\setres{e4.fable.c3.scratch.target.s}{63}
\setres{e4.fable.c3.scratch.worst}{38}
\setres{e4.fable.c3.target.s}{57}
\setres{e4.fable.c3.worst}{49}
\setres{e4.fable.c4.agent}{0.897}
\setres{e4.fable.c4.breakeven}{55}
\setres{e4.fable.c4.dd}{$-$0.004 [$-$0.011, +0.001]}
\setres{e4.fable.c4.dice}{0.875}
\setres{e4.fable.c4.handed}{64}
\setres{e4.fable.c4.human}{0.898}
\setres{e4.fable.c4.n}{18}
\setres{e4.fable.c4.saved}{34}
\setres{e4.fable.c4.saved.ci}{34 [26, 43]}
\setres{e4.fable.c4.scratch.breakeven}{62}
\setres{e4.fable.c4.scratch.dd}{$-$0.003 [$-$0.011, +0.003]}
\setres{e4.fable.c4.scratch.handed}{68}
\setres{e4.fable.c4.scratch.saved}{31}
\setres{e4.fable.c4.scratch.saved.ci}{31 [22, 41]}
\setres{e4.fable.c4.scratch.target.s}{63}
\setres{e4.fable.c4.scratch.worst}{1}
\setres{e4.fable.c4.share}{44}
\setres{e4.fable.c4.target.s}{57}
\setres{e4.fable.c4.worst}{2}
\setres{e4.fable.c5.breakeven}{0}
\setres{e4.fable.c5.dd}{+0.000 [+0.000, +0.000]}
\setres{e4.fable.c5.handed}{100}
\setres{e4.fable.c5.saved}{0}
\setres{e4.fable.c5.saved.ci}{0 [0, 0]}
\setres{e4.fable.c5.scratch.breakeven}{0}
\setres{e4.fable.c5.scratch.dd}{+0.000 [+0.000, +0.000]}
\setres{e4.fable.c5.scratch.handed}{100}
\setres{e4.fable.c5.scratch.saved}{0}
\setres{e4.fable.c5.scratch.saved.ci}{0 [0, 0]}
\setres{e4.fable.c5.scratch.target.s}{63}
\setres{e4.fable.c5.scratch.worst}{0}
\setres{e4.fable.c5.target.s}{57}
\setres{e4.fable.c5.worst}{0}
\setres{e4.fable.eaurc}{0.068}
\setres{e4.fable.handoff}{92}
\setres{e4.fable.keep}{92}
\setres{e4.fable.rho}{0.71}
\setres{e4.fable.rho.scan}{0.58}
\setres{e4.fable.rho.within}{0.52}
\setres{e4.fable.rsaved}{3}
\setres{e4.fable.saved}{8}
\setres{e4.fable.uncommitted}{1}
\setres{e4.fable.uncommitted.scratch}{1}
\setres{e4.glm.c3.breakeven}{48}
\setres{e4.glm.c3.dd}{$-$0.111 [$-$0.170, $-$0.058]}
\setres{e4.glm.c3.handed}{53}
\setres{e4.glm.c3.saved}{40}
\setres{e4.glm.c3.saved.ci}{40 [27, 56]}
\setres{e4.glm.c3.scratch.breakeven}{48}
\setres{e4.glm.c3.scratch.dd}{$-$0.174 [$-$0.262, $-$0.084]}
\setres{e4.glm.c3.scratch.handed}{63}
\setres{e4.glm.c3.scratch.saved}{28}
\setres{e4.glm.c3.scratch.saved.ci}{28 [16, 46]}
\setres{e4.glm.c3.scratch.target.s}{63}
\setres{e4.glm.c3.scratch.worst}{18}
\setres{e4.glm.c3.target.s}{57}
\setres{e4.glm.c3.worst}{25}
\setres{e4.glm.c4.agent}{0.715}
\setres{e4.glm.c4.breakeven}{47}
\setres{e4.glm.c4.dd}{$-$0.032 [$-$0.064, $-$0.007]}
\setres{e4.glm.c4.dice}{0.738}
\setres{e4.glm.c4.handed}{73}
\setres{e4.glm.c4.human}{0.827}
\setres{e4.glm.c4.n}{12}
\setres{e4.glm.c4.saved}{22}
\setres{e4.glm.c4.saved.ci}{22 [15, 32]}
\setres{e4.glm.c4.scratch.breakeven}{51}
\setres{e4.glm.c4.scratch.dd}{$-$0.053 [$-$0.111, $-$0.006]}
\setres{e4.glm.c4.scratch.handed}{79}
\setres{e4.glm.c4.scratch.saved}{17}
\setres{e4.glm.c4.scratch.saved.ci}{17 [9, 28]}
\setres{e4.glm.c4.scratch.target.s}{63}
\setres{e4.glm.c4.scratch.worst}{4}
\setres{e4.glm.c4.share}{52}
\setres{e4.glm.c4.target.s}{57}
\setres{e4.glm.c4.worst}{4}
\setres{e4.glm.c5.breakeven}{62}
\setres{e4.glm.c5.dd}{$-$0.001 [$-$0.001, +0.000]}
\setres{e4.glm.c5.handed}{99}
\setres{e4.glm.c5.saved}{1}
\setres{e4.glm.c5.saved.ci}{1 [0, 3]}
\setres{e4.glm.c5.scratch.breakeven}{62}
\setres{e4.glm.c5.scratch.dd}{$-$0.001 [$-$0.003, +0.000]}
\setres{e4.glm.c5.scratch.handed}{98}
\setres{e4.glm.c5.scratch.saved}{2}
\setres{e4.glm.c5.scratch.saved.ci}{2 [0, 6]}
\setres{e4.glm.c5.scratch.target.s}{63}
\setres{e4.glm.c5.scratch.worst}{0}
\setres{e4.glm.c5.target.s}{57}
\setres{e4.glm.c5.worst}{0}
\setres{e4.glm.eaurc}{0.135}
\setres{e4.glm.handoff}{98}
\setres{e4.glm.keep}{99}
\setres{e4.glm.rho}{0.58}
\setres{e4.glm.rho.scan}{0.40}
\setres{e4.glm.rho.within}{0.28}
\setres{e4.glm.rsaved}{1}
\setres{e4.glm.saved}{1}
\setres{e4.glm.uncommitted}{48}
\setres{e4.glm.uncommitted.scratch}{33}
\setres{e4.haiku.c3.breakeven}{56}
\setres{e4.haiku.c3.dd}{$-$0.102 [$-$0.151, $-$0.059]}
\setres{e4.haiku.c3.handed}{39}
\setres{e4.haiku.c3.saved}{59}
\setres{e4.haiku.c3.saved.ci}{59 [53, 65]}
\setres{e4.haiku.c3.scratch.breakeven}{64}
\setres{e4.haiku.c3.scratch.dd}{$-$0.088 [$-$0.164, $-$0.026]}
\setres{e4.haiku.c3.scratch.handed}{47}
\setres{e4.haiku.c3.scratch.saved}{53}
\setres{e4.haiku.c3.scratch.saved.ci}{53 [45, 60]}
\setres{e4.haiku.c3.scratch.target.s}{63}
\setres{e4.haiku.c3.scratch.worst}{21}
\setres{e4.haiku.c3.target.s}{57}
\setres{e4.haiku.c3.worst}{25}
\setres{e4.haiku.c4.agent}{0.842}
\setres{e4.haiku.c4.breakeven}{62}
\setres{e4.haiku.c4.dd}{$-$0.011 [$-$0.026, $-$0.000]}
\setres{e4.haiku.c4.dice}{0.880}
\setres{e4.haiku.c4.handed}{81}
\setres{e4.haiku.c4.human}{0.937}
\setres{e4.haiku.c4.n}{10}
\setres{e4.haiku.c4.saved}{21}
\setres{e4.haiku.c4.saved.ci}{21 [16, 25]}
\setres{e4.haiku.c4.scratch.breakeven}{70}
\setres{e4.haiku.c4.scratch.dd}{$-$0.015 [$-$0.045, +0.001]}
\setres{e4.haiku.c4.scratch.handed}{82}
\setres{e4.haiku.c4.scratch.saved}{19}
\setres{e4.haiku.c4.scratch.saved.ci}{19 [12, 27]}
\setres{e4.haiku.c4.scratch.target.s}{63}
\setres{e4.haiku.c4.scratch.worst}{0}
\setres{e4.haiku.c4.share}{26}
\setres{e4.haiku.c4.target.s}{57}
\setres{e4.haiku.c4.worst}{0}
\setres{e4.haiku.c5.breakeven}{0}
\setres{e4.haiku.c5.dd}{+0.000 [+0.000, +0.000]}
\setres{e4.haiku.c5.handed}{100}
\setres{e4.haiku.c5.saved}{0}
\setres{e4.haiku.c5.saved.ci}{0 [0, 0]}
\setres{e4.haiku.c5.scratch.breakeven}{0}
\setres{e4.haiku.c5.scratch.dd}{+0.000 [+0.000, +0.000]}
\setres{e4.haiku.c5.scratch.handed}{100}
\setres{e4.haiku.c5.scratch.saved}{0}
\setres{e4.haiku.c5.scratch.saved.ci}{0 [0, 0]}
\setres{e4.haiku.c5.scratch.target.s}{63}
\setres{e4.haiku.c5.scratch.worst}{0}
\setres{e4.haiku.c5.target.s}{57}
\setres{e4.haiku.c5.worst}{0}
\setres{e4.haiku.eaurc}{0.102}
\setres{e4.haiku.handoff}{98}
\setres{e4.haiku.keep}{97}
\setres{e4.haiku.rho}{0.60}
\setres{e4.haiku.rho.scan}{0.29}
\setres{e4.haiku.rho.within}{0.27}
\setres{e4.haiku.rsaved}{1}
\setres{e4.haiku.saved}{3}
\setres{e4.haiku.uncommitted}{34}
\setres{e4.haiku.uncommitted.scratch}{22}
\setres{e4.handoff.scans}{40}
\setres{e4.handoff.targets}{104}
\setres{e4.human.eaurc}{0.063}
\setres{e4.human.rho}{0.20}
\setres{e4.luna.c3.breakeven}{55}
\setres{e4.luna.c3.dd}{$-$0.195 [$-$0.265, $-$0.129]}
\setres{e4.luna.c3.handed}{29}
\setres{e4.luna.c3.saved}{68}
\setres{e4.luna.c3.saved.ci}{68 [57, 79]}
\setres{e4.luna.c3.scratch.breakeven}{60}
\setres{e4.luna.c3.scratch.dd}{$-$0.181 [$-$0.276, $-$0.093]}
\setres{e4.luna.c3.scratch.handed}{30}
\setres{e4.luna.c3.scratch.saved}{66}
\setres{e4.luna.c3.scratch.saved.ci}{66 [50, 81]}
\setres{e4.luna.c3.scratch.target.s}{63}
\setres{e4.luna.c3.scratch.worst}{30}
\setres{e4.luna.c3.target.s}{57}
\setres{e4.luna.c3.worst}{31}
\setres{e4.luna.c4.agent}{0.875}
\setres{e4.luna.c4.breakeven}{53}
\setres{e4.luna.c4.dd}{$-$0.014 [$-$0.028, $-$0.003]}
\setres{e4.luna.c4.dice}{0.794}
\setres{e4.luna.c4.handed}{77}
\setres{e4.luna.c4.human}{0.906}
\setres{e4.luna.c4.n}{11}
\setres{e4.luna.c4.saved}{21}
\setres{e4.luna.c4.saved.ci}{21 [14, 30]}
\setres{e4.luna.c4.scratch.breakeven}{55}
\setres{e4.luna.c4.scratch.dd}{$-$0.006 [$-$0.018, +0.001]}
\setres{e4.luna.c4.scratch.handed}{81}
\setres{e4.luna.c4.scratch.saved}{17}
\setres{e4.luna.c4.scratch.saved.ci}{17 [8, 28]}
\setres{e4.luna.c4.scratch.target.s}{63}
\setres{e4.luna.c4.scratch.worst}{1}
\setres{e4.luna.c4.share}{23}
\setres{e4.luna.c4.target.s}{57}
\setres{e4.luna.c4.worst}{1}
\setres{e4.luna.c5.breakeven}{0}
\setres{e4.luna.c5.dd}{+0.000 [+0.000, +0.000]}
\setres{e4.luna.c5.handed}{100}
\setres{e4.luna.c5.saved}{0}
\setres{e4.luna.c5.saved.ci}{0 [0, 0]}
\setres{e4.luna.c5.scratch.breakeven}{0}
\setres{e4.luna.c5.scratch.dd}{+0.000 [+0.000, +0.000]}
\setres{e4.luna.c5.scratch.handed}{100}
\setres{e4.luna.c5.scratch.saved}{0}
\setres{e4.luna.c5.scratch.saved.ci}{0 [0, 0]}
\setres{e4.luna.c5.scratch.target.s}{63}
\setres{e4.luna.c5.scratch.worst}{0}
\setres{e4.luna.c5.target.s}{57}
\setres{e4.luna.c5.worst}{0}
\setres{e4.luna.eaurc}{0.140}
\setres{e4.luna.handoff}{99}
\setres{e4.luna.keep}{99}
\setres{e4.luna.rho}{0.53}
\setres{e4.luna.rho.scan}{0.44}
\setres{e4.luna.rho.within}{0.25}
\setres{e4.luna.rsaved}{0}
\setres{e4.luna.saved}{1}
\setres{e4.luna.uncommitted}{9}
\setres{e4.luna.uncommitted.scratch}{4}
\setres{e4.opus.c3.breakeven}{56}
\setres{e4.opus.c3.dd}{$-$0.037 [$-$0.077, $-$0.004]}
\setres{e4.opus.c3.handed}{27}
\setres{e4.opus.c3.saved}{72}
\setres{e4.opus.c3.saved.ci}{72 [66, 77]}
\setres{e4.opus.c3.scratch.breakeven}{60}
\setres{e4.opus.c3.scratch.dd}{$-$0.038 [$-$0.121, +0.022]}
\setres{e4.opus.c3.scratch.handed}{25}
\setres{e4.opus.c3.scratch.saved}{72}
\setres{e4.opus.c3.scratch.saved.ci}{72 [66, 76]}
\setres{e4.opus.c3.scratch.target.s}{63}
\setres{e4.opus.c3.scratch.worst}{36}
\setres{e4.opus.c3.target.s}{57}
\setres{e4.opus.c3.worst}{30}
\setres{e4.opus.c4.agent}{0.934}
\setres{e4.opus.c4.breakeven}{58}
\setres{e4.opus.c4.dd}{+0.001 [$-$0.000, +0.002]}
\setres{e4.opus.c4.dice}{0.904}
\setres{e4.opus.c4.handed}{70}
\setres{e4.opus.c4.human}{0.922}
\setres{e4.opus.c4.n}{16}
\setres{e4.opus.c4.saved}{30}
\setres{e4.opus.c4.saved.ci}{30 [24, 35]}
\setres{e4.opus.c4.scratch.breakeven}{68}
\setres{e4.opus.c4.scratch.dd}{+0.002 [+0.000, +0.004]}
\setres{e4.opus.c4.scratch.handed}{72}
\setres{e4.opus.c4.scratch.saved}{30}
\setres{e4.opus.c4.scratch.saved.ci}{30 [24, 34]}
\setres{e4.opus.c4.scratch.target.s}{63}
\setres{e4.opus.c4.scratch.worst}{1}
\setres{e4.opus.c4.share}{32}
\setres{e4.opus.c4.target.s}{57}
\setres{e4.opus.c4.worst}{1}
\setres{e4.opus.c5.breakeven}{0}
\setres{e4.opus.c5.dd}{+0.000 [+0.000, +0.000]}
\setres{e4.opus.c5.handed}{100}
\setres{e4.opus.c5.saved}{0}
\setres{e4.opus.c5.saved.ci}{0 [0, 0]}
\setres{e4.opus.c5.scratch.breakeven}{0}
\setres{e4.opus.c5.scratch.dd}{+0.000 [+0.000, +0.000]}
\setres{e4.opus.c5.scratch.handed}{100}
\setres{e4.opus.c5.scratch.saved}{0}
\setres{e4.opus.c5.scratch.saved.ci}{0 [0, 0]}
\setres{e4.opus.c5.scratch.target.s}{63}
\setres{e4.opus.c5.scratch.worst}{0}
\setres{e4.opus.c5.target.s}{57}
\setres{e4.opus.c5.worst}{0}
\setres{e4.opus.eaurc}{0.063}
\setres{e4.opus.handoff}{62}
\setres{e4.opus.keep}{61}
\setres{e4.opus.rho}{0.72}
\setres{e4.opus.rho.scan}{0.46}
\setres{e4.opus.rho.within}{0.47}
\setres{e4.opus.rsaved}{3}
\setres{e4.opus.saved}{39}
\setres{e4.opus.uncommitted}{7}
\setres{e4.opus.uncommitted.scratch}{6}
\setres{e4.qwen.c4.agent}{0.870}
\setres{e4.qwen.c4.dd}{$-$0.010 [$-$0.029, +0.007]}
\setres{e4.qwen.c4.dice}{0.841}
\setres{e4.qwen.c4.handed}{72}
\setres{e4.qwen.c4.human}{0.826}
\setres{e4.qwen.c4.n}{13}
\setres{e4.qwen.c4.saved}{25}
\setres{e4.qwen.c4.share}{44}
\setres{e4.qwen.eaurc}{0.091}
\setres{e4.qwen.handoff}{88}
\setres{e4.qwen.keep}{88}
\setres{e4.qwen.rho}{0.67}
\setres{e4.qwen.rho.scan}{0.48}
\setres{e4.qwen.rho.within}{0.34}
\setres{e4.qwen.rsaved}{2}
\setres{e4.qwen.saved}{12}
\setres{e4.random.eaurc}{0.218}
\setres{e4.random.handoff}{97}
\setres{e4.random.saved}{3}
\setres{e4.sol.c3.breakeven}{54}
\setres{e4.sol.c3.dd}{$-$0.038 [$-$0.092, +0.006]}
\setres{e4.sol.c3.handed}{17}
\setres{e4.sol.c3.saved}{79}
\setres{e4.sol.c3.saved.ci}{79 [72, 87]}
\setres{e4.sol.c3.scratch.breakeven}{60}
\setres{e4.sol.c3.scratch.dd}{$-$0.012 [$-$0.086, +0.042]}
\setres{e4.sol.c3.scratch.handed}{21}
\setres{e4.sol.c3.scratch.saved}{74}
\setres{e4.sol.c3.scratch.saved.ci}{74 [67, 85]}
\setres{e4.sol.c3.scratch.target.s}{63}
\setres{e4.sol.c3.scratch.worst}{41}
\setres{e4.sol.c3.target.s}{57}
\setres{e4.sol.c3.worst}{50}
\setres{e4.sol.c4.agent}{0.864}
\setres{e4.sol.c4.breakeven}{52}
\setres{e4.sol.c4.dd}{+0.001 [$-$0.008, +0.010]}
\setres{e4.sol.c4.dice}{0.865}
\setres{e4.sol.c4.handed}{67}
\setres{e4.sol.c4.human}{0.864}
\setres{e4.sol.c4.n}{17}
\setres{e4.sol.c4.saved}{30}
\setres{e4.sol.c4.saved.ci}{30 [24, 36]}
\setres{e4.sol.c4.scratch.breakeven}{53}
\setres{e4.sol.c4.scratch.dd}{+0.007 [$-$0.009, +0.022]}
\setres{e4.sol.c4.scratch.handed}{70}
\setres{e4.sol.c4.scratch.saved}{25}
\setres{e4.sol.c4.scratch.saved.ci}{25 [18, 31]}
\setres{e4.sol.c4.scratch.target.s}{63}
\setres{e4.sol.c4.scratch.worst}{3}
\setres{e4.sol.c4.share}{37}
\setres{e4.sol.c4.target.s}{57}
\setres{e4.sol.c4.worst}{3}
\setres{e4.sol.c5.breakeven}{59}
\setres{e4.sol.c5.dd}{$-$0.000 [$-$0.000, +0.000]}
\setres{e4.sol.c5.handed}{99}
\setres{e4.sol.c5.saved}{1}
\setres{e4.sol.c5.saved.ci}{1 [0, 3]}
\setres{e4.sol.c5.scratch.breakeven}{0}
\setres{e4.sol.c5.scratch.dd}{+0.000 [+0.000, +0.000]}
\setres{e4.sol.c5.scratch.handed}{100}
\setres{e4.sol.c5.scratch.saved}{0}
\setres{e4.sol.c5.scratch.saved.ci}{0 [0, 0]}
\setres{e4.sol.c5.scratch.target.s}{63}
\setres{e4.sol.c5.scratch.worst}{0}
\setres{e4.sol.c5.target.s}{57}
\setres{e4.sol.c5.worst}{0}
\setres{e4.sol.eaurc}{0.074}
\setres{e4.sol.handoff}{56}
\setres{e4.sol.keep}{59}
\setres{e4.sol.rho}{0.64}
\setres{e4.sol.rho.scan}{0.33}
\setres{e4.sol.rho.within}{0.30}
\setres{e4.sol.rsaved}{14}
\setres{e4.sol.saved}{41}
\setres{e4.sol.uncommitted}{3}
\setres{e4.sol.uncommitted.scratch}{2}
\setres{e5.assisted.all.dice}{0.737}
\setres{e5.assisted.all.min}{2.0}
\setres{e5.assisted.all.n}{41}
\setres{e5.assisted.all.prompts}{--}
\setres{e5.assisted.bladder.dice}{0.747}
\setres{e5.assisted.bladder.min}{0.3}
\setres{e5.assisted.bladder.n}{20}
\setres{e5.assisted.bladder.prompts}{2.4}
\setres{e5.assisted.dental.dice}{0.815}
\setres{e5.assisted.dental.min}{5.8}
\setres{e5.assisted.dental.n}{4}
\setres{e5.assisted.dental.prompts}{119.0}
\setres{e5.assisted.liver.dice}{0.650}
\setres{e5.assisted.liver.min}{3.0}
\setres{e5.assisted.liver.n}{17}
\setres{e5.assisted.liver.prompts}{42.9}
\setres{e5.assisted.tier.E}{0.927}
\setres{e5.assisted.tier.H}{0.484}
\setres{e5.assisted.tier.M}{0.745}
\setres{e5.assisted.video.dice}{0.845}
\setres{e5.assisted.video.min}{2.0}
\setres{e5.assisted.video.n}{10}
\setres{e5.bladder.dd}{+0.073 [+0.001, +0.144]}
\setres{e5.bladder.n}{10/10}
\setres{e5.bladder.ratio}{0.47 [0.27, 0.81]}
\setres{e5.crossed}{0.63 [0.44, 0.90]}
\setres{e5.crossed.p}{0.010}
\setres{e5.crossed.saving}{37}
\setres{e5.crossed.short}{0.63}
\setres{e5.dd}{+0.036 [$-$0.014, +0.089]}
\setres{e5.dental.dd}{+0.068 [$-$0.031, +0.167]}
\setres{e5.dental.n}{4/2}
\setres{e5.dental.ratio}{0.67 [0.38, 1.18]}
\setres{e5.kept}{30}
\setres{e5.kept.dice}{0.828}
\setres{e5.liver.dd}{$-$0.033 [$-$0.113, +0.071]}
\setres{e5.liver.n}{6/8}
\setres{e5.liver.ratio}{1.15 [0.77, 1.78]}
\setres{e5.paper}{0.66 [0.49, 0.89]}
\setres{e5.ratio}{0.66 [0.49, 0.89]}
\setres{e5.ratio.p}{0.006}
\setres{e5.ratio.short}{0.66}
\setres{e5.saving}{34}
\setres{e5.scan}{0.71 [0.53, 0.95]}
\setres{e5.scan.p}{0.06}
\setres{e5.scratch.all.dice}{0.716}
\setres{e5.scratch.all.min}{3.0}
\setres{e5.scratch.all.n}{38}
\setres{e5.scratch.all.prompts}{--}
\setres{e5.scratch.bladder.dice}{0.674}
\setres{e5.scratch.bladder.min}{0.6}
\setres{e5.scratch.bladder.n}{20}
\setres{e5.scratch.bladder.prompts}{12.3}
\setres{e5.scratch.dental.dice}{0.747}
\setres{e5.scratch.dental.min}{8.9}
\setres{e5.scratch.dental.n}{8}
\setres{e5.scratch.dental.prompts}{144.0}
\setres{e5.scratch.liver.dice}{0.727}
\setres{e5.scratch.liver.min}{3.0}
\setres{e5.scratch.liver.n}{10}
\setres{e5.scratch.liver.prompts}{28.1}
\setres{e5.scratch.tier.E}{0.875}
\setres{e5.scratch.tier.H}{0.534}
\setres{e5.scratch.tier.M}{0.741}
\setres{e5.scratch.video.dice}{0.918}
\setres{e5.scratch.video.min}{2.3}
\setres{e5.scratch.video.n}{10}
\setres{e6.agent.bladder}{0.564}
\setres{e6.agent.bladder.em}{0.568}
\setres{e6.agent.dental}{0.417}
\setres{e6.agent.dental.em}{0.477}
\setres{e6.agent.dental.hard}{0.217}
\setres{e6.agent.hard}{0.243}
\setres{e6.agent.liver}{0.587}
\setres{e6.agent.liver.em}{0.755}
\setres{e6.agent.liver.hard}{0.219}
\setres{e6.hardref.bladder.em}{\resgrey}
\setres{e6.hardref.dental.em}{0.503}
\setres{e6.hardref.dental.hard}{0.548}
\setres{e6.hardref.liver.em}{0.764}
\setres{e6.hardref.liver.hard}{0.626}
\setres{e6.hybrid.bladder}{0.563}
\setres{e6.hybrid.dental}{0.425}
\setres{e6.hybrid.hard}{0.246}
\setres{e6.hybrid.liver}{0.580}
\setres{e6.mix25.bladder.em}{0.609}
\setres{e6.mix25.dental.em}{0.478}
\setres{e6.mix25.dental.hard}{0.421}
\setres{e6.mix25.liver.em}{0.799}
\setres{e6.mix25.liver.hard}{0.270}
\setres{e6.ref25.bladder}{0.550}
\setres{e6.ref25.bladder.em}{0.510}
\setres{e6.ref25.dental}{0.434}
\setres{e6.ref25.dental.em}{0.417}
\setres{e6.ref25.dental.hard}{0.505}
\setres{e6.ref25.hard}{0.518}
\setres{e6.ref25.liver}{0.674}
\setres{e6.ref25.liver.em}{0.739}
\setres{e6.ref25.liver.hard}{0.530}
\setres{e6.ref50.bladder}{0.663}
\setres{e6.ref50.bladder.em}{0.652}
\setres{e6.ref50.dental}{0.492}
\setres{e6.ref50.dental.em}{0.483}
\setres{e6.ref50.dental.hard}{0.501}
\setres{e6.ref50.hard}{0.588}
\setres{e6.ref50.liver}{0.764}
\setres{e6.ref50.liver.em}{0.816}
\setres{e6.ref50.liver.hard}{0.658}
\setres{e6.reference.bladder}{0.706}
\setres{e6.reference.bladder.em}{0.723}
\setres{e6.reference.dental}{0.601}
\setres{e6.reference.dental.em}{0.612}
\setres{e6.reference.dental.hard}{0.537}
\setres{e6.reference.hard}{0.605}
\setres{e6.reference.liver}{0.791}
\setres{e6.reference.liver.em}{0.858}
\setres{e6.reference.liver.hard}{0.677}
\setres{e6.selective.bladder}{\resgrey}
\setres{e6.selective.bladder.em}{\resgrey}
\setres{e6.selective.dental}{\resgrey}
\setres{e6.selective.dental.em}{\resgrey}
\setres{e6.selective.dental.hard}{\resgrey}
\setres{e6.selective.hard}{\resgrey}
\setres{e6.selective.liver}{\resgrey}
\setres{e6.selective.liver.em}{\resgrey}
\setres{e6.selective.liver.hard}{\resgrey}
\setres{e6.test.bladder}{108}
\setres{e6.test.dental}{50}
\setres{e6.test.liver}{44}
\setres{e6.train.bladder}{111}
\setres{e6.train.dental}{52}
\setres{e6.train.liver}{45}
\setres{find.agents.dice.max}{0.85}
\setres{find.agents.dice.min}{0.83}
\setres{find.deepseek.dice}{0.830}
\setres{find.deepseek.rate}{42}
\setres{find.deepseek.rate.E}{78}
\setres{find.deepseek.rate.H}{7}
\setres{find.deepseek.rate.M}{42}
\setres{find.deepseek.rate.h}{35}
\setres{find.deepseek.rate.video}{74}
\setres{find.fable.dice}{0.838}
\setres{find.fable.rate}{69}
\setres{find.fable.rate.E}{93}
\setres{find.fable.rate.H}{30}
\setres{find.fable.rate.M}{78}
\setres{find.fable.rate.h}{63}
\setres{find.fable.rate.video}{96}
\setres{find.glm.dice}{0.843}
\setres{find.glm.rate}{37}
\setres{find.glm.rate.E}{66}
\setres{find.glm.rate.H}{2}
\setres{find.glm.rate.M}{41}
\setres{find.glm.rate.h}{19}
\setres{find.glm.rate.video}{78}
\setres{find.haiku.dice}{0.847}
\setres{find.haiku.rate}{44}
\setres{find.haiku.rate.E}{82}
\setres{find.haiku.rate.H}{2}
\setres{find.haiku.rate.M}{48}
\setres{find.haiku.rate.h}{40}
\setres{find.haiku.rate.video}{77}
\setres{find.human.dice}{0.833}
\setres{find.human.rate}{78}
\setres{find.human.rate.E}{94}
\setres{find.human.rate.H}{44}
\setres{find.human.rate.M}{92}
\setres{find.human.rate.video}{100}
\setres{find.luna.dice}{0.837}
\setres{find.luna.rate}{47}
\setres{find.luna.rate.E}{82}
\setres{find.luna.rate.H}{19}
\setres{find.luna.rate.M}{43}
\setres{find.luna.rate.h}{46}
\setres{find.luna.rate.video}{72}
\setres{find.opoints.dice}{0.852}
\setres{find.opoints.rate}{81}
\setres{find.opus.dice}{0.838}
\setres{find.opus.rate}{68}
\setres{find.opus.rate.E}{91}
\setres{find.opus.rate.H}{33}
\setres{find.opus.rate.M}{77}
\setres{find.opus.rate.h}{65}
\setres{find.opus.rate.video}{92}
\setres{find.oracle.dice}{0.873}
\setres{find.oracle.rate}{86}
\setres{find.point.dice}{0.798}
\setres{find.point.rate}{59}
\setres{find.qwen.dice}{0.835}
\setres{find.qwen.rate}{45}
\setres{find.qwen.rate.E}{74}
\setres{find.qwen.rate.H}{5}
\setres{find.qwen.rate.M}{52}
\setres{find.qwen.rate.h}{46}
\setres{find.qwen.rate.video}{69}
\setres{find.sam3.dice}{0.670}
\setres{find.sam3.rate}{4}
\setres{find.sol.dice}{0.840}
\setres{find.sol.rate}{70}
\setres{find.sol.rate.E}{90}
\setres{find.sol.rate.H}{32}
\setres{find.sol.rate.M}{83}
\setres{find.sol.rate.h}{72}
\setres{find.sol.rate.video}{86}
\setres{find.voxtell.dice}{0.842}
\setres{find.voxtell.rate}{71}
\setres{h.bladder}{40}
\setres{h.dental}{12}
\setres{h.liver}{30}
\setres{h.video}{20}
\setres{loc.common.n}{188}
\setres{loc.deepseek.any}{48}
\setres{loc.deepseek.common}{0.81}
\setres{loc.deepseek.first}{41}
\setres{loc.deepseek.none}{19}
\setres{loc.deepseek.nwithsol}{334}
\setres{loc.deepseek.onfail}{5}
\setres{loc.deepseek.solsame}{0.86}
\setres{loc.deepseek.withsol}{0.78}
\setres{loc.fable.any}{84}
\setres{loc.fable.common}{0.87}
\setres{loc.fable.first}{78}
\setres{loc.fable.none}{2}
\setres{loc.fable.nwithsol}{471}
\setres{loc.fable.onfail}{10}
\setres{loc.fable.solsame}{0.78}
\setres{loc.fable.withsol}{0.79}
\setres{loc.fail.bladder.tumour}{12}
\setres{loc.fail.bladder.tumour.n}{151/1206}
\setres{loc.fail.dental.left-iac}{7}
\setres{loc.fail.dental.left-iac.n}{6/88}
\setres{loc.fail.dental.lower-jawbone}{3}
\setres{loc.fail.dental.lower-jawbone.n}{9/336}
\setres{loc.fail.dental.pharynx}{3}
\setres{loc.fail.dental.pharynx.n}{10/311}
\setres{loc.fail.dental.pulp}{95}
\setres{loc.fail.dental.pulp.n}{120/126}
\setres{loc.fail.dental.right-iac}{15}
\setres{loc.fail.dental.right-iac.n}{13/88}
\setres{loc.fail.dental.tooth-13}{5}
\setres{loc.fail.dental.tooth-13.n}{7/129}
\setres{loc.fail.dental.tooth-36}{7}
\setres{loc.fail.dental.tooth-36.n}{7/100}
\setres{loc.fail.dental.upper-jawbone}{34}
\setres{loc.fail.dental.upper-jawbone.n}{31/91}
\setres{loc.fail.liver.liver}{1}
\setres{loc.fail.liver.liver.n}{7/701}
\setres{loc.fail.liver.portal-vein}{94}
\setres{loc.fail.liver.portal-vein.n}{62/66}
\setres{loc.fail.liver.tumour}{20}
\setres{loc.fail.liver.tumour.n}{95/474}
\setres{loc.glm.any}{49}
\setres{loc.glm.common}{0.80}
\setres{loc.glm.first}{37}
\setres{loc.glm.none}{28}
\setres{loc.glm.nwithsol}{301}
\setres{loc.glm.onfail}{6}
\setres{loc.glm.solsame}{0.85}
\setres{loc.glm.withsol}{0.74}
\setres{loc.haiku.any}{55}
\setres{loc.haiku.common}{0.79}
\setres{loc.haiku.first}{54}
\setres{loc.haiku.none}{26}
\setres{loc.haiku.nwithsol}{429}
\setres{loc.haiku.onfail}{9}
\setres{loc.haiku.solsame}{0.84}
\setres{loc.haiku.withsol}{0.76}
\setres{loc.luna.any}{58}
\setres{loc.luna.common}{0.80}
\setres{loc.luna.first}{51}
\setres{loc.luna.none}{6}
\setres{loc.luna.nwithsol}{403}
\setres{loc.luna.onfail}{10}
\setres{loc.luna.solsame}{0.84}
\setres{loc.luna.withsol}{0.76}
\setres{loc.opus.any}{80}
\setres{loc.opus.common}{0.87}
\setres{loc.opus.first}{73}
\setres{loc.opus.none}{4}
\setres{loc.opus.nwithsol}{570}
\setres{loc.opus.onfail}{9}
\setres{loc.opus.solsame}{0.79}
\setres{loc.opus.withsol}{0.79}
\setres{loc.qwen.any}{53}
\setres{loc.qwen.common}{0.85}
\setres{loc.qwen.first}{45}
\setres{loc.qwen.none}{25}
\setres{loc.qwen.nwithsol}{374}
\setres{loc.qwen.onfail}{4}
\setres{loc.qwen.solsame}{0.84}
\setres{loc.qwen.withsol}{0.80}
\setres{loc.sol.any}{91}
\setres{loc.sol.common}{0.87}
\setres{loc.sol.first}{76}
\setres{loc.sol.none}{3}
\setres{loc.sol.nwithsol}{656}
\setres{loc.sol.onfail}{11}
\setres{loc.sol.solsame}{0.77}
\setres{loc.sol.withsol}{0.77}
\setres{n.assisted.scans}{41}
\setres{n.cases}{360}
\setres{n.human.scans}{82}
\setres{n.reader.pairs}{6}
\setres{n.readers}{4}
\setres{n.scratch.scans}{41}
\setres{n.targets}{857}
\setres{n.targets.all}{947}
\setres{sens.fable.0.025.all}{no}
\setres{sens.fable.0.025.n}{3}
\setres{sens.fable.0.05.all}{no}
\setres{sens.fable.0.05.n}{4}
\setres{sens.fable.0.075.all}{no}
\setres{sens.fable.0.075.n}{4}
\setres{sens.fable.0.1.all}{no}
\setres{sens.fable.0.1.n}{5}
\setres{sens.fable.0.15.all}{no}
\setres{sens.fable.0.15.n}{5}
\setres{sens.fable.0.2.all}{no}
\setres{sens.fable.0.2.n}{6}
\setres{sens.opus.0.025.all}{no}
\setres{sens.opus.0.025.n}{2}
\setres{sens.opus.0.05.all}{no}
\setres{sens.opus.0.05.n}{4}
\setres{sens.opus.0.075.all}{no}
\setres{sens.opus.0.075.n}{4}
\setres{sens.opus.0.1.all}{no}
\setres{sens.opus.0.1.n}{5}
\setres{sens.opus.0.15.all}{no}
\setres{sens.opus.0.15.n}{5}
\setres{sens.opus.0.2.all}{no}
\setres{sens.opus.0.2.n}{5}
\setres{sens.sol.0.025.all}{no}
\setres{sens.sol.0.025.n}{3}
\setres{sens.sol.0.05.all}{no}
\setres{sens.sol.0.05.n}{4}
\setres{sens.sol.0.075.all}{no}
\setres{sens.sol.0.075.n}{5}
\setres{sens.sol.0.1.all}{no}
\setres{sens.sol.0.1.n}{5}
\setres{sens.sol.0.15.all}{no}
\setres{sens.sol.0.15.n}{5}
\setres{sens.sol.0.2.all}{yes}
\setres{sens.sol.0.2.n}{6}
\setres{tot.deepseek.hours}{92}
\setres{tot.deepseek.usd}{27}
\setres{tot.fable.hours}{\resgrey}
\setres{tot.fable.usd}{\resgrey}
\setres{tot.glm.hours}{80}
\setres{tot.glm.usd}{59}
\setres{tot.haiku.hours}{12}
\setres{tot.haiku.usd}{12}
\setres{tot.luna.hours}{39}
\setres{tot.luna.usd}{22}
\setres{tot.opus.hours}{19}
\setres{tot.opus.usd}{363}
\setres{tot.sol.hours}{28}
\setres{tot.sol.usd}{159}
\setres{vid.deepseek.clip}{0.670}
\setres{vid.deepseek.clips}{30}
\setres{vid.deepseek.frame}{0.664}
\setres{vid.deepseek.gallbladder}{0.660}
\setres{vid.deepseek.grasper}{0.759}
\setres{vid.deepseek.liver}{0.591}
\setres{vid.deepseek.min-clip}{17.1}
\setres{vid.deepseek.usd-clip}{0.04}
\setres{vid.fable.clip}{0.861}
\setres{vid.fable.clips}{30}
\setres{vid.fable.frame}{0.857}
\setres{vid.fable.gallbladder}{0.876}
\setres{vid.fable.grasper}{0.916}
\setres{vid.fable.liver}{0.791}
\setres{vid.fable.min-clip}{3.9}
\setres{vid.fable.usd-clip}{0.97}
\setres{vid.glm.clip}{0.670}
\setres{vid.glm.clips}{30}
\setres{vid.glm.frame}{0.663}
\setres{vid.glm.gallbladder}{0.648}
\setres{vid.glm.grasper}{0.739}
\setres{vid.glm.liver}{0.624}
\setres{vid.glm.min-clip}{13.8}
\setres{vid.glm.usd-clip}{0.12}
\setres{vid.haiku.clip}{0.665}
\setres{vid.haiku.clips}{30}
\setres{vid.haiku.frame}{0.660}
\setres{vid.haiku.gallbladder}{0.625}
\setres{vid.haiku.grasper}{0.781}
\setres{vid.haiku.liver}{0.590}
\setres{vid.haiku.min-clip}{3.8}
\setres{vid.haiku.usd-clip}{0.03}
\setres{vid.human.clip}{0.918}
\setres{vid.human.frame}{0.916}
\setres{vid.human.gallbladder}{0.908}
\setres{vid.human.grasper}{0.934}
\setres{vid.human.liver}{0.912}
\setres{vid.human.min-clip}{2.3}
\setres{vid.human.usd-clip}{n/a}
\setres{vid.luna.clip}{0.665}
\setres{vid.luna.clips}{30}
\setres{vid.luna.frame}{0.660}
\setres{vid.luna.gallbladder}{0.718}
\setres{vid.luna.grasper}{0.800}
\setres{vid.luna.liver}{0.478}
\setres{vid.luna.min-clip}{9.0}
\setres{vid.luna.usd-clip}{0.03}
\setres{vid.opus.clip}{0.833}
\setres{vid.opus.clips}{30}
\setres{vid.opus.frame}{0.829}
\setres{vid.opus.gallbladder}{0.830}
\setres{vid.opus.grasper}{0.884}
\setres{vid.opus.liver}{0.784}
\setres{vid.opus.min-clip}{6.2}
\setres{vid.opus.usd-clip}{0.59}
\setres{vid.point.clip}{0.739}
\setres{vid.qwen.clip}{0.633}
\setres{vid.qwen.clips}{30}
\setres{vid.qwen.frame}{0.630}
\setres{vid.qwen.gallbladder}{0.663}
\setres{vid.qwen.grasper}{0.575}
\setres{vid.qwen.liver}{0.661}
\setres{vid.qwen.min-clip}{36.6}
\setres{vid.qwen.usd-clip}{0.50}
\setres{vid.sam3.clip}{0.000}
\setres{vid.sol.clip}{0.791}
\setres{vid.sol.clips}{29}
\setres{vid.sol.frame}{0.788}
\setres{vid.sol.gallbladder}{0.791}
\setres{vid.sol.grasper}{0.927}
\setres{vid.sol.liver}{0.655}
\setres{vid.sol.min-clip}{6.2}
\setres{vid.sol.usd-clip}{0.30}
\sethl{e1.fable.all.dice}{\underline}
\sethl{e1.fable.all.nsd}{\underline}
\sethl{e1.fable.bladder.dice}{\underline}
\sethl{e1.fable.dental.dice}{\textbf}
\sethl{e1.fable.liver.dice}{\textbf}
\sethl{e1.fable.tier.E}{\textbf}
\sethl{e1.fable.tier.H}{\textbf}
\sethl{e1.fable.tier.M}{\underline}
\sethl{e1.opus.tier.E}{\underline}
\sethl{e1.sol.all.dice}{\textbf}
\sethl{e1.sol.all.nsd}{\textbf}
\sethl{e1.sol.bladder.dice}{\textbf}
\sethl{e1.sol.dental.dice}{\underline}
\sethl{e1.sol.liver.dice}{\underline}
\sethl{e1.sol.tier.H}{\underline}
\sethl{e1.sol.tier.M}{\textbf}
\sethl{e2.fable.ar.all}{\underline}
\sethl{e2.fable.ar.dental}{\underline}
\sethl{e2.fable.ar.liver}{\textbf}
\sethl{e2.fable.wi.bladder}{\underline}
\sethl{e2.fable.wi.dental}{\underline}
\sethl{e2.fable.wi.liver}{\textbf}
\sethl{e2.fable.wi.short}{\underline}
\sethl{e2.opus.ar.bladder}{\underline}
\sethl{e2.sol.ar.all}{\textbf}
\sethl{e2.sol.ar.bladder}{\textbf}
\sethl{e2.sol.ar.dental}{\textbf}
\sethl{e2.sol.ar.liver}{\underline}
\sethl{e2.sol.wi.bladder}{\textbf}
\sethl{e2.sol.wi.dental}{\textbf}
\sethl{e2.sol.wi.liver}{\underline}
\sethl{e2.sol.wi.short}{\textbf}
\sethl{e3.haiku.usd-target.short}{\textbf}
\sethl{e3.luna.usd-target.short}{\underline}
\sethl{e4.fable.c4.handed}{\textbf}
\sethl{e4.fable.c4.saved}{\textbf}
\sethl{e4.fable.eaurc}{\underline}
\sethl{e4.fable.rho}{\underline}
\sethl{e4.fable.rho.scan}{\textbf}
\sethl{e4.fable.rho.within}{\textbf}
\sethl{e4.opus.c4.saved}{\underline}
\sethl{e4.opus.eaurc}{\textbf}
\sethl{e4.opus.rho}{\textbf}
\sethl{e4.opus.rho.within}{\underline}
\sethl{e4.qwen.rho.scan}{\underline}
\sethl{e4.sol.c4.handed}{\underline}
\sethl{e4.sol.c4.saved}{\underline}
\sethl{find.fable.rate}{\underline}
\sethl{find.sol.rate}{\textbf}
\sethl{vid.fable.clip}{\textbf}
\sethl{vid.opus.clip}{\underline}
\setsh{e2.fable.wi.liver}
\setsh{e2.sol.ar.all}
\setsh{e2.sol.ar.bladder}
\setsh{e2.sol.wi.liver}
\setres{vol.deepseek.med}{1.08}
\setres{vol.deepseek.iqr}{[0.91, 1.66]}
\setres{vol.deepseek.over}{34}
\setres{vol.deepseek.under}{19}
\setres{vol.deepseek.tier.E.med}{1.08}
\setres{vol.deepseek.tier.E.iqr}{[1.01, 1.21]}
\setres{vol.deepseek.tier.E.over}{21}
\setres{vol.deepseek.tier.E.under}{6}
\setres{vol.deepseek.tier.H.med}{1.09}
\setres{vol.deepseek.tier.H.iqr}{[0.61, 1.93]}
\setres{vol.deepseek.tier.H.over}{39}
\setres{vol.deepseek.tier.H.under}{34}
\setres{vol.deepseek.tier.M.med}{1.09}
\setres{vol.deepseek.tier.M.iqr}{[0.86, 2.17]}
\setres{vol.deepseek.tier.M.over}{42}
\setres{vol.deepseek.tier.M.under}{22}
\setres{vol.fable.med}{0.97}
\setres{vol.fable.iqr}{[0.77, 1.11]}
\setres{vol.fable.over}{18}
\setres{vol.fable.under}{27}
\setres{vol.fable.tier.E.med}{1.03}
\setres{vol.fable.tier.E.iqr}{[0.96, 1.06]}
\setres{vol.fable.tier.E.over}{2}
\setres{vol.fable.tier.E.under}{9}
\setres{vol.fable.tier.H.med}{0.97}
\setres{vol.fable.tier.H.iqr}{[0.68, 1.47]}
\setres{vol.fable.tier.H.over}{33}
\setres{vol.fable.tier.H.under}{39}
\setres{vol.fable.tier.M.med}{0.93}
\setres{vol.fable.tier.M.iqr}{[0.76, 1.12]}
\setres{vol.fable.tier.M.over}{19}
\setres{vol.fable.tier.M.under}{30}
\setres{vol.glm.med}{1.05}
\setres{vol.glm.iqr}{[0.88, 1.63]}
\setres{vol.glm.over}{31}
\setres{vol.glm.under}{21}
\setres{vol.glm.tier.E.med}{1.06}
\setres{vol.glm.tier.E.iqr}{[1.02, 1.13]}
\setres{vol.glm.tier.E.over}{14}
\setres{vol.glm.tier.E.under}{3}
\setres{vol.glm.tier.H.med}{1.15}
\setres{vol.glm.tier.H.iqr}{[0.69, 2.21]}
\setres{vol.glm.tier.H.over}{46}
\setres{vol.glm.tier.H.under}{32}
\setres{vol.glm.tier.M.med}{1.01}
\setres{vol.glm.tier.M.iqr}{[0.76, 2.31]}
\setres{vol.glm.tier.M.over}{35}
\setres{vol.glm.tier.M.under}{28}
\setres{vol.haiku.med}{0.98}
\setres{vol.haiku.iqr}{[0.68, 1.10]}
\setres{vol.haiku.over}{18}
\setres{vol.haiku.under}{33}
\setres{vol.haiku.tier.E.med}{1.04}
\setres{vol.haiku.tier.E.iqr}{[0.97, 1.09]}
\setres{vol.haiku.tier.E.over}{12}
\setres{vol.haiku.tier.E.under}{9}
\setres{vol.haiku.tier.H.med}{0.89}
\setres{vol.haiku.tier.H.iqr}{[0.49, 1.94]}
\setres{vol.haiku.tier.H.over}{38}
\setres{vol.haiku.tier.H.under}{43}
\setres{vol.haiku.tier.M.med}{0.82}
\setres{vol.haiku.tier.M.iqr}{[0.58, 1.05]}
\setres{vol.haiku.tier.M.over}{16}
\setres{vol.haiku.tier.M.under}{48}
\setres{vol.luna.med}{0.97}
\setres{vol.luna.iqr}{[0.63, 1.14]}
\setres{vol.luna.over}{22}
\setres{vol.luna.under}{35}
\setres{vol.luna.tier.E.med}{1.03}
\setres{vol.luna.tier.E.iqr}{[0.97, 1.11]}
\setres{vol.luna.tier.E.over}{13}
\setres{vol.luna.tier.E.under}{10}
\setres{vol.luna.tier.H.med}{0.87}
\setres{vol.luna.tier.H.iqr}{[0.50, 1.77]}
\setres{vol.luna.tier.H.over}{36}
\setres{vol.luna.tier.H.under}{46}
\setres{vol.luna.tier.M.med}{0.84}
\setres{vol.luna.tier.M.iqr}{[0.50, 1.04]}
\setres{vol.luna.tier.M.over}{16}
\setres{vol.luna.tier.M.under}{45}
\setres{vol.opus.med}{0.97}
\setres{vol.opus.iqr}{[0.78, 1.08]}
\setres{vol.opus.over}{16}
\setres{vol.opus.under}{27}
\setres{vol.opus.tier.E.med}{1.02}
\setres{vol.opus.tier.E.iqr}{[0.95, 1.06]}
\setres{vol.opus.tier.E.over}{2}
\setres{vol.opus.tier.E.under}{6}
\setres{vol.opus.tier.H.med}{0.87}
\setres{vol.opus.tier.H.iqr}{[0.57, 1.36]}
\setres{vol.opus.tier.H.over}{28}
\setres{vol.opus.tier.H.under}{43}
\setres{vol.opus.tier.M.med}{0.94}
\setres{vol.opus.tier.M.iqr}{[0.76, 1.09]}
\setres{vol.opus.tier.M.over}{16}
\setres{vol.opus.tier.M.under}{29}
\setres{vol.qwen.med}{1.04}
\setres{vol.qwen.iqr}{[0.86, 1.48]}
\setres{vol.qwen.over}{29}
\setres{vol.qwen.under}{20}
\setres{vol.qwen.tier.E.med}{1.04}
\setres{vol.qwen.tier.E.iqr}{[0.99, 1.11]}
\setres{vol.qwen.tier.E.over}{12}
\setres{vol.qwen.tier.E.under}{8}
\setres{vol.qwen.tier.H.med}{1.11}
\setres{vol.qwen.tier.H.iqr}{[0.74, 2.15]}
\setres{vol.qwen.tier.H.over}{42}
\setres{vol.qwen.tier.H.under}{31}
\setres{vol.qwen.tier.M.med}{1.02}
\setres{vol.qwen.tier.M.iqr}{[0.80, 2.09]}
\setres{vol.qwen.tier.M.over}{37}
\setres{vol.qwen.tier.M.under}{24}
\setres{vol.sol.med}{0.96}
\setres{vol.sol.iqr}{[0.81, 1.10]}
\setres{vol.sol.over}{18}
\setres{vol.sol.under}{25}
\setres{vol.sol.tier.E.med}{1.00}
\setres{vol.sol.tier.E.iqr}{[0.91, 1.05]}
\setres{vol.sol.tier.E.over}{1}
\setres{vol.sol.tier.E.under}{9}
\setres{vol.sol.tier.H.med}{1.10}
\setres{vol.sol.tier.H.iqr}{[0.69, 1.79]}
\setres{vol.sol.tier.H.over}{42}
\setres{vol.sol.tier.H.under}{31}
\setres{vol.sol.tier.M.med}{0.91}
\setres{vol.sol.tier.M.iqr}{[0.74, 1.03]}
\setres{vol.sol.tier.M.over}{12}
\setres{vol.sol.tier.M.under}{30}

\definecolor{cvprblue}{rgb}{0.21,0.49,0.74}
\usepackage[pagebackref,breaklinks,colorlinks,allcolors=cvprblue]{hyperref}

\def\confName{CVPR}
\def\confYear{2027}

\title{Is an AI Agent a Medical Reader? \\ A Controlled Human-Agent Annotation Study for Medical Image Segmentation}

\author{Lorenzo Borghi, Federico Bolelli\\
University of Modena and Reggio Emilia, Italy\\
{\tt\small \{lorenzo.borghi, federico.bolelli\}@unimore.it}}

\begin{document}
\maketitle
\begin{abstract}
General-purpose AI agents can now operate interactive segmentation models: they inspect rendered views, place prompts, and refine the segmentation.
Whether an agent can replace a human annotator remains unclear: agents have only been scored against reference masks, on a few dozen targets, without comparison to experts performing the same task.
We present \study, an open-source annotation platform that registers AI agents alongside human annotators, and use it for a controlled reader study: eight agents and \res{n.readers} expert annotators segment the same scans with the same interactive model, guidelines, tools and instrumentation.
The agents read \res{n.cases} scans and 30 video clips, \res{n.targets.all} targets in CT, cone-beam CT, MRI, and laparoscopic video.
Four findings follow.
(i)~The best agent, GPT-6.1 Sol, comes closest to the human readers on the scans they annotated from scratch (\res{e2.sol.ar.all} against \res{e2.hr.all} Dice; its agreement with them is 89\% of their agreement with each other), and on \res{e2.sol.joint} of \res{e2.ntargets} structures it is as accurate as the readers and agrees with them as closely as they agree with each other.
(ii)~Agents differ mainly in \emph{finding} structures: the first prompt an agent places lands on the target for \res{loc.glm.first}--\res{loc.fable.first}\% of targets, and on the targets every agent finds, the best three agents reach \res{loc.sol.common} Dice and the others \res{loc.haiku.common}--\res{loc.qwen.common}.
(iii)~Agent confidence predicts segmentation accuracy (Spearman's $\rho$ between confidence and Dice up to \res{e4.opus.rho}); masks rated 4--5 of 5 are as accurate as the readers', and if humans redo only the remaining targets, the labels reach human accuracy with \res{e4.sol.c4.saved}\% less human time.
(iv)~Agent labels are useful: correcting them takes \res{e5.crossed.short} of the time needed to annotate from scratch, and on easy and medium structures a network trained on them alone outperforms one trained on expert labels for a quarter of the scans.
A mask costs \res{e3.sol.usd-target.short} dollars.
We release the platform at \url{https://github.com/AImageLab-zip/yggdrasil4}.
\end{abstract}

\section{Introduction}
\label{sec:intro}

\begin{figure}[t]
\centering
\includegraphics[width=\linewidth]{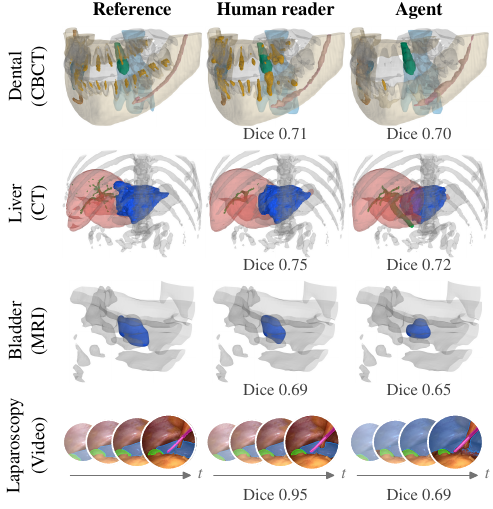}
\caption{\textbf{Same task, same tool, three readers.} The reference, a human reader and an AI agent (GPT-6.1 Sol) on one case of each task. 3D tasks: the targets in color over the surrounding anatomy from the image, in gray; laparoscopy: frames of the clip over time.}
\label{fig:teaser}
\end{figure}

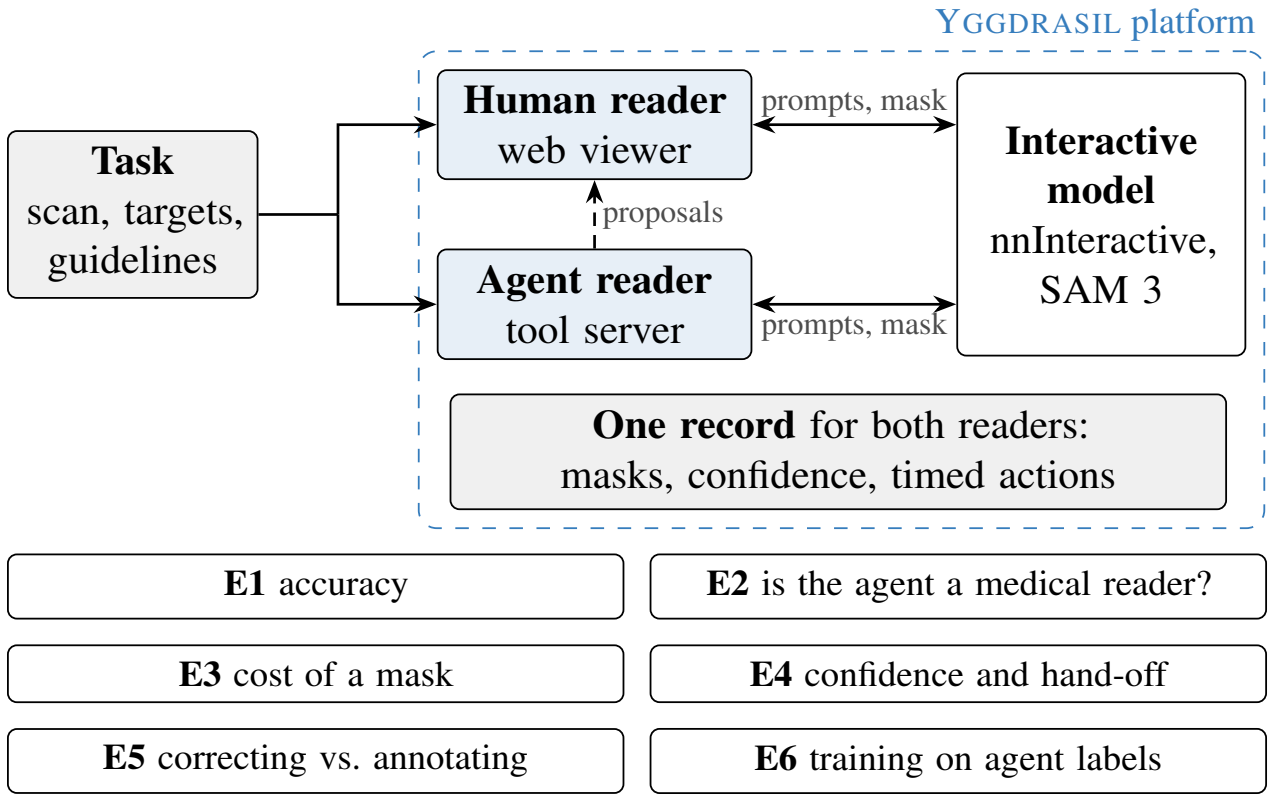
\begin{figure}[t]
\centering
\resizebox{\linewidth}{!}{%
\begin{tikzpicture}[
  font=\small,
  box/.style={draw, rounded corners=2pt, align=center, inner sep=3.5pt, minimum height=8mm},
  act/.style={box, fill=cvprblue!12, text width=22mm},
  dat/.style={box, fill=gray!12},
  chip/.style={draw, rounded corners=2pt, align=center, inner xsep=3pt, inner ysep=3.5pt, fill=white, font=\footnotesize},
  arr/.style={-{Stealth[length=1.8mm]}, semithick},
  lab/.style={font=\scriptsize, inner sep=1.5pt, text=black!70}]
  \node[dat, text width=17mm] (task) at (0,0) {\textbf{Task}\\scan, targets, guidelines};
  \node[act] (human) at (3.6,0.7) {\textbf{Human reader}\\web viewer};
  \node[act] (agent) at (3.6,-0.7) {\textbf{Agent reader}\\tool server};
  \node[box, fill=white, text width=20mm, minimum height=22mm] (model) at (7.55,0) {\textbf{Interactive model}\\\nnint,\\SAM~3};
  \node[dat, text width=58mm, minimum height=6mm] (rec) at (5.5,-1.85) {\textbf{One record} for both readers:\\masks, confidence, timed actions};
  \node[draw=cvprblue, dashed, rounded corners=4pt, inner xsep=4pt, inner ysep=4pt, fit=(human)(agent)(model)(rec)] (plat) {};
  \node[text=cvprblue, anchor=south east, inner sep=2pt, font=\footnotesize] at (plat.north east) {\study platform};
  \coordinate (split) at (1.6,0);
  \draw[semithick] (task.east) -- (split);
  \draw[arr] (split) |- (human.west);
  \draw[arr] (split) |- (agent.west);
  \draw[arr, {Stealth[length=1.8mm]}-{Stealth[length=1.8mm]}] (human.east) -- node[lab, above]{prompts, mask} (human.east -| model.west);
  \draw[arr, {Stealth[length=1.8mm]}-{Stealth[length=1.8mm]}] (agent.east) -- node[lab, below]{prompts, mask} (agent.east -| model.west);
  \draw[arr, densely dashed] (agent.north) -- node[lab, right]{proposals} (human.south);
  \path let \p1=(task.west), \p2=(plat.east), \n1={(\x2-\x1-6pt)/2} in
    node[chip, anchor=west, text width=\n1-6pt] (e1) at (\x1,-2.9) {\textbf{E1} accuracy}
    node[chip, anchor=west, text width=\n1-6pt] (e2) at (\x1+\n1+6pt,-2.9) {\textbf{E2} is the agent a medical reader?}
    node[chip, anchor=west, text width=\n1-6pt] (e3) at (\x1,-3.58) {\textbf{E3} cost of a mask}
    node[chip, anchor=west, text width=\n1-6pt] (e4) at (\x1+\n1+6pt,-3.58) {\textbf{E4} confidence and hand-off}
    node[chip, anchor=west, text width=\n1-6pt] (e5) at (\x1,-4.26) {\textbf{E5} correcting vs.\ annotating}
    node[chip, anchor=west, text width=\n1-6pt] (e6) at (\x1+\n1+6pt,-4.26) {\textbf{E6} training on agent labels};
\end{tikzpicture}}
\caption{\textbf{\study.} A human (web viewer) and an AI agent (tool server) receive the same task and prompt the same interactive model; the platform records both in the same way. The six experiments (E1--E6) use these records. Agent masks can also be shown to humans as starting points (E5).}
\label{fig:design}
\end{figure}

Voxel-wise annotation is the bottleneck of medical image analysis: a single scan can contain dozens of structures, each requiring manual delineation across many slices.
Interactive segmentation models cut this effort to a few prompts per structure~\cite{kirillov2023sam,ma2024medsam,isensee2025nninteractive}, but an expert still has to find the structure, place the prompts and judge the result.
Recent work shows that general-purpose AI agents can perform all three steps: given rendered views of a volume and a promptable model as a tool, an off-the-shelf agent segments named structures across modalities~\cite{isensee2026nnagent}.

This raises a question the first demonstrations cannot answer: \emph{can an agent take the seat of a human annotator?} (\cref{fig:teaser}).
Existing evidence scores agents only against reference masks, on 2D images~\cite{maksudov2026abra,medsamagent2026} or on small 3D benchmarks (51 targets in 14 images in~\cite{isensee2026nnagent}), and the authors of the 3D study state that agents were not compared with human annotators.
A Dice score against a reference says little on its own, because human annotators also disagree with the reference and with each other, by an amount that depends strongly on the structure.
Nor does it say what the labels are worth: how their cost compares with human annotation, whether the agent can tell which of its masks are wrong, and whether a human or a network can build on them.

Answering these questions requires a platform where agents and experts are \emph{exchangeable}: the same scans, the same targets and written guidelines, the same interactive model, and every action timed and logged in the same way.
No annotation tool offers this, so we build it.
\study\footnote{\url{https://yggdrasil4.unimore.it/}} is an open-source annotation platform in which an AI agent is enrolled as one more annotator: it receives the task its human colleagues receive, works through a tool interface that mirrors their viewer, drives the same interactive model, and posts signed masks that enter the same statistics (\cref{fig:design}).
New agents, interactive models and modalities can be registered without changing the study protocol.

On \study we run the first reader study of agents: eight agents from five providers (Anthropic, OpenAI, DeepSeek, Z.ai, Alibaba) annotate \res{n.cases} scans and 30 video clips, covering \res{n.targets.all} targets. The four tasks span dense dental anatomy in held-out cone-beam CT scans; an organ, lesion and vessel in CT; a lesion in MRI; and two organs and an instrument in laparoscopic video. The video task uses a promptable video model. \res{n.readers} expert annotators read a subset, either from scratch or starting from an agent's masks.
The study asks six questions: how accurate agents are (E1), whether an agent is a medical reader (E2), what a mask costs (E3), whether an agent knows when it is wrong (E4), whether correcting its masks is faster than annotating (E5), and whether a network can learn from them (E6).

\myparagraph{Contributions.} In summary, our contributions are:
\begin{itemize}
    \item \textbf{The \study platform.} An open-source medical image annotation platform that treats humans and agents as exchangeable annotators, with a shared task format, interactive model and process log. Each run records every view, prompt, token and cost. Released at \url{https://github.com/AImageLab-zip/yggdrasil4}, it supports annotation across medical imaging domains, with agents as one option;
    \item \textbf{A reader-study protocol for agents}, and, to our knowledge, the first and largest comparison of agents with human annotators in interactive medical image segmentation. An agent counts as a reader when, within a margin fixed in advance, its agreement with human readers is not lower than their agreement with each other~\cite{williams1976index} and its accuracy is not lower than theirs;
    \item \textbf{Empirical findings.}
    (1)~The best agent comes within 0.05 Dice of expert readers (\res{e2.sol.d.all}) and meets both reader criteria on \res{e2.sol.joint} of \res{e2.ntargets} structures.
    (2)~Agents differ mainly in finding structures: once their first prompt is on a structure, the strongest agents achieve similar delineation accuracy, while all agents struggle to delineate thin, branching structures.
    (3)~Stated confidence is informative, more so than the readers' own: handing to humans only the targets an agent rates below 4 of 5, a rule fixed in advance, saves \res{e4.sol.c4.saved}\% of human time at human accuracy.
    (4)~Agent masks are useful labels: starting from them saves readers a third of their time, and on easy and medium structures a network trained on them alone outperforms one trained on expert labels for a quarter of the scans, at \res{e3.sol.usd-target.short} dollars per mask.
\end{itemize}

\section{Related Work}
\label{sec:related}

\myparagraph{Interactive segmentation and its human studies.}
Promptable models segment an object from clicks, boxes or scribbles~\cite{xu2016deep,sofiiuk2022ritm,kirillov2023sam,ravi2024sam2}, with medical variants in 2D~\cite{ma2024medsam} and 3D~\cite{wang2023sammed3d,du2024segvol,he2025vista3d,ma2025medsam2}; \nnint~\cite{isensee2025nninteractive} accepts points, boxes, scribbles and lassos in any plane and returns a 3D mask.
These models are evaluated almost exclusively with \emph{simulated} users that place prompts using the reference mask.
Studies with real annotators are rare~\cite{benenson2019large}; in medical imaging, non-experts correcting an algorithm's 3D segmentations have matched expert quality~\cite{heim2018crowd}; work on annotation cost has measured real annotation time against the accuracy it buys~\cite{bearman2016point,lin2016scribblesup,acuna2018polyrnnpp}.
We follow this tradition and extend it to a new kind of user.

\myparagraph{Agents that segment.}
Language models act as agents by interleaving reasoning with tool calls~\cite{yao2023react,schick2023toolformer} and compose vision models through generated programs~\cite{suris2023vipergpt}. They have been coupled to segmentation as reasoning modules that emit masks~\cite{lai2024lisa}, as planners that select and call models~\cite{li2024mmedagent}, as policies trained to prompt SAM over several turns~\cite{medsamagent2026}, and as text interfaces to a 3D model~\cite{rokuss2025voxtell}.
Closest to us, nnInteractive Agent~\cite{isensee2026nnagent} gives unmodified coding agents a tool server around \nnint and reports Dice 0.81--0.86 on 51 targets, close to results from simulated users with the same prompt budget.
It establishes that agents \emph{can} annotate; it does not compare them with experts or measure what their labels are worth, and it names the agent's self-assessment as the most direct route to better results.
We adapt its tool server for our reader study (\cref{tab:related}).

\myparagraph{Agents as annotators and as benchmarked users.}
LLMs replace crowd workers for some text labeling~\cite{gilardi2023chatgpt}, and agents are benchmarked on code repositories~\cite{jimenez2024swebench} and desktop software~\cite{xie2024osworld}; ABRA~\cite{maksudov2026abra} has agents operate a DICOM viewer and finds that they fail at reading the images rather than at using the tools.
These works score task success against a reference; none measures agreement with human annotators, effort, or downstream value.

\myparagraph{Reader studies and annotation platforms.}
Medical imaging has a mature methodology for comparing annotators: inter-reader agreement~\cite{joskowicz2019interobserver}, consensus estimation~\cite{warfield2004staple}, and indices that test whether one reader agrees with a group as well as its members agree with each other~\cite{williams1976index}; recommendations for segmentation metrics are given in~\cite{maierhein2024metrics}, and the tendency of experts to follow automated suggestions is documented as automation bias~\cite{goddard2012automation}.
Open annotation tools integrate interactive models for human users~\cite{fedorov2012slicer,diazpinto2024monailabel}.
\study brings the two together: the platform treats a model, and now an agent, as an annotator with an identity, so the reader-study methodology applies to it unchanged.

\begin{table}[t]
\centering
\caption{\textbf{Positioning} among studies of agents that annotate medical images, and MedSAM, a promptable model without an agent.}
\label{tab:related}
\footnotesize
\setlength{\tabcolsep}{3pt}
\resizebox{\linewidth}{!}{%
\begin{tabular}{@{}lcccc@{}}
\toprule
 & MedSAM~\cite{ma2024medsam} & ABRA~\cite{maksudov2026abra} & nnInt.\,Ag.~\cite{isensee2026nnagent} & \textbf{\study} \\
\midrule
An agent annotates & \no & \yes & \yes & \yes \\
Output & 2D masks & 2D shapes & 3D masks & \textbf{3D, video} \\
Scans / targets & 146 tasks & n/a & 14 / 51 & \textbf{\res{n.cases}\,+\,30 / \res{n.targets.all}} \\
Human readers, same seat & \no & \no & \no & \yes \\
Reader-equivalence test & \no & \no & \no & \yes \\
Cost: agents / humans & n/a / \yes & tokens / \no & \yes{} / \no & \yes{} / \yes \\
Hand-off, human correction & \no & \no & \no & \yes \\
Downstream training & \no & \no & \no & \yes \\
\bottomrule
\end{tabular}}

\end{table}

\section{The \study Platform}
\label{sec:platform}

\study is an open-source web platform for medical image annotation, built so that who annotates is a variable of an experiment and not a property of the tool.
Four design decisions make humans and agents exchangeable.

\myparagraph{Every annotator has an identity.}
A project has \emph{members} (people) and \emph{processors} (algorithms that annotate).
Like a human member, a processor has its own key pair, retrieves assigned tasks, and submits annotations with signed provenance in a shared format.
The platform's statistics and exports therefore treat a person, a model and an agent alike, and several runs of several agents coexist in one project, each tagged and exported on its own.

\myparagraph{One interactive model, served to both.}
Interactive models are tools of a task, served by the platform: \nnint~\cite{isensee2025nninteractive} answers a human's click in the browser and an agent's tool call with the same weights and the same inference code; the same holds for SAM~3~\cite{carion2025sam3} in the video player.
The viewer's smart-segment tool accepts positive and negative points, boxes and scribbles in any plane, with undo and reset controls. Projects can disable freehand painting so humans, like agents, segment through prompts alone.

\myparagraph{The agent's seat.}
The \emph{agent reader} is the processor through which an AI agent annotates.
For each task it starts an unmodified command-line coding agent in an empty sandbox with a tool server that mirrors the viewer: render orthogonal slices with voxel coordinates, slice montages, projections and 3D renderings of the current masks; place a prompt; undo; commit an object.
The server derives from that of~\cite{isensee2026nnagent}, with the changes a reader study needs:
the request is built from the task itself, so targets and guidelines are word for word those shown to the human readers;
committing an object requires a confidence rating on the same five-point scale used by human readers;
and a \emph{parity} mode restricts the tools to what a human can do in the viewer, without a general Python interpreter (studied separately in the Appendix).
The service supports Claude Code and Codex with hosted and open-weight models.

\myparagraph{One record of the work.}
For humans, the viewer logs every prompt, accept, discard and edit with a timestamp, and counts active time by removing idle spans.
For agents, each run stores a \emph{trace}: every tool call with its arguments and duration, every rendered view, the provider's token counts and the price.
Both end in the same per-target record of minutes, prompts and confidence, which is what \cref{sec:experiments} analyzes.

\myparagraph{Proposals, review and governance.}
Agent masks can be offered as \emph{proposals} that readers keep, refine with prompts or clear. Tasks are assigned to unaided or assisted annotation, and the platform records which masks readers keep unchanged, supporting the randomized comparison in \cref{sec:e5}.
Because rendered views are sent to the provider of the agent's language model, the agent reader starts only in projects marked as holding public, de-identified data whose administrator has opted in, and the trace records what was sent.
Scans are uploaded under pseudonyms, and a project exports as a self-describing archive of images, masks, provenance, and logs, from which the reader data are computed.

\section{Study Design}
\label{sec:study}

A \emph{task} is a scan, a list of named targets and written guidelines for each target.
A \emph{reader} is anything that turns a task into one mask per target by prompting an interactive model.
Only the reader changes. Everything else is fixed: the model and its weights, the information given (image, target names, guidelines; nothing about the reference and no hint of where a target is), the allowed actions, and what is recorded.
Readers never edit voxels directly, so a mask reflects only where prompts were placed and when the reader stopped: the study measures the annotator, not the brush.

\subsection{Tasks and data}
\label{sec:data}

\Cref{tab:data} lists the tasks. Agents read every scan and clip: 360 scans and 30 clips; human readers read a subset (\cref{sec:readers}).

\myparagraph{\dsDental: dense anatomy in CBCT.}
The 52 scans that are new in the public release of our \tf dataset~\cite{lumetti2026toothfairy3}; \nnint was trained on the predecessor of this dataset, so these 52 are the ones held out for the interactive model.
There are eight targets: lower jawbone, upper jawbone, pharynx, left and right inferior alveolar canal, the dental pulp (all teeth), and two teeth named in FDI notation, the upper right canine (13) and the lower left first molar (36).
Readers are told that a structure may lie outside the field of view, and a target is scored where the reference holds it.
The canals are thin and tubular, the pulp consists of many small parts, and a tooth must be identified by counting.

\myparagraph{\dsLiver: organ, lesion and vessel in CT.}
The 89 contrast-enhanced CT scans of HCC-TACE-Seg~\cite{moawad2021hcc} whose reference fits a pre-procedure scan, with three targets: the whole liver, the liver tumor and the portal vein.

\myparagraph{\dsBladder: lesion in MRI.}
We use 219 eligible T2-weighted MRI scans from FedBCa~\cite{fedbca} (four centers), targeting bladder tumors.

\myparagraph{\dsVideo: a second interactive model.}
Thirty clips of 80 consecutive frames from CholecSeg8k~\cite{hong2020cholecseg8k}, derived from Cholec80~\cite{twinanda2017endonet} (laparoscopic cholecystectomy, at most two clips per video, drawn with a fixed seed), with three targets: liver, gallbladder and grasper. Every reader prompts SAM~3~\cite{carion2025sam3} with points and boxes on any frame, and each prompt is propagated to the whole clip.

Neither \dsLiver nor \dsBladder is among the training datasets of \nnint~\cite{isensee2025nninteractive}, which names HCC-TACE-Seg as a held-out test set.
Following~\cite{isensee2026nnagent}, we assign each target a difficulty tier before any run. \emph{Easy} targets are large and of high contrast: the liver (in CT and in video), the two jawbones and the pharynx. \emph{Medium} targets are a lesion, a tooth or an object that must be identified: the liver tumor, the bladder tumor, teeth 13 and 36, the gallbladder and the grasper. \emph{Hard} targets are thin, multi-part or of low contrast: the portal vein, the two inferior alveolar canals and the pulp.

\begin{table}[t]
\centering
\caption{\textbf{Tasks.} Targets are counted where the reference holds the structure. The 3D tasks use \nnint, \dsVideo uses SAM~3.}
\label{tab:data}
\footnotesize
\setlength{\tabcolsep}{4.2pt}
\begin{tabular}{@{}llccccc@{}}
\toprule
 & & & & \multicolumn{3}{c}{Targets by tier} \\
\cmidrule(l){5-7}
Task & Modality & Scans & Targets & Easy & Medium & Hard \\
\midrule
\dsDental & CBCT & 52 & 371 & 147 & 70 & 154 \\
\dsLiver & CT & 89 & 267 & 89 & 89 & 89 \\
\dsBladder & MRI (T2w) & 219 & 219 & -- & 219 & -- \\
\midrule
Total (3D) & & 360 & \res{n.targets} & 236 & 378 & 243 \\
\midrule
\dsVideo & Laparoscopy & 30 clips & 90 & 30 & 60 & -- \\
\midrule
All & & 360\,+\,30 & \res{n.targets.all} & 266 & 438 & 243 \\
\bottomrule
\end{tabular}

\end{table}

\newcommand{\eonerow}[2]{#2 & \rh{e1.#1.dental.dice} & \rh{e1.#1.liver.dice} & \rh{e1.#1.bladder.dice} & \rh{e1.#1.all.dice}{\scriptsize\,$\pm$\,\res{e1.#1.all.pm}} & \rh{e1.#1.all.nsd} & \heat{e1.#1.tier.E} & \heat{e1.#1.tier.M} & \heat{e1.#1.tier.H} & \heat[0.45]{find.#1.rate} & \res{find.#1.dice}}
\begin{table*}[t]
\centering
\caption{\textbf{E1: eight agents on 360 scans and \res{n.targets} targets}, against the reference. \textbf{Bold}: best agent of a column; \underline{underlined}: second. \colorbox{cvprblue!30}{Blue tinted}: the darker, the higher the value. Markers give the agent's family as in the figures: \mkO~GPT, \mkC~Claude, \mkW~open weights, \mkQ~Qwen. Dice: mean over scans of each scan's mean over its targets; All: mean of the three tasks, $\pm$ half the width of the 95\% bootstrap interval. \emph{Targets found}: share of targets with Dice $\ge 0.5$, and the mean Dice of those. \dsVideo: clip Dice on 30 clips. The one-click oracle clicks once per target, on the frame where the target is largest, and SAM~3 propagates the click. Cost: dollars per 3D target at list prices. $^\dagger$~prompts placed with the reference: an upper bound for the interactive model.}
\label{tab:e1}
\footnotesize
\setlength{\tabcolsep}{4.3pt}
\begin{tabular}{@{}l@{\hspace{3pt}}lcccccccccccc@{}}
\toprule
 & & \multicolumn{3}{c}{Dice per task} & \multicolumn{2}{c}{All (3D)} & \multicolumn{3}{c}{Dice by tier} & \multicolumn{2}{c}{Targets found} & \dsVideo & Cost \\
\cmidrule(lr){3-5}\cmidrule(lr){6-7}\cmidrule(lr){8-10}\cmidrule(lr){11-12}\cmidrule(lr){13-13}\cmidrule(l){14-14}
 & Reader & \dsDental & \dsLiver & \dsBladder & Dice & NSD & Easy & Medium & Hard & \% & Dice & Dice & USD \\
\midrule
\mkO & \eonerow{sol}{GPT-6.1 Sol} & \rh{vid.sol.clip} & \rh{e3.sol.usd-target.short} \\
\mkC & \eonerow{fable}{Fable 5.2} & \rh{vid.fable.clip} & \rh{e3.fable.usd-target.short} \\
\mkC & \eonerow{opus}{Opus 5.5} & \rh{vid.opus.clip} & \rh{e3.opus.usd-target.short} \\
\mkQ & \eonerow{qwen}{Qwen 4 Max} & \rh{vid.qwen.clip} & \rh{e3.qwen.usd-target.short} \\
\mkO & \eonerow{luna}{GPT-6 Luna} & \rh{vid.luna.clip} & \rh{e3.luna.usd-target.short} \\
\mkC & \eonerow{haiku}{Haiku 5.5} & \rh{vid.haiku.clip} & \rh{e3.haiku.usd-target.short} \\
\mkW & \eonerow{deepseek}{DeepSeek v4.1 Flash} & \rh{vid.deepseek.clip} & \rh{e3.deepseek.usd-target.short} \\
\mkW & \eonerow{glm}{GLM-5.3 Flash} & \rh{vid.glm.clip} & \rh{e3.glm.usd-target.short} \\
\midrule
\multicolumn{14}{@{}l}{\emph{Reference points without an agent}} \\
 & \eonerow{oracle}{Oracle scribbles, 5$^\dagger$} & -- & -- \\
 & \eonerow{opoints}{Oracle points, 5$^\dagger$} & -- & -- \\
 & \eonerow{point}{Oracle point, 1$^\dagger$} & \res{vid.point.clip} & -- \\
 & \eonerow{voxtell}{VoxTell (text)} & -- & -- \\
 & \eonerow{sam3}{SAM~3 (text)} & \res{vid.sam3.clip} & -- \\
\bottomrule
\end{tabular}

\end{table*}

\subsection{Readers}
\label{sec:readers}

\myparagraph{Agents.}
Eight agents, each unmodified, at medium reasoning effort, with no tools beyond the study's tool server:
Claude Code with Opus~5.5, Fable~5.2 and Haiku~5.5;
Codex with GPT-6.1 Sol and GPT-6 Luna, with the open-weight DeepSeek~v4.1 Flash and GLM-5.3 Flash, and with Qwen~4 Max.
Each agent reads every scan once, as a job on the platform; a target without a committed object scores zero.
Repeated runs vary little: three runs of Opus~5.5 on 18 scans differ by \res{e1r.opus.sd} Dice per scan (standard deviation), while the eight agents' mean Dice ranges from \res{e1.glm.all.dice} to \res{e1.sol.all.dice}.

\myparagraph{Humans.}
\res{n.readers} expert medical readers, each with at least five years of experience in medical image annotation, read scans in the platform's web viewer after a short familiarization outside the study.
All readers read the same \res{n.human.scans} 3D scans (\res{h.dental} \dsDental, \res{h.liver} \dsLiver, \res{h.bladder} \dsBladder) and \res{h.video} \dsVideo clips.
Each scan is read under one of two \emph{conditions}, assigned at random, with equal chance, by a hash of the scan's identifier fixed before any reading, the same for all readers: \res{n.scratch.scans} scans are read \emph{from scratch} and \res{n.assisted.scans} \emph{assisted}.
From scratch, the reader starts with an empty mask and the agents' masks stay hidden; assisted, the reader starts from the masks of Opus~5.5, and may keep, correct or clear them.
We assess human accuracy and inter-reader agreement only on unaided scans.

\myparagraph{Reference points without an agent.}
Five methods put the agents' accuracy in context; none involves a language model.
\emph{Oracle prompts}: \nnint with one positive point at the voxel deepest inside the reference mask, or with five points or five scribbles, each placed with the reference at the largest remaining error~\cite{isensee2026nnagent}. The oracle is told where the target is, which no reader is: it bounds what the interactive model yields when finding the structure is not the problem.
\emph{Text prompts}: VoxTell~\cite{rokuss2025voxtell} and SAM~3~\cite{carion2025sam3}, which segment from the target's name alone.

\subsection{Measures}
\label{sec:measures}

\myparagraph{Accuracy.}
Dice and normalized surface Dice (NSD)~\cite{nikolov2021nsd} at a tolerance of two voxels against the reference, per target; the liver includes its tumor and portal vein.
We average over the targets of a scan, then over scans, giving each scan equal weight; intervals are 95\% percentile bootstraps~\cite{efron1994bootstrap} over scans (10{,}000 resamples).
A target is \emph{found} when its Dice is at least 0.5.

\myparagraph{Is the agent a medical reader?}
Let $a(x,y)$ be the Dice between the masks of readers $x$ and $y$ on a target, $H$ the human readers and $g$ the agent.
Williams' index~\cite{williams1976index} compares the agent's agreement with the humans to the humans' agreement among themselves:
\begin{equation}
I_g=\frac{\tfrac{1}{|H|}\sum_{h\in H} \bar a(g,h)}{\tfrac{2}{|H|(|H|-1)}\sum_{h<h'} \bar a(h,h')},
\label{eq:williams}
\end{equation}
where $\bar a$ averages over targets as above.
An agent is considered a \emph{medical reader} of a task if $I_g$ is at least $1-\delta$ and its Dice against the reference is non-inferior to the mean human reader's by the same margin, with $\delta=0.05$ fixed before the study, below the variability between two observers in manual CT delineation (mean volume overlap variability 8.8--20.8\% per structure~\cite{joskowicz2019interobserver}); a sensitivity analysis is in the Appendix.
The first criterion needs no reference, so it does not depend on how the reference was made.

\myparagraph{Cost.}
For agents: wall-clock minutes, prompts, views, tokens, and dollars at the providers' list prices on the day of the run; interactive-model time is reported for one reference GPU (RTX~4070~Ti SUPER).
For humans: active minutes and prompts from the platform's log. We report human effort in minutes, the unit that transfers between settings.

\myparagraph{Self-assessment.}
Agents state a confidence $c\in\{1,\dots,5\}$ per target, human readers per scan.
We report Spearman's $\rho$ between $c$ and Dice, over all targets, within each structure class, and per scan; and the excess area under the risk--coverage curve~\cite{geifman2017selective} over a perfect ranking (E-AURC), as used for failure detection in segmentation~\cite{jungo2019assessing,kahl2024values}.

\section{Experiments}
\label{sec:experiments}

\newcommand{\etworow}[2]{#2 & \rh{e2.#1.ar.dental} & \rh{e2.#1.ar.liver} & \rh{e2.#1.ar.bladder} & \rh{e2.#1.ar.all} & \rh{e2.#1.wi.dental} & \rh{e2.#1.wi.liver} & \rh{e2.#1.wi.bladder} & \rh{e2.#1.wi.short} \\}
\begin{table*}[t]
\centering
\caption{\textbf{E2: agents beside human readers}, on the \res{n.scratch.scans} scans that all \res{n.readers} readers read from scratch (\dsDental \res{e2.n.dental}, \dsLiver \res{e2.n.liver}, \dsBladder \res{e2.n.bladder}). Left: Dice score. Right: Williams' index, the agent's agreement with the readers divided by the readers' agreement with each other%
;
1 means the agent is as close to a reader as readers are to one another (the readers' own row is 1 by definition). \colorbox{nearshade}{Shaded}: point estimate within $\delta=0.05$ of the human readers. \textbf{Bold}: best agent; \underline{underlined}: second.}
\label{tab:e2}
\footnotesize
\setlength{\tabcolsep}{9pt}
\begin{tabular}{@{}l@{\hspace{3pt}}lcccccccc@{}}
\toprule
 & & \multicolumn{4}{c}{Dice against the reference} & \multicolumn{4}{c}{Agreement index $I_g$} \\
\cmidrule(lr){3-6}\cmidrule(l){7-10}
 & Reader & \dsDental & \dsLiver & \dsBladder & All & \dsDental & \dsLiver & \dsBladder & All \\
\midrule
 & Human readers & \res{e2.hr.dental} & \res{e2.hr.liver} & \res{e2.hr.bladder} & \res{e2.hr.all} & \textcolor{gray}{1} & \textcolor{gray}{1} & \textcolor{gray}{1} & \textcolor{gray}{1} \\
\midrule
\mkO & \etworow{sol}{GPT-6.1 Sol}
\mkC & \etworow{fable}{Fable 5.2}
\mkC & \etworow{opus}{Opus 5.5}
\bottomrule
\end{tabular}

\end{table*}

\subsection{E1: How accurate are agents?}
\label{sec:e1}

\Cref{tab:e1} gives the accuracy of every agent on all 360 scans and 30 clips; \cref{fig:teaser} shows examples.
Three agents stand out: GPT-6.1 Sol reaches \res{e1.sol.all.dice} Dice over the three tasks, Fable~5.2 \res{e1.fable.all.dice} and Opus~5.5 \res{e1.opus.all.dice}, all above an oracle that clicks once at the center of the reference (\res{e1.point.all.dice}); on easy structures they come within \res{e1.gap.easy} of five oracle scribbles (\res{e1.sol.tier.E}, \res{e1.fable.tier.E} and \res{e1.opus.tier.E} against \res{e1.oracle.tier.E}).
On \dsDental, all three exceed the text-prompted VoxTell by more than 0.09 Dice (\res{e1.sol.dental.dice}, \res{e1.fable.dental.dice} and \res{e1.opus.dental.dice} against \res{e1.voxtell.dental.dice}), and they lead it on hard structures (\res{e1.sol.tier.H}, \res{e1.fable.tier.H} and \res{e1.opus.tier.H} against \res{e1.voxtell.tier.H}); a generic promptable model given only the name fails (SAM~3, \res{e1.sam3.all.dice}).
VoxTell leads over the three tasks (\res{e1.voxtell.all.dice}) and on \dsBladder (\res{e1.voxtell.bladder.dice} against \res{e1.sol.bladder.dice}): where a text-prompted model covers the structures, it is the cheaper choice.
On the 50 held-out scans of our \tf dataset, GPT-6.1 Sol reaches 0.64 Dice, 0.66 on public ones ($-0.02$ [$-0.09$, $0.04$]): this is consistent with generalization to unseen scans.

\myparagraph{Agents differ mainly in finding.}
The \emph{Targets found} column of \cref{tab:e1} separates two skills; as \emph{found} (Dice $\ge 0.5$) also needs a usable delineation, the first prompt below measures finding directly.
What separates a \res{e3.haiku.usd-target.short}-dollar agent from a \res{e3.opus.usd-target.short}-dollar one is above all the share of targets found, from \res{find.glm.rate}\% to \res{find.sol.rate}\% (readers: \res{find.human.rate}\%); among the targets found, the Dice is \res{find.agents.dice.min} to \res{find.agents.dice.max} for all eight agents and \res{find.human.dice} for the readers.
Scored from the action logs of all eight agents, the first prompt lands on the target for \res{loc.opus.first}--\res{loc.fable.first}\% of targets for GPT-6.1~Sol, Opus~5.5 and Fable~5.2 and \res{loc.glm.first}--\res{loc.haiku.first}\% for the others; on the \res{loc.common.n} targets all eight localize, the three reach \res{loc.sol.common} Dice, the others \res{loc.haiku.common}--\res{loc.qwen.common}. The remaining gap concerns thin, branching structures, which agents struggle to delineate (localization per agent and structure in the Appendix).
\Cref{fig:finding} shows where the targets are lost.
Every agent finds most easy structures (\res{find.glm.rate.E}\% to \res{find.fable.rate.E}\%, readers \res{find.human.rate.E}\%); on medium ones the three strongest agents find \res{find.opus.rate.M}\% to \res{find.sol.rate.M}\%, Qwen~4 Max \res{find.qwen.rate.M}\%, and the other four less than half; on hard ones the best agents find a third (\res{find.sol.rate.H}\%, \res{find.opus.rate.H}\%), where the expert readers themselves find \res{find.human.rate.H}\%.
A location hint of one voxel per target raises Opus~5.5 by \res{ab.guided.d} Dice, more than any other change to its interface.
Progress in agentic annotation is therefore mainly a matter of perception: a stronger agent is above all one that finds more structures.

\begin{figure}[t]
\centering
\includegraphics[width=\linewidth]{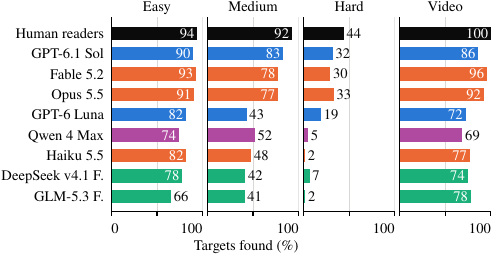}
\caption{\textbf{Where targets are lost.} Share of targets found (Dice $\ge 0.5$) per 3D difficulty tier on all 360 scans, and on the 30 \dsVideo clips; human readers on the scans and clips they read from scratch. Colors give the agent's family as in \cref{tab:e1}.}
\label{fig:finding}
\end{figure}

\subsection{E2: Is the agent a medical reader?}
\label{sec:e2}

\Cref{tab:e2} places the three strongest agents beside the human readers on the scans the readers annotated without seeing any agent's mask.
The right half of the table needs no reference: it divides the agent's agreement with the readers by the readers' agreement with each other.
GPT-6.1 Sol differs from the readers by \res{e2.sol.delta.all} Dice, with $I_g= $~\res{e2.sol.wi.all}; on \dsBladder it equals their Dice (\res{e2.sol.ar.bladder} against \res{e2.hr.bladder}), and on \dsLiver its agreement is a reader's ($I_g=\res{e2.sol.wi.liver}$).
With the 95\% intervals of both $I_g$ and the Dice difference clearing the margin $\delta$ (\cref{sec:measures}), GPT-6.1~Sol is a reader on \res{e2.sol.joint} of \res{e2.ntargets} structures (the liver, the pharynx, both teeth), Opus~5.5 and Fable~5.2 on \res{e2.opus.joint}; the upper jawbone, the pulp and the right canal remain beyond every agent (results per structure and for other margins in the Appendix). The other five agents are \res{e2.qwen.d.all} to \res{e2.glm.d.all} Dice from the readers.

\subsection{E3: What does a mask cost?}
\label{sec:e3}

\begin{figure}[t]
\centering
\includegraphics[width=0.9\linewidth]{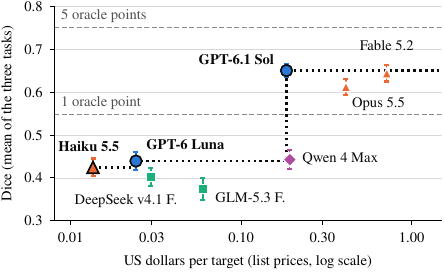}
\caption{\textbf{Cost and accuracy} of the eight agents on 360 3D scans; bars are 95\% intervals. Dotted: the Pareto frontier; the agents (bold) are not beaten by any other agent on both price and Dice. Dashed: \nnint with one and five prompts placed by an oracle.}
\label{fig:frontier}
\end{figure}

\Cref{fig:frontier} relates accuracy to price.
Three agents lie on the Pareto frontier, Haiku~5.5, GPT-6 Luna and GPT-6.1 Sol; the others cost more than an agent that is at least as accurate. GPT-6.1 Sol is both the most accurate agent and less than half the price of Opus~5.5, at \res{e3.sol.usd-target.short} dollars and \res{e3.sol.min-target} minutes per target; a full pass over the 360 scans costs \res{tot.sol.usd} dollars, and a \dsVideo clip \res{vid.sol.usd-clip} dollars (Opus~5.5: \res{vid.opus.usd-clip}, Haiku~5.5: \res{vid.haiku.usd-clip}).
A human reader spends \res{e3.human.min-target} active minutes and \res{e3.human.prompts} prompts per target from scratch; Opus~5.5 needs \res{e3.opus.min-target} minutes and \res{e3.opus.prompts} prompts, GPT-6.1~Sol \res{e3.sol.min-target} minutes and \res{e3.sol.prompts} prompts.
Agents thus work at about the pace of a person, with fewer prompts, but unattended and in parallel: the platform runs 25 scans at once, and the interactive model accounts for about \res{e3.sol.tool-min} minutes of each scan.
Per-agent tokens, views, and times are in the Appendix.

\subsection{E4: Does the agent know when it is wrong?}
\label{sec:e4}

\newcommand{\efourrow}[2]{#2 & \rh{e4.#1.rho} & \rh{e4.#1.rho.within} & \rh{e4.#1.rho.scan} & \rh{e4.#1.eaurc} & \rh{e4.#1.c4.handed} & \rh{e4.#1.c4.saved} \\}
\begin{table}[t]
\centering
\caption{\textbf{E4: does stated confidence (1--5) identify bad masks?} \textbf{Bold}: best agent; \underline{underlined}: second. $\rho$: Spearman correlation between confidence and Dice over \emph{all} targets, within each structure \emph{class} (mean over classes), and per \emph{scan}, the level at which human readers rate. E-AURC: area lost against a perfect ranking of the errors (0 is perfect). \emph{Hand-off}: readers redo every target rated below 4 or not committed; \% of targets \emph{handed} and of reader time \emph{saved} (a scan's time split evenly over its targets).}
\label{tab:e4}
\footnotesize
\setlength{\tabcolsep}{3.4pt}
\begin{tabular}{@{}l@{\hspace{2pt}}lcccccc@{}}
\toprule
 & & \multicolumn{3}{c}{Spearman $\rho$ $\uparrow$} & & \multicolumn{2}{c}{Hand-off (\%)} \\
\cmidrule(lr){3-5}\cmidrule(l){7-8}
 & Reader & all & class & scan & E-AURC\,$\downarrow$ & handed\,$\downarrow$ & saved\,$\uparrow$ \\
\midrule
\mkC & \efourrow{opus}{Opus 5.5}
\mkC & \efourrow{fable}{Fable 5.2}
\mkQ & \efourrow{qwen}{Qwen 4 Max}
\mkO & \efourrow{sol}{GPT-6.1 Sol}
\mkC & \efourrow{haiku}{Haiku 5.5}
\mkW & \efourrow{glm}{GLM-5.3 F.}
\mkO & \efourrow{luna}{GPT-6 Luna}
\mkW & \efourrow{deepseek}{DeepSeek v4.1 F.}
\midrule
 & Human readers & -- & -- & \res{e4.human.rho} & \res{e4.human.eaurc} & -- & -- \\
 & Random order & 0 & 0 & 0 & \res{e4.random.eaurc} & -- & -- \\
\bottomrule
\end{tabular}

\end{table}

Each agent states a confidence when it commits a target (\cref{tab:e4}).
For the strong agents it ranks their errors well: Spearman's rank correlation $\rho$ between stated confidence and Dice is \res{e4.opus.rho} for Opus~5.5 and \res{e4.sol.rho} for GPT-6.1 Sol, and not because it merely encodes which structures are hard: within a single structure class, where difficulty is held fixed, $\rho$ is still \res{e4.opus.rho.within} for Opus~5.5.
At the scan level, Opus~5.5's confidence correlates more strongly with Dice than the readers' confidence does (\res{e4.opus.rho.scan} against \res{e4.human.rho}).
E-AURC measures the same ability on the risk--coverage curve, as the area lost against a perfect ranking of the errors: \res{e4.opus.eaurc} for Opus~5.5 and \res{e4.sol.eaurc} for GPT-6.1~Sol, against \res{e4.random.eaurc} for a random order and \res{e4.human.eaurc} for the readers.

\begin{figure}[t]
\centering
\includegraphics[width=0.9\linewidth]{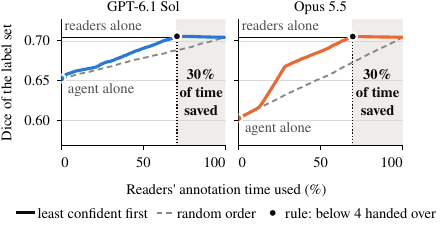}
\caption{\textbf{Hand-off.} From the agent's masks alone (left) readers take over targets, least confident first (solid) or at random (dashed); x: share of their annotation time spent. The dot is the rule of \cref{tab:e4}; shaded: the time it saves at the readers' accuracy (line).}
\label{fig:handoff}
\end{figure}

\myparagraph{High-confidence masks match reader accuracy.}
On the targets an agent rates 4 or 5, a third of all targets (\res{e4.opus.c4.share}\% for Opus~5.5, \res{e4.sol.c4.share}\% for GPT-6.1~Sol), its masks are as accurate as the readers' on the same targets: \res{e4.opus.c4.agent} against \res{e4.opus.c4.human} Dice for Opus~5.5, \res{e4.sol.c4.agent} against \res{e4.sol.c4.human} for GPT-6.1~Sol.
These masks can be kept as they are.
The last two columns of \cref{tab:e4} turn this into a rule a dataset builder can apply without any reference: readers redo every target the agent rates below 4 or did not commit, and the agent's other masks are kept (\cref{fig:handoff}).
For GPT-6.1~Sol it saves \res{e4.sol.c4.saved.ci}\% of the readers' time with labels as accurate as theirs (Dice difference \res{e4.sol.c4.dd}), for Opus~5.5 \res{e4.opus.c4.saved}\%; for the weaker agents the labels stay below the readers' (down to \res{e4.deepseek.c4.dd} for DeepSeek~v4.1 Flash): confidence pays once the agent finds most structures (other thresholds in the Appendix).
Assuming equal time per target, savings persist if reviewing an accepted mask takes less than \res{e4.sol.c4.breakeven}\,s, versus \res{e4.sol.c4.target.s}\,s for annotation from scratch.

\begin{table}[t]
\centering
\caption{\textbf{E5: correcting versus annotating.} Each scan is assigned at random to be read \emph{from scratch} or \emph{assisted}, where the reader starts from Opus~5.5's masks. Time ratio assisted / scratch: \res{e5.crossed} ($p=\res{e5.crossed.p}$), from a linear mixed model of log minutes with condition and task as fixed effects and crossed random intercepts for reader and scan, since all readers of a scan share its condition.}
\label{tab:e5}
\footnotesize
\setlength{\tabcolsep}{3.2pt}
\begin{tabular}{@{}lcccccc@{}}
\toprule
 & \multicolumn{2}{c}{Minutes / scan} & \multicolumn{2}{c}{Prompts / scan} & \multicolumn{2}{c}{Dice} \\
\cmidrule(lr){2-3}\cmidrule(lr){4-5}\cmidrule(l){6-7}
Task & Scratch & Assist. & Scratch & Assist. & Scratch & Assist. \\
\midrule
\dsDental & \res{e5.scratch.dental.min} & \textbf{\res{e5.assisted.dental.min}} & \res{e5.scratch.dental.prompts} & \res{e5.assisted.dental.prompts} & \res{e5.scratch.dental.dice} & \textbf{\res{e5.assisted.dental.dice}} \\
\dsLiver & \res{e5.scratch.liver.min} & \res{e5.assisted.liver.min} & \res{e5.scratch.liver.prompts} & \res{e5.assisted.liver.prompts} & \res{e5.scratch.liver.dice} & \res{e5.assisted.liver.dice} \\
\dsBladder & \res{e5.scratch.bladder.min} & \textbf{\res{e5.assisted.bladder.min}} & \res{e5.scratch.bladder.prompts} & \res{e5.assisted.bladder.prompts} & \res{e5.scratch.bladder.dice} & \textbf{\res{e5.assisted.bladder.dice}} \\
\midrule
All (3D) & \res{e5.scratch.all.min} & \textbf{\res{e5.assisted.all.min}} & -- & -- & \res{e5.scratch.all.dice} & \textbf{\res{e5.assisted.all.dice}} \\
\bottomrule
\end{tabular}

\end{table}

\subsection{E5: Is correcting faster than annotating?}
\label{sec:e5}

Starting from the agent's masks takes \res{e5.crossed.short} of the time needed to annotate from scratch (95\% interval in \cref{tab:e5}, $p=\res{e5.crossed.p}$), and the final masks are no less accurate (\res{e5.assisted.all.dice} against \res{e5.scratch.all.dice} Dice; assisted minus scratch \res{e5.dd}). At the level of the scan, the unit randomized, the ratio is \res{e5.scan} ($p=\res{e5.scan.p}$, randomization test).
The gain is largest where the agent is strongest: on \dsBladder the readers place \res{e5.assisted.bladder.prompts} prompts per scan where they needed \res{e5.scratch.bladder.prompts}, and on \dsDental they save three minutes per scan and achieve higher Dice (\res{e5.assisted.dental.dice} against \res{e5.scratch.dental.dice}).
On \dsLiver, assistance provides no time saving (\res{e5.liver.ratio}; Appendix).
Readers kept \res{e5.kept}\% of the agent's masks exactly as proposed.
Assistance pays on easy structures (\res{e5.assisted.tier.E} against \res{e5.scratch.tier.E} Dice); together with E4 this gives a simple rule for a platform: offer a proposal when the agent is confident, and an empty mask when it is not.

\subsection{E6: Can a network learn from agent labels?}
\label{sec:e6}

\newcommand{\esixrow}[2]{#2 & \res{e6.#1.dental.em} & \res{e6.#1.dental.hard} & \res{e6.#1.liver.em} & \res{e6.#1.liver.hard} & \res{e6.#1.bladder.em} \\}
\begin{table}[t]
\centering
\caption{\textbf{E6: Dice of a network trained on each label set}, measured against the reference on held-out test scans. We train standard nnU-Net~v2~\cite{isensee2021nnunet} (3D full resolution, 500 epochs): \dsDental trains on the 52 study scans and tests on \res{e6.test.dental} further \tf scans; \dsLiver (\res{e6.train.liver}/\res{e6.test.liver}) and \dsBladder (\res{e6.train.bladder}/\res{e6.test.bladder}) are split in halves with a fixed seed; one split and one run per label set. E+M: easy and medium structures. \emph{Agent}: Opus~5.5's masks, no human involved. \emph{Agent + humans on hard}: the hard structures come from the reference. \emph{Agent + 25\% reference}: reference labels on a quarter of the scans, agent labels on the rest. Bold: agent labels alone above the reference on 25\% of the scans.}
\label{tab:e6}
\footnotesize
\setlength{\tabcolsep}{3.4pt}
\begin{tabular}{@{}lccccc@{}}
\toprule
 & \multicolumn{2}{c}{\dsDental} & \multicolumn{2}{c}{\dsLiver} & \dsBladder \\
\cmidrule(lr){2-3}\cmidrule(lr){4-5}\cmidrule(l){6-6}
Training labels & E+M & Hard & E+M & Hard & M \\
\midrule
Reference, all scans & \res{e6.reference.dental.em} & \res{e6.reference.dental.hard} & \res{e6.reference.liver.em} & \res{e6.reference.liver.hard} & \res{e6.reference.bladder.em} \\
Reference, 50\% of scans & \res{e6.ref50.dental.em} & \res{e6.ref50.dental.hard} & \res{e6.ref50.liver.em} & \res{e6.ref50.liver.hard} & \res{e6.ref50.bladder.em} \\
Reference, 25\% of scans & \res{e6.ref25.dental.em} & \res{e6.ref25.dental.hard} & \res{e6.ref25.liver.em} & \res{e6.ref25.liver.hard} & \res{e6.ref25.bladder.em} \\
\midrule
Agent only & \textbf{\res{e6.agent.dental.em}} & \res{e6.agent.dental.hard} & \textbf{\res{e6.agent.liver.em}} & \res{e6.agent.liver.hard} & \textbf{\res{e6.agent.bladder.em}} \\
Agent + humans on hard & \res{e6.hardref.dental.em} & \res{e6.hardref.dental.hard} & \res{e6.hardref.liver.em} & \res{e6.hardref.liver.hard} & -- \\
Agent + 25\% reference & \res{e6.mix25.dental.em} & \res{e6.mix25.dental.hard} & \res{e6.mix25.liver.em} & \res{e6.mix25.liver.hard} & \res{e6.mix25.bladder.em} \\
\bottomrule
\end{tabular}

\end{table}

\Cref{tab:e6} asks what agent labels are worth as training data.
We train nnU-Net on the same training scans with six label sets: the reference on all, half or a quarter of the scans; Opus~5.5's masks alone; Opus~5.5's masks with the hard structures taken from the reference; and the reference on a quarter of the scans with Opus~5.5's masks on the rest.
Each network is tested against the reference on held-out scans, and every Dice below is that test score.
Agent masks are noisy labels~\cite{karimi2020noisy}, yet on easy and medium structures a network trained only on them, with no human in the loop, outperforms one trained on the reference for a quarter of the scans on all three tasks (\res{e6.agent.liver.em} against \res{e6.ref25.liver.em} on \dsLiver, \res{e6.agent.bladder.em} against \res{e6.ref25.bladder.em} on \dsBladder, \res{e6.agent.dental.em} against \res{e6.ref25.dental.em} on \dsDental).
Hard structures need experts, as E4 predicts from the agent's own confidence: with the reference on the hard structures only, the network reaches \res{e6.hardref.liver.hard} and \res{e6.hardref.dental.hard} Dice on them, close to the full reference (\res{e6.reference.liver.hard} and \res{e6.reference.dental.hard}), while keeping the agent's level elsewhere.
On easy and medium structures, mixing reference labels on 25\% of scans with Opus~5.5's masks on the rest yields \res{e6.mix25.liver.em}, \res{e6.mix25.bladder.em} and \res{e6.mix25.dental.em} on \dsLiver, \dsBladder and \dsDental, above the 25\% reference baseline on every task. On hard structures, adding agent masks lowers accuracy (\res{e6.mix25.liver.hard} against \res{e6.ref25.liver.hard} on \dsLiver).

\subsection{Video: a second interactive model}
\label{sec:video}

On \dsVideo every reader, human or agent, prompts SAM~3, and each prompt is propagated over the 80 frames (\cref{tab:e1}, column \dsVideo).
Adding the task to \study meant registering one interactive model and one tool set; the protocol, the logs and the analysis are those of the 3D tasks.
With a model that propagates each prompt, agents come closer to experts: Fable~5.2 reaches \res{vid.fable.clip} clip Dice and Opus~5.5 \res{vid.opus.clip}, against \res{vid.human.clip} for the human readers, and the grasper, a moving instrument, is segmented best (\res{vid.fable.grasper} for Fable~5.2, \res{vid.human.grasper} for readers). An oracle that clicks once on each target reaches \res{vid.point.clip}, below Fable~5.2, Opus~5.5 and GPT-6.1~Sol; SAM~3 prompted with the target's name finds none of the three structures in any frame (\res{vid.sam3.clip}).
On the \res{e2.n.video} clips read from scratch, Opus~5.5 agrees with the readers as closely as they agree with each other ($I_g=\res{e2.wi.video}$).
Agent rankings change with the model, modality and task: Claude agents lead on video and GPT-6.1 Sol in 3D. Users can select the agent for each tool in the job settings.

\section{Discussion, Limitations \& Conclusion}
\label{sec:discussion}

\myparagraph{A recipe for dataset builders.}
Start with an agent (\res{e3.sol.usd-target.short} dollars per target for GPT-6.1 Sol). Retain masks rated 4 or 5, and ask experts to redo lower-rated targets and any targets the agent did not commit. This rule needs no reference masks to decide which targets to hand over. Separately, correcting Opus~5.5's masks saves experts about a third of their annotation time.
In our tasks, the confidence-based hand-off rule preserves human accuracy while saving \res{e4.sol.c4.saved}\% of human annotation time. On easy and medium structures, networks trained on agent labels alone outperform those trained on expert labels for a quarter of the scans.
On new data, \study measures reliability by comparing the agent with human readers on a few dozen scans.

\myparagraph{What limits agents.}
The strongest agents achieve similar delineation accuracy once they locate a structure; weaker agents mainly locate fewer structures.
This points to 3D perception from rendered views as the main bottleneck. Better views and localization models may improve performance; new agents or tools can test these changes on the platform.

\myparagraph{Scope.}
With one interactive model per modality and prompts as the only input, the study compares readers under fixed conditions. It does not assess manual voxel editing or alternative models.
The platform restricts hosted-agent use to public, de-identified data in projects whose administrators have opted in.
Reader status is assessed per structure; additional readers may narrow task-level confidence intervals. Human accuracy and agreement are measured on a subset of scans annotated from scratch. The downstream experiment uses one fixed split and one training run per label set, so it does not quantify variation across splits or training seeds. In video, the modality, task and interactive model change together; this demonstrates extension to a second setting but does not isolate the effect of each change.
Agents and prices change quickly. Results apply to the versions and dates in the Appendix; the platform supports reevaluation as they change.

\myparagraph{Conclusion.}
The practical question is whether an agent can substitute for the experts who would otherwise annotate the data, and at what cost. \study answers this through a controlled comparison of accuracy, agreement and effort, alongside conventional evaluation against reference masks. Reader status requires both reference accuracy and agreement with human readers to meet prespecified non-inferiority margins, accounting for uncertainty in both estimates.
The strongest agents meet our reader criteria on some easy and medium structures at a fraction of a dollar per mask. Their confidence helps identify masks with human-level accuracy.
We release \study for medical image annotation and controlled reader studies at \url{https://github.com/AImageLab-zip/yggdrasil4}. Users can register new agents, interactive models and tasks to repeat the comparison under the same conditions.

\section*{LLM Usage Statement}
Large language models are the object of this study: the agents evaluated in \cref{sec:experiments} are LLM-based, and their versions and settings are reported in the Appendix.
In preparing this paper we used ChatGPT (OpenAI) and Claude (Anthropic) to draft and edit text, write parts of the experiment and analysis code, generate parts of the figures, search for related work, refine the experimental design and the wording of claims, and obtain reviewer-style feedback on the manuscript.
The authors reviewed, verified and revised all generated content and take full responsibility for the paper.

\balance 
{
    \small
    \bibliographystyle{ieeenat_fullname}
    \bibliography{main}

\begin{thebibliography}{7}
\providecommand{\natexlab}[1]{#1}
\providecommand{\url}[1]{\texttt{#1}}
\expandafter\ifx\csname urlstyle\endcsname\relax
  \providecommand{\doi}[1]{doi: #1}\else
  \providecommand{\doi}{doi: \begingroup \urlstyle{rm}\Url}\fi

\bibitem[Cao et~al.(2024)Cao, Zou, Zhang, Zhang, Zhang, Wang, Zhang, Lyu, Sun, Zhang, Huang, Deng, Yang, Li, and Huang]{fedbca}
Kangyang Cao, Yujian Zou, Chang Zhang, Weijing Zhang, Jie Zhang, Guojie Wang, Chu Zhang, Jiegeng Lyu, Yue Sun, Hongyuan Zhang, Bin Huang, Lei Deng, Shuiqing Yang, Jianpeng Li, and Bingsheng Huang.
\newblock {A multicenter bladder cancer {MRI} dataset and baseline evaluation of federated learning in clinical application}.
\newblock \emph{Scientific Data}, 11\penalty0 (1), 2024.

\bibitem[Hong et~al.(2020)Hong, Kao, Kuo, Wang, Chang, and Shih]{hong2020cholecseg8k}
W.-Y. Hong, C.-L. Kao, Y.-H. Kuo, J.-R. Wang, W.-L. Chang, and C.-S. Shih.
\newblock {CholecSeg8k}: A semantic segmentation dataset for laparoscopic cholecystectomy based on {Cholec80}.
\newblock \emph{arXiv preprint arXiv:2012.12453}, 2020.

\bibitem[Isensee et~al.(2026)Isensee, Harsy, Rokuss, Hamm, Vollmuth, and Maier-Hein]{isensee2026nnagent}
Fabian Isensee, Constantin~Ulrich Harsy, Maximilian Rokuss, Benjamin Hamm, Philipp Vollmuth, and Klaus~H. Maier-Hein.
\newblock {nnInteractive} agent: General-purpose {AI} agents as {3D} image annotators.
\newblock \emph{arXiv preprint arXiv:2610.31080}, 2026.

\bibitem[Lumetti et~al.(2026)Lumetti, Tan, Borghi, van Nistelrooij, Rosati, Addison, Li, Vinayahalingam, Grana, and Bolelli]{lumetti2026toothfairy3}
Luca Lumetti, Zhi~Qin Tan, Lorenzo Borghi, Niels van Nistelrooij, Gabriele Rosati, Owen Addison, Yunpeng Li, Shankeeth Vinayahalingam, Costantino Grana, and Federico Bolelli.
\newblock {ToothFairy3}: Scaling {CBCT} maxillofacial segmentation to 77 classes with {U-Mamba2}.
\newblock In \emph{Medical Image Computing and Computer Assisted Intervention -- MICCAI 2026}, 2026.

\bibitem[Moawad et~al.(2021)Moawad, Fuentes, Morshid, Khalaf, Elmohr, Abusaif, Hazle, Kaseb, Hassan, Mahvash, Szklaruk, Qayyom, and Elsayes]{moawad2021hcc}
Ahmed~W. Moawad, David Fuentes, Ali Morshid, Ahmed~M. Khalaf, Mohab~M. Elmohr, Abdelrahman Abusaif, John~D. Hazle, Ahmed~O. Kaseb, Manal Hassan, Armeen Mahvash, Janio Szklaruk, Aliyya Qayyom, and Khaled Elsayes.
\newblock {Multimodality annotated {HCC} cases with and without advanced imaging segmentation}.
\newblock The Cancer Imaging Archive, 2021.
\newblock [Data set], HCC-TACE-Seg.

\bibitem[Rokuss et~al.(2026)Rokuss, Langenberg, Kirchhoff, Isensee, Hamm, Ulrich, Regnery, Bauer, Katsigiannopulos, Norajitra, and Maier-Hein]{rokuss2025voxtell}
Maximilian Rokuss, Moritz Langenberg, Yannick Kirchhoff, Fabian Isensee, Benjamin Hamm, Constantin Ulrich, Sebastian Regnery, Lukas Bauer, Efthimios Katsigiannopulos, Tobias Norajitra, and Klaus Maier-Hein.
\newblock {VoxTell}: Free-text promptable universal {3D} medical image segmentation.
\newblock In \emph{2026 IEEE/CVF Conference on Computer Vision and Pattern Recognition (CVPR)}, 2026.

\bibitem[Twinanda et~al.(2017)Twinanda, Shehata, Mutter, Marescaux, de~Mathelin, and Padoy]{twinanda2017endonet}
Andru~P. Twinanda, Sherif Shehata, Didier Mutter, Jacques Marescaux, Michel de Mathelin, and Nicolas Padoy.
\newblock {EndoNet}: A deep architecture for recognition tasks on laparoscopic videos.
\newblock \emph{IEEE Transactions on Medical Imaging}, 36\penalty0 (1), 2017.

\end{thebibliography}


\begin{thebibliography}{47}
\providecommand{\natexlab}[1]{#1}
\providecommand{\url}[1]{\texttt{#1}}
\expandafter\ifx\csname urlstyle\endcsname\relax
  \providecommand{\doi}[1]{doi: #1}\else
  \providecommand{\doi}{doi: \begingroup \urlstyle{rm}\Url}\fi

\bibitem[Acuna et~al.(2018)Acuna, Ling, Kar, and Fidler]{acuna2018polyrnnpp}
David Acuna, Huan Ling, Amlan Kar, and Sanja Fidler.
\newblock {Efficient Interactive Annotation of Segmentation Datasets with {Polygon-RNN++}}.
\newblock In \emph{2018 IEEE/CVF Conference on Computer Vision and Pattern Recognition}, 2018.

\bibitem[Bearman et~al.(2016)Bearman, Russakovsky, Ferrari, and Fei-Fei]{bearman2016point}
Amy Bearman, Olga Russakovsky, Vittorio Ferrari, and Li Fei-Fei.
\newblock {What's the Point: Semantic Segmentation with Point Supervision}.
\newblock In \emph{Computer Vision -- ECCV 2016}, 2016.

\bibitem[Benenson et~al.(2019)Benenson, Popov, and Ferrari]{benenson2019large}
Rodrigo Benenson, Stefan Popov, and Vittorio Ferrari.
\newblock {Large-Scale Interactive Object Segmentation With Human Annotators}.
\newblock In \emph{2019 IEEE/CVF Conference on Computer Vision and Pattern Recognition (CVPR)}, 2019.

\bibitem[Cao et~al.(2024)Cao, Zou, Zhang, Zhang, Zhang, Wang, Zhang, Lyu, Sun, Zhang, Huang, Deng, Yang, Li, and Huang]{fedbca}
Kangyang Cao, Yujian Zou, Chang Zhang, Weijing Zhang, Jie Zhang, Guojie Wang, Chu Zhang, Jiegeng Lyu, Yue Sun, Hongyuan Zhang, Bin Huang, Lei Deng, Shuiqing Yang, Jianpeng Li, and Bingsheng Huang.
\newblock {A multicenter bladder cancer {MRI} dataset and baseline evaluation of federated learning in clinical application}.
\newblock \emph{Scientific Data}, 11\penalty0 (1), 2024.

\bibitem[Carion et~al.(2026)Carion, Gustafson, Hu, Debnath, Hu, Suris, Ryali, Alwala, Khedr, Huang, Lei, Ma, Guo, Kalla, Marks, Greer, Wang, Sun, R{\"a}dle, Afouras, Mavroudi, Xu, Wu, Zhou, Momeni, Hazra, Ding, Vaze, Porcher, Li, Li, Kamath, Cheng, Doll{\'a}r, Ravi, Saenko, Zhang, and Feichtenhofer]{carion2025sam3}
Nicolas Carion, Laura Gustafson, Yuan-Ting Hu, Shoubhik Debnath, Ronghang Hu, Didac Suris, Chaitanya Ryali, Kalyan~Vasudev Alwala, Haitham Khedr, Andrew Huang, Jie Lei, Tengyu Ma, Baishan Guo, Arpit Kalla, Markus Marks, Joseph Greer, Meng Wang, Peize Sun, Roman R{\"a}dle, Triantafyllos Afouras, Effrosyni Mavroudi, Katherine Xu, Tsung-Han Wu, Yu Zhou, Liliane Momeni, Rishi Hazra, Shuangrui Ding, Sagar Vaze, Francois Porcher, Feng Li, Siyuan Li, Aishwarya Kamath, Ho~Kei Cheng, Piotr Doll{\'a}r, Nikhila Ravi, Kate Saenko, Pengchuan Zhang, and Christoph Feichtenhofer.
\newblock {SAM} 3: Segment anything with concepts.
\newblock In \emph{International Conference on Learning Representations}, 2026.

\bibitem[Diaz-Pinto et~al.(2024)Diaz-Pinto, Alle, Nath, Tang, Ihsani, Asad, P{\'e}rez-Garc{\'i}a, Mehta, Li, Flores, Roth, Vercauteren, Xu, Dogra, Ourselin, Feng, and Cardoso]{diazpinto2024monailabel}
Andres Diaz-Pinto, Sachidanand Alle, Vishwesh Nath, Yucheng Tang, Alvin Ihsani, Muhammad Asad, Fernando P{\'e}rez-Garc{\'i}a, Pritesh Mehta, Wenqi Li, Mona Flores, Holger~R. Roth, Tom Vercauteren, Daguang Xu, Prerna Dogra, Sebastien Ourselin, Andrew Feng, and M.~Jorge Cardoso.
\newblock {MONAI Label}: A framework for {AI}-assisted interactive labeling of {3D} medical images.
\newblock \emph{Medical Image Analysis}, 95, 2024.

\bibitem[Du et~al.(2024)Du, Bai, Huang, and Zhao]{du2024segvol}
Yuxin Du, Fan Bai, Tiejun Huang, and Bo Zhao.
\newblock {SegVol}: Universal and interactive volumetric medical image segmentation.
\newblock In \emph{Advances in Neural Information Processing Systems}, 2024.

\bibitem[Efron and Tibshirani(1994)]{efron1994bootstrap}
Bradley Efron and Robert~J. Tibshirani.
\newblock \emph{{An Introduction to the Bootstrap}}.
\newblock Chapman \& Hall/CRC, 1994.

\bibitem[Fedorov et~al.(2012)Fedorov, Beichel, Kalpathy-Cramer, Finet, Fillion-Robin, Pujol, Bauer, Jennings, Fennessy, Sonka, Buatti, Aylward, Miller, Pieper, and Kikinis]{fedorov2012slicer}
Andriy Fedorov, Reinhard Beichel, Jayashree Kalpathy-Cramer, Julien Finet, Jean-Christophe Fillion-Robin, Sonia Pujol, Christian Bauer, Dominique Jennings, Fiona Fennessy, Milan Sonka, John Buatti, Stephen Aylward, James~V. Miller, Steve Pieper, and Ron Kikinis.
\newblock {3D Slicer} as an image computing platform for the {Quantitative Imaging Network}.
\newblock \emph{Magnetic Resonance Imaging}, 30\penalty0 (9), 2012.

\bibitem[Geifman and El-Yaniv(2017)]{geifman2017selective}
Yonatan Geifman and Ran El-Yaniv.
\newblock {Selective Classification for Deep Neural Networks}.
\newblock In \emph{Advances in Neural Information Processing Systems}, 2017.

\bibitem[Gilardi et~al.(2023)Gilardi, Alizadeh, and Kubli]{gilardi2023chatgpt}
Fabrizio Gilardi, Meysam Alizadeh, and Ma{\"e}l Kubli.
\newblock {ChatGPT} outperforms crowd workers for text-annotation tasks.
\newblock \emph{Proceedings of the National Academy of Sciences}, 120\penalty0 (30), 2023.

\bibitem[Goddard et~al.(2012)Goddard, Roudsari, and Wyatt]{goddard2012automation}
Kate Goddard, Abdul Roudsari, and Jeremy~C. Wyatt.
\newblock {Automation bias: a systematic review of frequency, effect mediators, and mitigators}.
\newblock \emph{Journal of the American Medical Informatics Association}, 19\penalty0 (1), 2012.

\bibitem[He et~al.(2025)He, Guo, Tang, Myronenko, Nath, Xu, Yang, Zhao, Simon, Belue, Harmon, Turkbey, Xu, and Li]{he2025vista3d}
Yufan He, Pengfei Guo, Yucheng Tang, Andriy Myronenko, Vishwesh Nath, Ziyue Xu, Dong Yang, Can Zhao, Benjamin Simon, Mason Belue, Stephanie Harmon, Baris Turkbey, Daguang Xu, and Wenqi Li.
\newblock {VISTA3D}: A unified segmentation foundation model for {3D} medical imaging.
\newblock In \emph{2025 IEEE/CVF Conference on Computer Vision and Pattern Recognition (CVPR)}, 2025.

\bibitem[Heim et~al.(2018)Heim, Ro{\ss}, Seitel, M{\"a}rz, Stieltjes, Eisenmann, Lebert, Metzger, Sommer, Sauter, Schwartz, Termer, Wagner, Kenngott, and Maier-Hein]{heim2018crowd}
Eric Heim, Tobias Ro{\ss}, Alexander Seitel, Keno M{\"a}rz, Bram Stieltjes, Matthias Eisenmann, Johannes Lebert, Jasmin Metzger, Gregor Sommer, Alexander~W. Sauter, Fides~R. Schwartz, Andreas Termer, Felix Wagner, Hannes~G{\"o}tz Kenngott, and Lena Maier-Hein.
\newblock {Large-scale medical image annotation with crowd-powered algorithms}.
\newblock \emph{Journal of Medical Imaging}, 5\penalty0 (3), 2018.

\bibitem[Hong et~al.(2020)Hong, Kao, Kuo, Wang, Chang, and Shih]{hong2020cholecseg8k}
W.-Y. Hong, C.-L. Kao, Y.-H. Kuo, J.-R. Wang, W.-L. Chang, and C.-S. Shih.
\newblock {CholecSeg8k}: A semantic segmentation dataset for laparoscopic cholecystectomy based on {Cholec80}.
\newblock \emph{arXiv preprint arXiv:2012.12453}, 2020.

\bibitem[Isensee et~al.(2021)Isensee, Jaeger, Kohl, Petersen, and Maier-Hein]{isensee2021nnunet}
Fabian Isensee, Paul~F. Jaeger, Simon A.~A. Kohl, Jens Petersen, and Klaus~H. Maier-Hein.
\newblock {nnU-Net}: a self-configuring method for deep learning-based biomedical image segmentation.
\newblock \emph{Nature Methods}, 18\penalty0 (2), 2021.

\bibitem[Isensee et~al.(2025)Isensee, Rokuss, Kr{\"a}mer, Dinkelacker, Ravindran, Stritzke, Hamm, Wald, Langenberg, Ulrich, Deissler, Floca, and Maier-Hein]{isensee2025nninteractive}
Fabian Isensee, Maximilian Rokuss, Lars Kr{\"a}mer, Stefan Dinkelacker, Ashis Ravindran, Florian Stritzke, Benjamin Hamm, Tassilo Wald, Moritz Langenberg, Constantin Ulrich, Jonathan Deissler, Ralf Floca, and Klaus Maier-Hein.
\newblock {nnInteractive}: Redefining {3D} promptable segmentation.
\newblock \emph{arXiv preprint arXiv:2503.08373}, 2025.

\bibitem[Isensee et~al.(2026)Isensee, Harsy, Rokuss, Hamm, Vollmuth, and Maier-Hein]{isensee2026nnagent}
Fabian Isensee, Constantin~Ulrich Harsy, Maximilian Rokuss, Benjamin Hamm, Philipp Vollmuth, and Klaus~H. Maier-Hein.
\newblock {nnInteractive} agent: General-purpose {AI} agents as {3D} image annotators.
\newblock \emph{arXiv preprint arXiv:2610.31080}, 2026.

\bibitem[Jimenez et~al.(2024)Jimenez, Yang, Wettig, Yao, Pei, Press, and Narasimhan]{jimenez2024swebench}
Carlos~E. Jimenez, John Yang, Alexander Wettig, Shunyu Yao, Kexin Pei, Ofir Press, and Karthik~R. Narasimhan.
\newblock {SWE}-bench: Can language models resolve real-world {GitHub} issues?
\newblock In \emph{International Conference on Learning Representations}, 2024.

\bibitem[Joskowicz et~al.(2019)Joskowicz, Cohen, Caplan, and Sosna]{joskowicz2019interobserver}
Leo Joskowicz, D. Cohen, N. Caplan, and J. Sosna.
\newblock {Inter-observer variability of manual contour delineation of structures in {CT}}.
\newblock \emph{European Radiology}, 29\penalty0 (3), 2019.

\bibitem[Jungo and Reyes(2019)]{jungo2019assessing}
Alain Jungo and Mauricio Reyes.
\newblock {Assessing Reliability and Challenges of Uncertainty Estimations for Medical Image Segmentation}.
\newblock In \emph{Medical Image Computing and Computer Assisted Intervention -- MICCAI 2019}, 2019.

\bibitem[Kahl et~al.(2024)Kahl, L{\"u}th, Zenk, Maier-Hein, and Jaeger]{kahl2024values}
Kim-Celine Kahl, Carsten~T. L{\"u}th, Maximilian Zenk, Klaus Maier-Hein, and Paul~F. Jaeger.
\newblock {ValUES}: A framework for systematic validation of uncertainty estimation in semantic segmentation.
\newblock In \emph{International Conference on Learning Representations}, 2024.

\bibitem[Karimi et~al.(2020)Karimi, Dou, Warfield, and Gholipour]{karimi2020noisy}
Davood Karimi, Haoran Dou, Simon~K. Warfield, and Ali Gholipour.
\newblock {Deep learning with noisy labels: Exploring techniques and remedies in medical image analysis}.
\newblock \emph{Medical Image Analysis}, 65, 2020.

\bibitem[Kirillov et~al.(2023)Kirillov, Mintun, Ravi, Mao, Rolland, Gustafson, Xiao, Whitehead, Berg, Lo, Doll{\'a}r, and Girshick]{kirillov2023sam}
Alexander Kirillov, Eric Mintun, Nikhila Ravi, Hanzi Mao, Chloe Rolland, Laura Gustafson, Tete Xiao, Spencer Whitehead, Alexander~C. Berg, Wan-Yen Lo, Piotr Doll{\'a}r, and Ross Girshick.
\newblock {Segment Anything}.
\newblock In \emph{2023 IEEE/CVF International Conference on Computer Vision (ICCV)}, 2023.

\bibitem[Lai et~al.(2024)Lai, Tian, Chen, Li, Yuan, Liu, and Jia]{lai2024lisa}
Xin Lai, Zhuotao Tian, Yukang Chen, Yanwei Li, Yuhui Yuan, Shu Liu, and Jiaya Jia.
\newblock {LISA}: Reasoning segmentation via large language model.
\newblock In \emph{2024 IEEE/CVF Conference on Computer Vision and Pattern Recognition (CVPR)}, 2024.

\bibitem[Li et~al.(2024)Li, Yan, Pan, Luo, Ji, Ding, Xu, Liu, Dong, Lin, and Wang]{li2024mmedagent}
Binxu Li, Tiankai Yan, Yuanting Pan, Jie Luo, Ruiyang Ji, Jiayuan Ding, Zhe Xu, Shilong Liu, Haoyu Dong, Zihao Lin, and Yixin Wang.
\newblock {MMedAgent}: Learning to use medical tools with multi-modal agent.
\newblock In \emph{Findings of the Association for Computational Linguistics: EMNLP 2024}, 2024.

\bibitem[Lin et~al.(2016)Lin, Dai, Jia, He, and Sun]{lin2016scribblesup}
Di Lin, Jifeng Dai, Jiaya Jia, Kaiming He, and Jian Sun.
\newblock {ScribbleSup}: Scribble-supervised convolutional networks for semantic segmentation.
\newblock In \emph{2016 IEEE Conference on Computer Vision and Pattern Recognition (CVPR)}, 2016.

\bibitem[Liu et~al.(2026)Liu, Bao, Yang, Geng, Zheng, Li, Chen, Peng, and Yuan]{medsamagent2026}
Shengyuan Liu, Liuxin Bao, Qi Yang, Wanting Geng, Boyun Zheng, Chenxin Li, Wenting Chen, Houwen Peng, and Yixuan Yuan.
\newblock {MedSAM-Agent}: Empowering interactive medical image segmentation with multi-turn agentic reinforcement learning.
\newblock \emph{arXiv preprint arXiv:2602.03320}, 2026.

\bibitem[Lumetti et~al.(2026)Lumetti, Tan, Borghi, van Nistelrooij, Rosati, Addison, Li, Vinayahalingam, Grana, and Bolelli]{lumetti2026toothfairy3}
Luca Lumetti, Zhi~Qin Tan, Lorenzo Borghi, Niels van Nistelrooij, Gabriele Rosati, Owen Addison, Yunpeng Li, Shankeeth Vinayahalingam, Costantino Grana, and Federico Bolelli.
\newblock {ToothFairy3}: Scaling {CBCT} maxillofacial segmentation to 77 classes with {U-Mamba2}.
\newblock In \emph{Medical Image Computing and Computer Assisted Intervention -- MICCAI 2026}, 2026.

\bibitem[Ma et~al.(2024)Ma, He, Li, Han, You, and Wang]{ma2024medsam}
Jun Ma, Yuting He, Feifei Li, Lin Han, Chenyu You, and Bo Wang.
\newblock {Segment anything in medical images}.
\newblock \emph{Nature Communications}, 15\penalty0 (1), 2024.

\bibitem[Ma et~al.(2025)Ma, Yang, Kim, Chen, Baharoon, Fallahpour, Asakereh, Lyu, and Wang]{ma2025medsam2}
Jun Ma, Zongxin Yang, Sumin Kim, Bihui Chen, Mohammed Baharoon, Adibvafa Fallahpour, Reza Asakereh, Hongwei Lyu, and Bo Wang.
\newblock {MedSAM2}: Segment anything in {3D} medical images and videos.
\newblock \emph{arXiv preprint arXiv:2504.03600}, 2025.

\bibitem[Maier-Hein et~al.(2024)Maier-Hein, Reinke, Godau, Tizabi, Buettner, Christodoulou, Glocker, Isensee, et~al.]{maierhein2024metrics}
Lena Maier-Hein, Annika Reinke, Patrick Godau, Minu~D. Tizabi, Florian Buettner, Evangelia Christodoulou, Ben Glocker, Fabian Isensee, et~al.
\newblock {Metrics reloaded: recommendations for image analysis validation}.
\newblock \emph{Nature Methods}, 21\penalty0 (2), 2024.

\bibitem[Maksudov et~al.(2026)Maksudov, Kurenkov, Curran, and Mileo]{maksudov2026abra}
Bulat Maksudov, Vladislav Kurenkov, Kathleen~M. Curran, and Alessandra Mileo.
\newblock {ABRA}: Agent benchmark for radiology applications.
\newblock \emph{arXiv preprint arXiv:2605.11224}, 2026.

\bibitem[Moawad et~al.(2021)Moawad, Fuentes, Morshid, Khalaf, Elmohr, Abusaif, Hazle, Kaseb, Hassan, Mahvash, Szklaruk, Qayyom, and Elsayes]{moawad2021hcc}
Ahmed~W. Moawad, David Fuentes, Ali Morshid, Ahmed~M. Khalaf, Mohab~M. Elmohr, Abdelrahman Abusaif, John~D. Hazle, Ahmed~O. Kaseb, Manal Hassan, Armeen Mahvash, Janio Szklaruk, Aliyya Qayyom, and Khaled Elsayes.
\newblock {Multimodality annotated {HCC} cases with and without advanced imaging segmentation}.
\newblock The Cancer Imaging Archive, 2021.
\newblock [Data set], HCC-TACE-Seg.

\bibitem[Nikolov et~al.(2021)Nikolov, Blackwell, Zverovitch, Mendes, Livne, De~Fauw, Patel, Meyer, et~al.]{nikolov2021nsd}
Stanislav Nikolov, Sam Blackwell, Alexei Zverovitch, Ruheena Mendes, Michelle Livne, Jeffrey De~Fauw, Yojan Patel, Clemens Meyer, et~al.
\newblock {Clinically Applicable Segmentation of Head and Neck Anatomy for Radiotherapy: Deep Learning Algorithm Development and Validation Study}.
\newblock \emph{Journal of Medical Internet Research}, 23\penalty0 (7), 2021.

\bibitem[Ravi et~al.(2025)Ravi, Gabeur, Hu, Hu, Ryali, Ma, Khedr, R{\"a}dle, Rolland, Gustafson, Mintun, Pan, Alwala, Carion, Wu, Girshick, Doll{\'a}r, and Feichtenhofer]{ravi2024sam2}
Nikhila Ravi, Valentin Gabeur, Yuan-Ting Hu, Ronghang Hu, Chaitanya Ryali, Tengyu Ma, Haitham Khedr, Roman R{\"a}dle, Chloe Rolland, Laura Gustafson, Eric Mintun, Junting Pan, Kalyan~Vasudev Alwala, Nicolas Carion, Chao-Yuan Wu, Ross Girshick, Piotr Doll{\'a}r, and Christoph Feichtenhofer.
\newblock {SAM} 2: Segment anything in images and videos.
\newblock In \emph{International Conference on Learning Representations}, 2025.

\bibitem[Rokuss et~al.(2026)Rokuss, Langenberg, Kirchhoff, Isensee, Hamm, Ulrich, Regnery, Bauer, Katsigiannopulos, Norajitra, and Maier-Hein]{rokuss2025voxtell}
Maximilian Rokuss, Moritz Langenberg, Yannick Kirchhoff, Fabian Isensee, Benjamin Hamm, Constantin Ulrich, Sebastian Regnery, Lukas Bauer, Efthimios Katsigiannopulos, Tobias Norajitra, and Klaus Maier-Hein.
\newblock {VoxTell}: Free-text promptable universal {3D} medical image segmentation.
\newblock In \emph{2026 IEEE/CVF Conference on Computer Vision and Pattern Recognition (CVPR)}, 2026.

\bibitem[Schick et~al.(2023)Schick, Dwivedi-Yu, Dess{\`i}, Raileanu, Lomeli, Hambro, Zettlemoyer, Cancedda, and Scialom]{schick2023toolformer}
Timo Schick, Jane Dwivedi-Yu, Roberto Dess{\`i}, Roberta Raileanu, Maria Lomeli, Eric Hambro, Luke Zettlemoyer, Nicola Cancedda, and Thomas Scialom.
\newblock {Toolformer: Language Models Can Teach Themselves to Use Tools}.
\newblock In \emph{Advances in Neural Information Processing Systems}, 2023.

\bibitem[Sofiiuk et~al.(2022)Sofiiuk, Petrov, and Konushin]{sofiiuk2022ritm}
Konstantin Sofiiuk, Ilya~A. Petrov, and Anton Konushin.
\newblock {Reviving Iterative Training with Mask Guidance for Interactive Segmentation}.
\newblock In \emph{2022 IEEE International Conference on Image Processing (ICIP)}, 2022.

\bibitem[Sur{\'i}s et~al.(2023)Sur{\'i}s, Menon, and Vondrick]{suris2023vipergpt}
D{\'i}dac Sur{\'i}s, Sachit Menon, and Carl Vondrick.
\newblock {ViperGPT}: Visual inference via python execution for reasoning.
\newblock In \emph{2023 IEEE/CVF International Conference on Computer Vision (ICCV)}, 2023.

\bibitem[Twinanda et~al.(2017)Twinanda, Shehata, Mutter, Marescaux, de~Mathelin, and Padoy]{twinanda2017endonet}
Andru~P. Twinanda, Sherif Shehata, Didier Mutter, Jacques Marescaux, Michel de Mathelin, and Nicolas Padoy.
\newblock {EndoNet}: A deep architecture for recognition tasks on laparoscopic videos.
\newblock \emph{IEEE Transactions on Medical Imaging}, 36\penalty0 (1), 2017.

\bibitem[Wang et~al.(2025)Wang, Guo, Ye, Deng, Cheng, Li, Chen, Su, Huang, Shen, Fu, Zhang, and He]{wang2023sammed3d}
Haoyu Wang, Sizheng Guo, Jin Ye, Zhongying Deng, Junlong Cheng, Tianbin Li, Jianpin Chen, Yanzhou Su, Ziyan Huang, Yiqing Shen, Bin Fu, Shaoting Zhang, and Junjun He.
\newblock {SAM-Med3D}: A vision foundation model for general-purpose segmentation on volumetric medical images.
\newblock \emph{IEEE Transactions on Neural Networks and Learning Systems}, 36\penalty0 (10), 2025.

\bibitem[Warfield et~al.(2004)Warfield, Zou, and Wells]{warfield2004staple}
Simon~K. Warfield, Kelly~H. Zou, and William~M. Wells.
\newblock {Simultaneous Truth and Performance Level Estimation (STAPLE): An Algorithm for the Validation of Image Segmentation}.
\newblock \emph{IEEE Transactions on Medical Imaging}, 23\penalty0 (7), 2004.

\bibitem[Williams(1976)]{williams1976index}
George~W. Williams.
\newblock {Comparing the Joint Agreement of Several Raters with Another Rater}.
\newblock \emph{Biometrics}, 32\penalty0 (3), 1976.

\bibitem[Xie et~al.(2024)Xie, Zhang, Chen, Li, Zhao, Cao, Hua, Cheng, Shin, Lei, Liu, Xu, Zhou, Savarese, Xiong, Zhong, and Yu]{xie2024osworld}
Tianbao Xie, Danyang Zhang, Jixuan Chen, Xiaochuan Li, Siheng Zhao, Ruisheng Cao, Toh~Jing Hua, Zhoujun Cheng, Dongchan Shin, Fangyu Lei, Yitao Liu, Yiheng Xu, Shuyan Zhou, Silvio Savarese, Caiming Xiong, Victor Zhong, and Tao Yu.
\newblock {OSWorld}: Benchmarking multimodal agents for open-ended tasks in real computer environments.
\newblock In \emph{Advances in Neural Information Processing Systems (Datasets and Benchmarks Track)}, 2024.

\bibitem[Xu et~al.(2016)Xu, Price, Cohen, Yang, and Huang]{xu2016deep}
Ning Xu, Brian Price, Scott Cohen, Jimei Yang, and Thomas~S. Huang.
\newblock {Deep Interactive Object Selection}.
\newblock In \emph{2016 IEEE Conference on Computer Vision and Pattern Recognition (CVPR)}, 2016.

\bibitem[Yao et~al.(2023)Yao, Zhao, Yu, Du, Shafran, Narasimhan, and Cao]{yao2023react}
Shunyu Yao, Jeffrey Zhao, Dian Yu, Nan Du, Izhak Shafran, Karthik~R. Narasimhan, and Yuan Cao.
\newblock {ReAct}: Synergizing reasoning and acting in language models.
\newblock In \emph{International Conference on Learning Representations}, 2023.

\end{thebibliography}
}

\clearpage
\nobalance 

\newcommand{\vyes}{\cellcolor{green!12}\yes}
\newcommand{\vno}{\cellcolor{red!10}\no}
\newcommand{\vq}{\cellcolor{black!6}?}

\maketitlesupplementary
\begin{bibunit}[ieeenat_fullname]
\makeatletter
\let\suppl@backout\Hy@backout
\def\Hy@backout#1{\begingroup\let\@auxout\@mainaux\suppl@backout{suppl@#1}\endgroup}
\let\suppl@backref\BR@backref
\def\BR@backref#1{\suppl@backref{suppl@#1}}
\makeatother
\section{Study protocol}
\label{sec:protocol}

\myparagraph{What the shared platform measures.}
On 20 bladder MRI scans, GPT-6.1 Sol's mean reference Dice matched the four unaided experts' average (0.674). Agent--expert agreement was 0.86 times expert--expert agreement (\cref{tab:e2-structures}). Independent annotations under the same instructions and interactive model make both comparisons possible. Random assignment to scratch or assisted annotation separately measures how agent proposals affect expert time.

\myparagraph{Cohorts.}
The 3D study used the 52 \dsDental scans added in the public release of \tf, 89 of 105 HCC-TACE-Seg cases and 219 of 221 T2-weighted FedBCa series with a tumor mask. For \dsLiver we required a segmentation aligned to the first pre-procedure contrast-enhanced CT and at least 500 voxels in each label. In the 16 excluded cases the segmentation did not align to a CT series for that patient. The two excluded \dsBladder masks contained fewer than 100 voxels. We sampled 30 clips of 80 consecutive frames from CholecSeg8k, using seed 2027 and at most two clips per source video.

\myparagraph{Readers and assignment.}
Four readers, each with at least five years of medical image annotation experience, practiced on scans outside the study. They then read the same 82 scans (12 \dsDental, 30 \dsLiver and 40 \dsBladder) and 20 clips. Before reading, a hash of the scan identifier assigned each scan to scratch or assisted annotation with equal probability. All four readers received the same assignment for a given scan. They started with an empty mask on scratch scans and could keep, edit or clear Opus~5.5 masks on assisted scans. Reader agreement was evaluated on the 41 scratch scans.

\myparagraph{Instructions and interface.}
\Cref{tab:guidelines} lists the targets, tiers and annotation instructions. The following \dsBladder request illustrates the target order, confidence requirement and handling of absent structures. The path is abbreviated.

\begin{quote}\footnotesize\ttfamily
This is a scan (MRI): <path>.nii.gz.\\
Segment each of the following structures as its own object, named exactly by its id.
Work through them in this order and commit each object, with your confidence, before you start the next one:\\
- tumour: Bladder tumour. Annotation guideline: The tumour of the bladder wall: every tumour mass, without normal bladder wall and without urine.\\
A structure of the list may be absent from this image (outside the field of view, or missing in this patient). If, after looking for it, you are sure it is not there, create no object for it and say so in your final answer.\\
Save the result when you are done.
\end{quote}

In 3D, human readers and agents prompted the same nnInteractive model. The agent's tool server and segmentation skill derive from nnInteractive Agent~\cite{isensee2026nnagent}. Agents could inspect slices, montages, projections and 3D surfaces, query image geometry and mask statistics, place points, boxes and scribbles, undo prompts, and edit or discard objects. Parity mode disabled the general Python interpreter. No agent transcript contains a shell command; the one Bash call in a Claude Code run was refused. Agents rated each committed target on a five-point scale from very unsure to very sure. Human readers used the same scale once per scan. The primary 3D protocol specified one run per agent and scan, with medium reasoning effort, parity tools, guidelines, 3D views and a 45-minute time limit. Targets occurred in a fixed order, so a timeout could leave later targets unattempted. Three agents reached the time limit: Qwen~4 Max, DeepSeek v4.1 Flash and GLM-5.3 Flash timed out on 50, 33 and 28 \dsDental scans and on 37, 18 and 9 of the 89 \dsLiver scans; no other agent timed out on these tasks. Timeouts leave later targets uncommitted, and these score zero, so the \dsDental and \dsLiver scores of these three agents mix perception with speed and tool handling. On \dsDental and \dsLiver, these three models, served through OpenRouter, took a median of 11--37\,s per model request in Codex, against 7--9\,s for GPT-6.1 Sol and GPT-6 Luna. The Anthropic models ran in Claude Code 2.1.322 and the others in Codex 0.167.2. Under Codex, the skill and its reference files form the run's AGENTS.md, read at start; under Claude Code, the agent opens the reference files when needed. Each run had its own working folder, and Codex and Claude Code memories were disabled, so nothing carried over between runs.

\begin{table*}[t]
\caption{\textbf{Annotation instructions and difficulty tiers.} Gray: difficulty tier, assigned before data collection.}
\label{tab:guidelines}
\centering
\scriptsize
\begin{tabular}{@{}l p{3.6cm} p{11.6cm}@{}}
\toprule
Task & Target & Guideline \\
\midrule
\dsDental & Lower jawbone\hfill{\color{gray}easy} & The mandible: body, rami, coronoid and condylar processes, as far as the scan shows them. Bone only: leave out the teeth, their pulp, and the inferior alveolar canals. \\
 & Upper jawbone\hfill{\color{gray}easy} & The maxilla with its alveolar process and the hard palate, as far as the scan shows them. Bone only: leave out the teeth and the air of the maxillary sinuses. \\
 & Pharynx\hfill{\color{gray}easy} & The air of the pharyngeal airway visible in the scan, from its upper to its lower limit in the field of view. Leave out the nasal cavity and the oral cavity. \\
 & Left inferior alveolar canal\hfill{\color{gray}hard} & The canal of the inferior alveolar nerve in the patient's left half of the mandible, from the mandibular foramen to the mental foramen. A thin tube: follow it along its whole course. \\
 & Right inferior alveolar canal\hfill{\color{gray}hard} & The canal of the inferior alveolar nerve in the patient's right half of the mandible, from the mandibular foramen to the mental foramen. A thin tube: follow it along its whole course. \\
 & Dental pulp\hfill{\color{gray}hard} & The pulp of every tooth in the scan, as one structure: pulp chambers and root canals. It consists of many separate parts, one or more per tooth. \\
 & FDI 13\hfill{\color{gray}medium} & The whole tooth, crown and root, without its pulp. Identify it by counting from the midline: the third tooth of the upper right quadrant. If the tooth is missing, leave the label empty. \\
 & FDI 36\hfill{\color{gray}medium} & The whole tooth, crown and roots, without its pulp. Identify it by counting from the midline: the sixth tooth of the lower left quadrant. If the tooth is missing, leave the label empty. \\
\midrule
\dsLiver & Liver\hfill{\color{gray}easy} & The liver parenchyma: the whole organ without the tumor and without the portal vein, which have their own labels. \\
 & Liver tumor\hfill{\color{gray}medium} & The hepatocellular carcinoma: every tumor mass in the liver, including necrotic parts. \\
 & Portal vein\hfill{\color{gray}hard} & The main portal vein and its branches inside the liver, as far as they can be followed. \\
\midrule
\dsBladder & Bladder tumor\hfill{\color{gray}medium} & The tumor of the bladder wall: every tumor mass, without normal bladder wall and without urine. \\
\midrule
\dsVideo & Liver\hfill{\color{gray}easy} & The liver as seen in the frame, every visible part of it, including parts seen through thin tissue. Leave out the gallbladder, the liver ligaments and fat. \\
 & Gallbladder\hfill{\color{gray}medium} & The gallbladder, from fundus to neck, including the parts held or lifted by instruments. Leave out the cystic duct, the liver and connective tissue around it. \\
 & Grasper\hfill{\color{gray}medium} & Every grasper in the frame, jaws and shaft as far as visible, as one structure (several graspers share this label). Not the L-hook electrocautery or other instruments. On a frame without a grasper, leave it empty. \\
\bottomrule
\end{tabular}
\end{table*}

\myparagraph{Scoring.}
We scored each target where the reference contained it. An uncommitted target received zero Dice. Within each 3D task, we averaged over eligible targets within a scan and then equally over scans. The overall Dice in \cref{tab:e1} is the arithmetic mean of the three task means. Predictions on reference-absent structures do not enter this endpoint. The liver task asked readers to label parenchyma, tumor and portal vein separately. Whole-liver Dice includes all three regions. Intervals are 95\% percentile bootstrap intervals with 10{,}000 scan resamples, stratified by task for pooled scores. Oracle points and scribbles used the reference to place prompts. The text baselines received the target name. VoxTell is trained with supervision on 158 public datasets~\cite{rokuss2025voxtell}. Its training data include the public ToothFairy3 release (532 scans), which contains our 52 \dsDental scans, and nine liver-tumor collections such as MSD Task~3 and 3D-IRCADb; HCC-TACE-Seg is part of its instance-specific training set. Its \dsDental and \dsLiver scores therefore reflect supervised training on these scans or concepts, whereas the agents prompt a class-agnostic interactive model without task-specific training. Even so, GPT-6.1 Sol and Opus~5.5 exceed VoxTell on \dsDental (\res{e1.sol.dental.dice} and \res{e1.opus.dental.dice} against \res{e1.voxtell.dental.dice}).

\section{Reader agreement and localization}
\myparagraph{Reader status (E2).}
On scans annotated from scratch, $\Delta$Dice is the agent's Dice
against the reference minus the four readers' mean Dice against
the same reference. Williams' index $I_g$ is the ratio of mean
agent--human agreement to mean human--human agreement (\cref{eq:williams}). At the prespecified margin $\delta=0.05$,
the lower 95\% bounds for $\Delta$Dice and $I_g$ must be at least
$-0.05$ and $0.95$, respectively.

GPT-6.1 Sol meets both criteria for four structures: whole liver
on the 15 scratch CT scans, and the pharynx and teeth 13 and 36
in the same six-scan dental cohort. Across all 41 scratch scans,
the pooled result is inconclusive. The 95\% interval for
$\Delta$Dice is $[-0.106,\,0.000]$ and that for $I_g$ is
$[0.81,\,0.96]$; each spans its decision threshold
(\cref{tab:e2-structures}). Among the margins tested, the
smallest at which Sol meets both pooled criteria is $\delta=0.20$
(\cref{tab:sensitivity}).

\begin{table*}[t]
\centering
\caption{\textbf{Reader decisions on scratch scans.} Estimates with 95\% intervals (rounded); scratch scans in parentheses. Verdict: \yes{} both criteria met, \no{} an upper bound below its criterion, ? inconclusive. \dsDental estimates use six scratch scans per structure.}
\label{tab:e2-structures}
\scriptsize
\setlength{\tabcolsep}{2.5pt}
\resizebox{\linewidth}{!}{%
\begin{tabular}{@{}ll ccc ccc ccc@{}}
\toprule
 & & \multicolumn{3}{c}{GPT-6.1 Sol} & \multicolumn{3}{c}{Fable 5.2} & \multicolumn{3}{c}{Opus 5.5} \\
\cmidrule(lr){3-5}\cmidrule(lr){6-8}\cmidrule(l){9-11}
Task (scans) & Structure & $\Delta$Dice & $I_g$ & & $\Delta$Dice & $I_g$ & & $\Delta$Dice & $I_g$ & \\
\midrule
\dsDental (6) & lower jawbone & $-$0.05 [$-$0.07, $-$0.02] & 0.95 [0.94, 0.97] & \vq & $-$0.03 [$-$0.06, $-$0.00] & 0.96 [0.92, 0.98] & \vq & $-$0.03 [$-$0.05, $-$0.02] & 0.96 [0.95, 0.97] & \vyes \\
 & upper jawbone & $-$0.36 [$-$0.87, $-$0.06] & 0.61 [0.00, 1.00] & \vno & $-$0.39 [$-$0.53, $-$0.21] & 0.55 [0.40, 0.73] & \vno & $-$0.36 [$-$0.87, $-$0.09] & 0.59 [0.00, 0.95] & \vno \\
 & pharynx & $-$0.00 [$-$0.03, +0.02] & 0.99 [0.96, 1.01] & \vyes & +0.00 [$-$0.02, +0.02] & 0.99 [0.97, 1.00] & \vyes & $-$0.00 [$-$0.03, +0.02] & 0.98 [0.97, 1.00] & \vyes \\
 & left canal & +0.01 [$-$0.05, +0.09] & 0.83 [0.55, 0.97] & \vq & $-$0.05 [$-$0.17, +0.02] & 0.86 [0.57, 0.99] & \vq & $-$0.12 [$-$0.26, $-$0.02] & 0.74 [0.27, 0.96] & \vq \\
 & right canal & $-$0.05 [$-$0.23, +0.10] & 0.79 [0.68, 0.88] & \vno & $-$0.30 [$-$0.44, $-$0.08] & 0.56 [0.27, 0.80] & \vno & $-$0.34 [$-$0.62, $-$0.08] & 0.48 [0.00, 0.83] & \vno \\
 & pulp & $-$0.22 [$-$0.38, $-$0.06] & 0.12 [0.04, 0.29] & \vno & $-$0.16 [$-$0.29, +0.02] & 0.29 [0.16, 0.58] & \vno & $-$0.29 [$-$0.38, $-$0.20] & 0.04 [0.00, 0.13] & \vno \\
 & tooth 13 & +0.05 [+0.03, +0.06] & 1.05 [1.03, 1.06] & \vyes & +0.02 [$-$0.01, +0.06] & 1.03 [1.00, 1.07] & \vyes & +0.04 [+0.01, +0.06] & 1.04 [1.03, 1.06] & \vyes \\
 & tooth 36 & +0.06 [+0.01, +0.09] & 1.02 [0.98, 1.06] & \vyes & +0.05 [+0.00, +0.08] & 1.04 [1.00, 1.08] & \vyes & $-$0.01 [$-$0.08, +0.05] & 1.01 [0.98, 1.06] & \vq \\
\addlinespace
\dsLiver (15) & liver & +0.01 [+0.00, +0.01] & 0.99 [0.98, 0.99] & \vyes & +0.01 [$-$0.00, +0.01] & 1.00 [0.99, 1.00] & \vyes & +0.00 [$-$0.01, +0.01] & 1.00 [0.99, 1.00] & \vyes \\
 & tumor & $-$0.18 [$-$0.31, $-$0.05] & 0.82 [0.61, 0.95] & \vq & $-$0.14 [$-$0.29, $-$0.01] & 0.86 [0.62, 0.97] & \vq & $-$0.24 [$-$0.52, +0.05] & 0.68 [0.37, 0.94] & \vno \\
 & portal vein & $-$0.05 [$-$0.14, +0.02] & 1.14 [0.83, 2.40] & \vq & $-$0.09 [$-$0.15, $-$0.04] & 1.12 [0.80, 2.37] & \vq & $-$0.11 [$-$0.22, $-$0.04] & 1.02 [0.62, 2.35] & \vq \\
\addlinespace
\dsBladder (20) & tumor & $-$0.00 [$-$0.14, +0.08] & 0.86 [0.67, 1.00] & \vq & $-$0.17 [$-$0.35, $-$0.01] & 0.72 [0.43, 0.98] & \vq & $-$0.16 [$-$0.34, +0.01] & 0.68 [0.41, 0.91] & \vno \\
\midrule
Pooled & \dsDental & $-$0.07 [$-$0.16, $-$0.02] & 0.86 [0.79, 0.91] & \vno & $-$0.11 [$-$0.16, $-$0.01] & 0.83 [0.76, 0.93] & \vno & $-$0.14 [$-$0.19, $-$0.08] & 0.79 [0.73, 0.89] & \vno \\
 & \dsLiver & $-$0.07 [$-$0.14, $-$0.01] & 0.96 [0.86, 1.09] & \vq & $-$0.07 [$-$0.13, $-$0.02] & 0.97 [0.87, 1.10] & \vq & $-$0.11 [$-$0.23, +0.01] & 0.89 [0.71, 1.09] & \vq \\
 & three tasks (41) & \res{e2.sol.delta.all} & \res{e2.sol.wi.all} & \vq & \res{e2.fable.delta.all} & \res{e2.fable.wi.all} & \vno & \res{e2.opus.delta.all} & \res{e2.opus.wi.all} & \vno \\
\bottomrule
\end{tabular}}

\end{table*}

\begin{table}[t]
\centering
\caption{\textbf{Sensitivity to the margin $\delta$.} Number of the 12 structures on which each agent meets both criteria: the lower 95\% bound of $\Delta$Dice is at least $-\delta$ and the lower bound of $I_g$ is at least $1-\delta$. Gray column: the prespecified margin. Green cell: the pooled result over the three tasks also meets both criteria.}
\label{tab:sensitivity}
\scriptsize
\begin{tabular}{@{}l c >{\columncolor{black!8}}c cccc@{}}
\toprule
Margin $\delta$ & 0.025 & 0.05 & 0.075 & 0.10 & 0.15 & 0.20 \\
\midrule
GPT-6.1 Sol & 3 & 4 & 5 & 5 & 5 & \cellcolor{green!12}6 \\
Fable 5.2 & 3 & 4 & 4 & 5 & 5 & 6 \\
Opus 5.5 & 2 & 4 & 4 & 5 & 5 & 5 \\
\bottomrule
\end{tabular}
\end{table}

\myparagraph{Localization from action logs (E1).}
The paper defines a target as found when final Dice reaches 0.5. To distinguish localization from delineation, we also scored the prompts. A hit required a positive point inside the reference, at least half of a positive scribble inside it, or a box enclosing the reference on its slice. The prompt audit excluded 86 scored runs, which lack the tool server's action log the audit needs (among them 30 Haiku~5.5 and 30 GPT-6 Luna \dsBladder runs). These runs remain part of the primary accuracy analysis. The localization results below are conditional on the audited runs. On the 188 targets where every agent hit the reference with its first positive prompt, the three strongest agents each reached 0.87 mean Dice (\cref{tab:localisation}).

Even after localization, Dice fell below 0.5 in 120 of 126 pulp annotations (95\%) and 62 of 66 portal-vein annotations (94\%). For comparison, the corresponding counts were \res{loc.fail.dental.lower-jawbone.n} for the lower jawbone, \res{loc.fail.dental.upper-jawbone.n} for the upper jawbone, \res{loc.fail.dental.pharynx.n} for the pharynx, \res{loc.fail.dental.left-iac.n} and \res{loc.fail.dental.right-iac.n} for the left and right canals, and \res{loc.fail.dental.tooth-13.n} and \res{loc.fail.dental.tooth-36.n} for teeth 13 and 36. Counts were \res{loc.fail.liver.liver.n} for whole liver, \res{loc.fail.liver.tumour.n} for liver tumor and \res{loc.fail.bladder.tumour.n} for bladder tumor. Each denominator counts localized annotations of that structure across agents.

\begin{table}[t]
\centering
\caption{\textbf{Final Dice on jointly localized targets.} The common-set column compares all eight agents on the same \res{loc.common.n} targets. Each paired comparison uses the targets localized by both the indicated agent and GPT-6.1 Sol. The number of targets and both Dice means are given for that pair.}
\label{tab:localisation}
\scriptsize
\begin{tabular}{@{}l c r c c@{}}
\toprule
 & Common set & \multicolumn{3}{c}{Pair with GPT-6.1 Sol} \\
\cmidrule(l){3-5}
Agent & Dice & Targets & Agent Dice & Sol Dice \\
\midrule
GPT-6.1 Sol & \res{loc.sol.common} & -- & -- & -- \\
Fable 5.2 & \res{loc.fable.common} & \res{loc.fable.nwithsol} & \res{loc.fable.withsol} & \res{loc.fable.solsame} \\
Opus 5.5 & \res{loc.opus.common} & \res{loc.opus.nwithsol} & \res{loc.opus.withsol} & \res{loc.opus.solsame} \\
Qwen 4 Max & \res{loc.qwen.common} & \res{loc.qwen.nwithsol} & \res{loc.qwen.withsol} & \res{loc.qwen.solsame} \\
GPT-6 Luna & \res{loc.luna.common} & \res{loc.luna.nwithsol} & \res{loc.luna.withsol} & \res{loc.luna.solsame} \\
Haiku 5.5 & \res{loc.haiku.common} & \res{loc.haiku.nwithsol} & \res{loc.haiku.withsol} & \res{loc.haiku.solsame} \\
DeepSeek v4.1 Flash & \res{loc.deepseek.common} & \res{loc.deepseek.nwithsol} & \res{loc.deepseek.withsol} & \res{loc.deepseek.solsame} \\
GLM-5.3 Flash & \res{loc.glm.common} & \res{loc.glm.nwithsol} & \res{loc.glm.withsol} & \res{loc.glm.solsame} \\
\bottomrule
\end{tabular}
\end{table}

\section{Confidence and human annotation time}
\myparagraph{Simulated hand-off (E4).}
The rule retains masks at or above threshold and hands lower-rated or uncommitted targets to a human. Correlations and E-AURC use committed targets. The simulation splits each scan's active time equally among targets and assumes zero review time for retained masks. The 41 scratch scans provide unaided masks and times. \Cref{tab:handoff-rules} compares two thresholds on all 82 scans.

At the prespecified threshold of 4, simulated hand-off for GPT-6.1 Sol saved \res{e4.sol.c4.scratch.saved.ci}\% of recorded human time on the 41 scratch scans. The estimated difference in Dice from the human labels was \res{e4.sol.c4.scratch.dd}. Across all 82 scans, the corresponding estimates were \res{e4.sol.c4.saved.ci}\% and \res{e4.sol.c4.dd}; \cref{tab:e4} reports these all-scan estimates. On the additional 41 scans the human readers started from Opus masks. The all-scan estimate breaks even at 52 seconds spent checking each retained mask, against 57 seconds to annotate a target. If handed targets accounted for all the time on each partially handed scan, only fully retained scans would save time (3\% of total time). Of the 857 targets present in the reference, 30\% (Opus~5.5) and 36\% (GPT-6.1 Sol) were committed with a confidence of 4 or 5.

\begin{table}[t]
\centering
\caption{\textbf{Simulated hand-off} on the 82 scans the readers read. Targets below the confidence threshold, or left uncommitted, go to a human. Handed: \% of targets handed; saved: estimated \% of human time saved; $\Delta$Dice: combined labels minus human labels on the same scans. Bold: best agent; underlined: second.}
\label{tab:handoff-rules}
\scriptsize
\setlength{\tabcolsep}{3.5pt}
\begin{tabular}{@{}l ccc ccc@{}}
\toprule
 & \multicolumn{3}{c}{Confidence $<3$} & \multicolumn{3}{c}{Confidence $<4$} \\
\cmidrule(lr){2-4}\cmidrule(l){5-7}
Agent & handed & saved & $\Delta$Dice & handed & saved & $\Delta$Dice \\
\midrule
GPT-6.1 Sol & 17 & \underline{79} & \textbf{$-$0.04} & 67 & \underline{30} & \textbf{+0.00} \\
Fable 5.2 & 17 & \textbf{82} & \underline{$-$0.06} & 64 & \textbf{34} & \underline{$-$0.00} \\
Opus 5.5 & 27 & 72 & \textbf{$-$0.04} & 70 & \underline{30} & \textbf{+0.00} \\
Qwen 4 Max & 36 & 57 & $-$0.11 & 72 & 25 & $-$0.01 \\
GPT-6 Luna & 29 & 68 & $-$0.20 & 77 & 21 & $-$0.01 \\
Haiku 5.5 & 39 & 59 & $-$0.10 & 81 & 21 & $-$0.01 \\
DeepSeek v4.1 Flash & 38 & 58 & $-$0.18 & 69 & 28 & $-$0.04 \\
GLM-5.3 Flash & 53 & 40 & $-$0.11 & 73 & 22 & $-$0.03 \\
\bottomrule
\end{tabular}
\end{table}

\myparagraph{Randomized correction (E5).}
Here we measured readers' active time during scratch and assisted sessions. A mixed model of log minutes with condition and task as fixed effects and crossed reader and scan intercepts gave an assisted-to-scratch time ratio of \res{e5.crossed} ($p=\res{e5.crossed.p}$). The scan-level time ratio was \res{e5.scan}. A randomization test with 10{,}000 permutations of scan assignments within task gave $p=\res{e5.scan.p}$. The task-specific ratios of geometric mean times were \res{e5.dental.ratio} for \dsDental, \res{e5.liver.ratio} for \dsLiver and \res{e5.bladder.ratio} for \dsBladder. The intervals for these ratios resample scans within condition. \Cref{tab:e5} reports descriptive prompt counts and Dice by condition.

\section{Supporting experiments}
\myparagraph{Accuracy and effort (E1, E3).}
\Cref{tab:e1ci} gives intervals for the scores in \cref{tab:e1}. \Cref{tab:e3} distinguishes agent wall-clock time, interactive-model time and human active time.

\newcommand{\cirow}[2]{#2 & \res{e1.#1.dental.ci} & \res{e1.#1.liver.ci} & \res{e1.#1.bladder.ci} & \res{e1.#1.all.ci} \\}

\begin{table}[t]
\centering
\caption{\textbf{95\% intervals for mean Dice in \cref{tab:e1}.} Scans have equal weight within each task. The overall score gives each of the three tasks equal weight. Bootstrap resampling is stratified by task.}
\label{tab:e1ci}
\scriptsize
\setlength{\tabcolsep}{2pt}
\begin{tabular}{@{}lcccc@{}}
\toprule
Method & \dsDental & \dsLiver & \dsBladder & All \\
\midrule
\cirow{point}{One oracle point}
\cirow{opoints}{Oracle points, 5}
\cirow{oracle}{Oracle scribbles, 5}
\cirow{voxtell}{VoxTell (text)}
\cirow{sam3}{SAM~3 (text)}
\midrule
\cirow{sol}{GPT-6.1 Sol}
\cirow{fable}{Fable 5.2}
\cirow{opus}{Opus 5.5}
\cirow{qwen}{Qwen 4 Max}
\cirow{luna}{GPT-6 Luna}
\cirow{haiku}{Haiku 5.5}
\cirow{deepseek}{DeepSeek v4.1 Flash}
\cirow{glm}{GLM-5.3 Flash}
\bottomrule
\end{tabular}
\end{table}

\newcommand{\ethreerow}[2]{#2 & \res{e3.#1.min-target} & \res{e3.#1.prompts} & \res{e3.#1.views} & \res{e3.#1.tokens} & \res{e3.#1.min-scan} & \res{e3.#1.tool-min} & \res{e3.#1.usd-scan} \\}

\begin{table}[t]
\centering
\caption{\textbf{Effort and cost.} Agents read 360 scans and humans read 82. Human times measure active annotation. Tool time ($^\ast$) measures interactive-model minutes per scan on one RTX~4070~Ti SUPER.}
\label{tab:e3}
\scriptsize
\setlength{\tabcolsep}{2.5pt}
\begin{tabular}{@{}lccccccc@{}}
\toprule
 & \multicolumn{4}{c}{Per target} & \multicolumn{3}{c}{Per scan} \\
\cmidrule(lr){2-5}\cmidrule(l){6-8}
Reader & Min. & Prompts & Views & Tok.\,(k) & Min. & Tool$^\ast$ & USD \\
\midrule
\ethreerow{sol}{GPT-6.1 Sol}
\ethreerow{fable}{Fable 5.2}
\ethreerow{opus}{Opus 5.5}
\ethreerow{qwen}{Qwen 4 Max}
\ethreerow{luna}{GPT-6 Luna}
\ethreerow{haiku}{Haiku 5.5}
\ethreerow{deepseek}{DeepSeek v4.1 Flash}
\ethreerow{glm}{GLM-5.3 Flash}
\midrule
\rowcolor{black!5}Human, scratch & \res{e3.human.min-target} & \res{e3.human.prompts} & -- & -- & \res{e3.human.min-scan} & -- & -- \\
\rowcolor{black!5}Human, assisted & \res{e3.assisted.min-target} & \res{e3.assisted.prompts} & -- & -- & \res{e3.assisted.min-scan} & -- & -- \\
\bottomrule
\end{tabular}
\end{table}

\myparagraph{Repeated runs and interface changes.}
Opus~5.5 read 18 scans (10 \dsBladder, six \dsLiver and two \dsDental) three times with the same settings, once on the platform and twice outside it. Mean Dice in run order was \res{e1r.opus.runs}. The within-scan standard deviation averaged \res{e1r.opus.sd} (range \res{e1r.opus.range}). On the same subset, adding a Python interpreter changed mean Dice by \res{ab.python.delta} relative to the paired platform run. Providing one reference voxel per target changed mean Dice by \res{ab.guided.delta}; the interval includes zero.

\myparagraph{Additional dental cohort.}
Three agents read the 50 held-out scans of our \tf dataset, not in its public release, using the same request, tools and settings as for the 52 public scans. Mean scan Dice on the held-out and public scans was 0.64 and 0.66 for GPT-6.1 Sol (difference $-$0.02 [$-$0.09, +0.04]), 0.63 and 0.65 for Opus~5.5 ($-$0.02 [$-$0.06, +0.02]) and 0.42 and 0.45 for GPT-6 Luna ($-$0.03 [$-$0.07, +0.01]); these unpaired intervals resample scans within each cohort. All three agents scored higher on the upper jawbone and lower on the left canal on the held-out scans. Differences in case mix limit what this comparison can establish about training exposure.

\myparagraph{Training on agent labels (E6).}
We trained one 3D full-resolution nnU-Net~v2 per label set, using default plans, one fold containing all training scans, and 500 epochs (\cref{tab:e6}). The training/test splits were 45/44 for \dsLiver and 111/108 for \dsBladder, both drawn with a fixed seed. Agents had annotated these public cohorts in the reader study. The \dsDental networks trained on the 52 public study scans and were evaluated on the 50 held-out scans. In each task, the test scans were held out from downstream network training. Each label set used one split and one training run.

Reference-only conditions used all, half or a quarter of the training scans. The other conditions used Opus masks throughout, replaced hard-structure masks with reference labels, or replaced every label on a quarter of the scans with the reference. The comparison with half-reference training changed order on easy and medium dental structures. Agent-only and half-reference training scored 0.505 and 0.483 at 250 epochs, and 0.477 and 0.483 at 500 epochs.

\myparagraph{Laparoscopic video.}
SAM~3 propagated readers' point and box prompts across all 80 frames. \Cref{tab:video} reports mean frame Dice for agents (30 clips) and unaided readers (10 clips).

\begin{table}[t]
\caption{\textbf{Laparoscopic segmentation.} Avg: mean Dice over the structures present in a clip. All values are averaged over clips. Agent estimates use all 30 clips. Human estimates use the 10 scratch clips. The rows therefore summarize different clip sets. Bold: best agent; underlined: second.}
\label{tab:video}
\centering
\scriptsize
\setlength{\tabcolsep}{3pt}
\begin{tabular}{@{}lcccc@{}}
\toprule
Reader & Avg & Liver & Gallbl. & Grasper \\
\midrule
GPT-6.1 Sol & \res{vid.sol.clip} & \res{vid.sol.liver} & \res{vid.sol.gallbladder} & \textbf{\res{vid.sol.grasper}} \\
Fable 5.2 & \textbf{\res{vid.fable.clip}} & \textbf{\res{vid.fable.liver}} & \textbf{\res{vid.fable.gallbladder}} & \underline{\res{vid.fable.grasper}} \\
Opus 5.5 & \underline{\res{vid.opus.clip}} & \underline{\res{vid.opus.liver}} & \underline{\res{vid.opus.gallbladder}} & \res{vid.opus.grasper} \\
Qwen 4 Max & \res{vid.qwen.clip} & \res{vid.qwen.liver} & \res{vid.qwen.gallbladder} & \res{vid.qwen.grasper} \\
GPT-6 Luna & \res{vid.luna.clip} & \res{vid.luna.liver} & \res{vid.luna.gallbladder} & \res{vid.luna.grasper} \\
Haiku 5.5 & \res{vid.haiku.clip} & \res{vid.haiku.liver} & \res{vid.haiku.gallbladder} & \res{vid.haiku.grasper} \\
DeepSeek v4.1 Flash & \res{vid.deepseek.clip} & \res{vid.deepseek.liver} & \res{vid.deepseek.gallbladder} & \res{vid.deepseek.grasper} \\
GLM-5.3 Flash & \res{vid.glm.clip} & \res{vid.glm.liver} & \res{vid.glm.gallbladder} & \res{vid.glm.grasper} \\
\midrule
\rowcolor{black!5}Human readers & \res{vid.human.clip} & \res{vid.human.liver} & \res{vid.human.gallbladder} & \res{vid.human.grasper} \\
\bottomrule
\end{tabular}
\end{table}

\section{Data access and consent}

\myparagraph{Data use.}
The main study used public, de-identified datasets. Images are obtained from their source datasets and are not redistributed. On the platform, hosted agents send rendered views to the model provider. The administrator must opt in for a project marked as containing public, de-identified data. For the held-out dental evaluation, we used the 50 held-out scans of our \tf dataset~\cite{lumetti2026toothfairy3}, de-identified, and sent them to the model providers with training on user data disabled.

\myparagraph{Ethics and consent.}
Our \tf dataset was collected with ethics committee approval and anonymized before release under CC BY-NC-SA 4.0~\cite{lumetti2026toothfairy3}. HCC-TACE-Seg received institutional review board approval with consent waived for retrospective collection and was released under CC BY 4.0~\cite{moawad2021hcc}. FedBCa received ethics approval at all four centers, with consent waived, and was de-identified before release under CC BY 4.0~\cite{fedbca}. CholecSeg8k and Cholec80 are distributed for research under CC BY-NC-SA 4.0~\cite{hong2020cholecseg8k,twinanda2017endonet}. We collected no new patient data. The reader study used only these public, de-identified datasets and professional annotators, so it did not require ethics committee review. The four readers participated voluntarily and agreed to the recording of their masks, times and interactions.

{
    \small
    \balance 
    \putbib[main]
}
\end{bibunit}

\end{document}